\documentclass{article}

\PassOptionsToPackage{numbers, compress}{natbib}

\usepackage[main, final]{neurips_2026}

\usepackage[utf8]{inputenc} 
\usepackage[T1]{fontenc}    
\usepackage{hyperref}       
\usepackage{url}            
\usepackage{booktabs}       
\usepackage{amsfonts}       
\usepackage{nicefrac}       
\usepackage{microtype}      
\usepackage{xcolor}         
\usepackage{amsmath, amssymb, amsthm}
\usepackage{tikz}
\usepackage{subcaption}
\usepackage{multirow}
\usepackage{tabularx}
\usepackage{placeins}
\usetikzlibrary{arrows.meta, positioning, fit, calc, backgrounds, quotes}

\theoremstyle{plain}
\newtheorem{theorem}{Theorem}
\newtheorem{lemma}{Lemma}

\theoremstyle{remark}
\newtheorem{remark}{Remark}

\title{KerONet: Rethinking Cross-Attention for Physics-Informed Operator Learning}

\author{%
  Seth Dale \\
  Department of Computer Science\\
  Colorado School of Mines\\
  Golden, CO 80401 \\
  \texttt{sddale@mines.edu} \\
  \And
  Carolyn Koh \\
  Department of Chemical and \\ Biological Engineering\\
  Colorado School of Mines\\
  Golden, CO 80401 \\
  \texttt{ckoh@mines.edu} \\
  \And
  Dinesh Mehta \\
  Department of Computer Science\\
  Colorado School of Mines\\
  Golden, CO 80401 \\
  \texttt{dmehta@mines.edu} \\
}

\begin{document}

\maketitle

\begin{abstract}
  Operator learning has experienced a shift toward attention-based architectures. This trend has more recently extended to physics-informed operator learning, where stacked multi-head cross-attention blocks add considerable computational cost relative to the foundational PI-DeepONet. We ask whether this complexity is necessary. Starting from the DeepONet branch-trunk
  decomposition, we replace the bilinear readout with a single
  softmax-weighted readout in which the trunk emits a query vector and
  the branch emits a set of key-value pairs---a structure we show admits
  universal approximation via reduction to a simplex-bilinear form.
  The resulting architecture, \emph{KerONet}, uses no iterated attention, layer normalization, or explicit learnable projection matrices.
  Under a unified hyperparameter optimization protocol, we evaluate KerONet alongside transformer architectures (PIT, PINTO) and PI-DeepONet on five canonical PDEs in one and two spatial dimensions, whose solutions range from globally smooth to sharply localized. Across all five problems and every evaluated parameter budget, KerONet matches or exceeds the accuracy of PIT and PINTO while training $1.8$--$7.4\times$ faster and showing $2$--$91\times$ lower seed-to-seed standard deviation. Against PI-DeepONet, KerONet shows substantial gains where input-dependent localized features dominate ($2.0$--$12.3\times$ lower mean error), while exhibiting comparable accuracy on smoother operators---a balance the transformer architectures do not achieve. Our findings
  indicate that a single softmax readout realizes the benefits of
  query-dependent feature mixing in physics-informed operator learning
  without iterated cross-attention, at a fraction of its cost.
\end{abstract}

\section{Introduction}

Many problems in computational science and engineering require solving
parametric partial differential equations (PDEs) repeatedly under varying
initial conditions, boundary conditions, or forcing terms. Traditional
numerical solvers must be applied afresh for each new instance, which
becomes prohibitive when many evaluations are needed---for example, in
design optimization, uncertainty quantification, data assimilation, or
real-time control. \emph{Operator learning} addresses this by training a
neural network to approximate the solution operator
$\mathcal{G} : u_0 \mapsto s$ that maps an input function to the corresponding
PDE solution \citep{lu2021deeponet, li2021fno}. Once trained, inference
is cheap, and a well-designed neural operator generalizes to input
functions not seen during training.

The deep operator network (DeepONet) of \citet{lu2021deeponet}
established the foundational architecture for this problem class.
DeepONet decomposes the operator into a \emph{branch} network that
encodes the input function evaluated at fixed sensor locations and a
\emph{trunk} network that encodes the spatiotemporal coordinate at which
the solution is queried. The resulting embeddings are combined via a bilinear inner
product at each query point. The physics-informed variant PI-DeepONet
\citep{wang2021pideeponet} extended this to the data-free setting, in
which training requires only the PDE residual, initial condition, and
boundary condition rather than supervised input-output pairs. PI-DeepONet
has since become a standard baseline for physics-informed operator
learning across a broad range of applications.

The introduction of attention mechanisms to operator learning
\citep{cao2021galerkin} motivated a wave of follow-on architectures
\citep{hao2023gnot, li2023oformer, dossantos2023pit, boya2025pinto}.
The motivation is intuitive: cross-attention provides a query-dependent
mechanism for combining sensor information, in contrast to DeepONet's
fixed bilinear readout. Several attention-based architectures have
reported substantial accuracy improvements over non-attention baselines on
standard benchmarks \citep{cao2021galerkin, hao2023gnot, li2023oformer, dossantos2023pit, boya2025pinto,xiao2024orthogonalattention}. However, these follow-on architectures are
typically constructed by adapting transformer designs from natural
language processing \citep{li2023oformer} or computer vision \citep{wang2025cvit}: per-token encoders, stacked
attention blocks, layer normalization, and residual streams. These choices reflect inductive biases inherited from sequence and image domains rather than from operator learning, and the resulting architectures are substantially more complex than PI-DeepONet.

This paper revisits the architectural question. We
ask: what is the minimal modification of PI-DeepONet that incorporates
query-dependent feature mixing via attention? Starting from the
DeepONet branch-trunk decomposition, we replace the bilinear readout
with a single softmax-weighted readout that uses the trunk-derived
coordinate features as a query against a set of branch-derived
key-value pairs. This architecture, which we call
\emph{KerONet} (Kernel Operator Network), is structurally simpler than
the transformer-style operator architectures. It uses a single attention
operation rather than iterated blocks, omits layer normalization and
residual streams, and produces its key, value, and query projections as
the terminal layers of the branch and trunk multi-layer perceptrons (MLPs) rather than as separate
projection matrices.

We evaluate KerONet against three established baselines---PI-DeepONet
\citep{wang2021pideeponet}, the Physics-Informed Transformer (PIT;
\citealp{dossantos2023pit}), and PINTO \citep{boya2025pinto}---across
five PDEs: four canonical 1D benchmarks (the linear advection equation, the viscous
Burgers equation, a forced diffusion-reaction equation, and the
Allen-Cahn equation) and the Allen-Cahn equation in two spatial
dimensions. All architectures are tuned independently
for each PDE under a unified training protocol with matched parameter
budgets, and evaluated across multiple random seeds. We find that, on all five PDEs and at every parameter budget we evaluate ($100{,}000$ to $500{,}000$), KerONet matches or exceeds the accuracy of PIT and PINTO---outperforming both on every 1D PDE and statistically tying PINTO in 2D---while training $1.8$--$7.4\times$ faster. Compared to PI-DeepONet, KerONet substantially improves accuracy on PDEs where input-dependent localized features challenge the bilinear readout.

This paper makes four contributions: (i) we introduce KerONet, a
minimal-modification extension of PI-DeepONet that incorporates
query-dependent feature mixing through a single softmax-weighted readout;
(ii) we show, as an expressivity check, that KerONet retains universal approximation (Theorem~\ref{thm:keronet-uat}); (iii) we provide an empirical evaluation of KerONet against PI-DeepONet, PIT, and PINTO across five PDEs
(advection, Burgers, diffusion-reaction, and Allen-Cahn in 1D, and
Allen-Cahn in 2D) under a unified
training and evaluation protocol;
(iv) we show that, on these benchmarks, query-dependent feature mixing can be realized
without the transformer machinery usually built around it: a single softmax
readout matches or exceeds the accuracy of the
iterated-attention baselines at every matched parameter budget we evaluate while training $1.8$--$7.4\times$ faster.

\section{Related work}

\paragraph{Operator learning for parametric PDEs.}
Neural operators learn a family of solutions parameterized by an input function---once trained, a single neural operator handles a whole class of input functions without retraining. Two foundational architectures defined
the modern operator-learning landscape. The deep operator network
(DeepONet) of \citet{lu2021deeponet} factorizes the operator into a
branch network encoding the input function and a trunk network encoding
the query coordinate, combined via a bilinear inner product. The Fourier neural operator (FNO) of \citet{li2021fno} parameterizes the operator in Fourier space using
spectral convolutions, providing discretization invariance for
problems on regular grids; both architectures have generated extensive follow-up work
\citep{lu2022comprehensive, kovachki2023neural}.

\paragraph{Physics-informed operator learning.}
Standard operator-learning architectures require paired input-output
training data, which is expensive to obtain when reference solutions
must come from numerical simulation.
\citet{wang2021pideeponet} introduced PI-DeepONet, which trains the DeepONet architecture using only the PDE residual (computed via automatic differentiation through the network) and the prescribed initial and boundary conditions, building on the
physics-informed neural network literature \citep{raissi2019pinns,
  karniadakis2021pinn}. PI-DeepONet remains the standard physics-informed
operator-learning baseline.

\paragraph{Attention-based neural operators.}
The success of transformer architectures in natural language processing
\citep{vaswani2017attention} and computer vision
\citep{dosovitskiy2021vit} motivated the introduction of attention
mechanisms to operator learning. \citet{cao2021galerkin} proposed a
Galerkin-style attention mechanism reminiscent of weak-form numerical
methods, leading to encoder-decoder transformer designs for operator
learning that handle uniform and non-uniform grids
\citep{li2023oformer}. The General Neural Operator Transformer (GNOT;
\citealp{hao2023gnot}) extended this direction with heterogeneous
normalized attention and geometric gating for multi-input PDEs.
The Physics-Informed Transformer (PIT) of \citet{dossantos2023pit}
adapted the transformer architecture to physics-informed training, using
sinusoidal positional encoding for query and sensor coordinates, layer
normalization, and stacked cross-attention blocks. More recently, PINTO
\citep{boya2025pinto} introduced an iterative cross-attention design in
which a query embedding is updated through multiple cross-attention
units that share keys and values derived from the input function. PIT and
PINTO report accuracy improvements over PI-DeepONet across several PDE
benchmarks while training in a fully data-free setting. KerONet differs
from these architectures in three respects that we make explicit in Appendix \ref{subapp:arch}:
the encoder operates globally on the full sensor vector rather than per
sensor, the projection matrices are absorbed into the branch and trunk
MLPs rather than appearing as separate operations, and the attention
operation is applied once rather than iterated.

\paragraph{Linear versus nonlinear reconstruction.}
DeepONet's readout is a \emph{linear reconstruction}: for
every input, the predicted solution lies in the fixed span of $p$
trunk-generated basis functions. \citet{seidman2022nomad} and
\citet{lanthaler2023nonlinear} show that this imposes a lower bound
on approximation error, set by the Kolmogorov $n$-width \citep{kolmogorov1936} of the
solution set or by the tail eigenvalues of the output covariance
\citep{lanthaler2022error}. For some problems, such as advection-dominated ones or those with discontinuities, this floor can decay slowly. Both
works propose \emph{nonlinear reconstruction} as the remedy:
NOMAD \citep{seidman2022nomad} decodes the branch latent code and the query coordinate jointly
through an MLP, and shift-DeepONet \citep{lanthaler2023nonlinear} makes the trunk basis
input-dependent through learned shifts and scalings. KerONet's softmax
readout is a nonlinear reconstruction in this sense, as are PIT and PINTO's transformer-style attention blocks.

\paragraph{Universal approximation for neural operators.}
The DeepONet architecture is motivated by the universal approximation
theorem for nonlinear operators \citep{chen1995universal}, which
establishes that a finite-dimensional bilinear decomposition can
approximate any continuous operator on a compact set of input functions
to arbitrary precision. \citet{kissas2022learning} prove universality
for architectures with normalized (simplex-valued) attention readouts.
\citet{calvello2024continuum} formulate self-attention as a map between
infinite-dimensional function spaces and prove universal approximation
for the resulting transformer neural operators. We establish universal approximation for KerONet (Theorem~\ref{thm:keronet-uat}) through composition of
\citet{chen1995universal}, \citet{kissas2022learning}, and
\citet{cybenko1989approximation, hornik1989multilayer}.

\section{Architecture}
We consider parametric partial differential equations of the form
\begin{equation*}
  \mathcal{N}[s](\mathbf{y}) = 0, \qquad \mathbf{y} \in \Omega \subset \mathbb{R}^d,
\end{equation*}
with prescribed initial and boundary conditions encoded by an input
function $u_0$. The solution operator
$\mathcal{G} : u_0 \mapsto s$ maps an input function to the
corresponding solution of the PDE. Following standard practice in
operator learning, we discretize the input function at $m$ fixed sensor
locations $\{x_i\}_{i=1}^m$, producing a sensor vector
$\mathbf{u} = (u_0(x_1), \ldots, u_0(x_m)) \in \mathbb{R}^m$. The learned operator is parameterized as a single function
$\widehat{s}(\mathbf{y}; \mathbf{u}) : \mathbb{R}^d \times \mathbb{R}^m \to \mathbb{R}$,
where for any input function (encoded as sensor vector $\mathbf{u}$),
the function $\mathbf{y} \mapsto \widehat{s}(\mathbf{y}; \mathbf{u})$
approximates $\mathcal{G}(u_0)(\mathbf{y})$.

\subsection{KerONet}\label{sec:keronet}

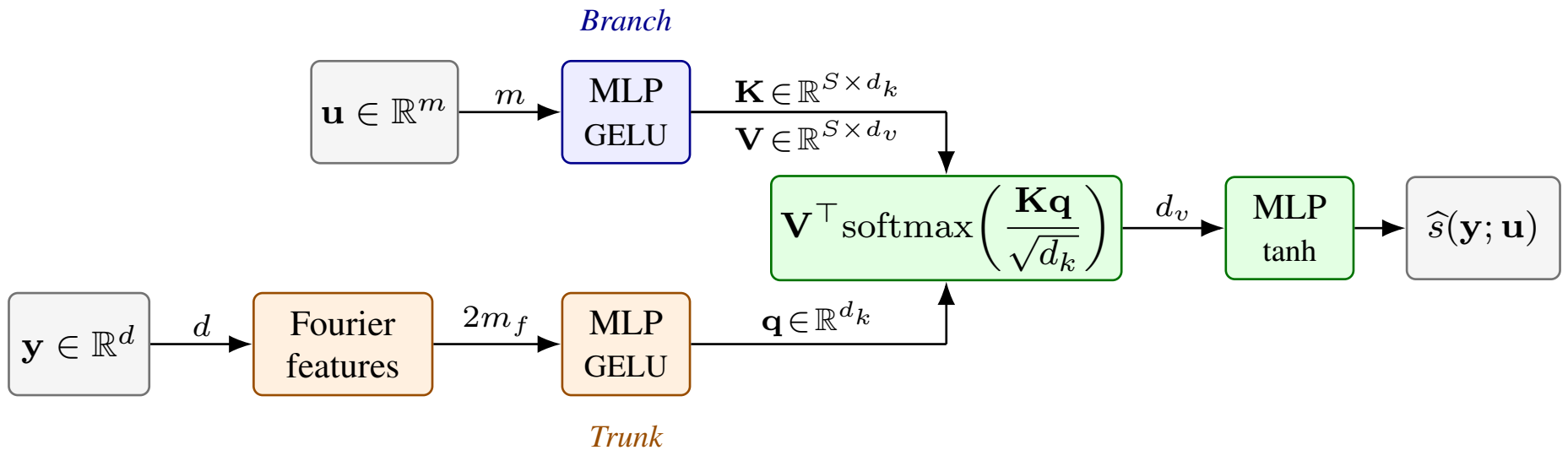
\begin{figure}[h]
  \centering
  \begin{tikzpicture}[
    >={Latex},
    font=\footnotesize,
    line width=0.5pt,
    block/.style={
        draw, rounded corners=2pt,
        minimum height=8mm, minimum width=14mm,
        align=center, fill=white, inner sep=2pt,
      },
    branch/.style ={block, fill=blue!7,    draw=blue!55!black},
    trunk/.style  ={block, fill=orange!12, draw=orange!60!black},
    readout/.style={block, fill=green!11,  draw=green!45!black},
    io/.style     ={block, fill=black!4,   draw=black!55, minimum width=11mm},
    dim/.style    ={font=\scriptsize, inner sep=1.5pt, fill=white,
        fill opacity=0.92, text opacity=1},
    plabel/.style ={font=\scriptsize\itshape},
    ]

    \node[io] (u) {$\mathbf{u} \in \mathbb{R}^{m}$};
    \node[branch, right=8mm of u, minimum width=10mm] (branch)
    { MLP\\\scriptsize GELU};

    \node[trunk, below=10mm of branch, minimum width=10mm] (trunk)
    {MLP\\\scriptsize GELU};
    \node[trunk, left=10mm of trunk, minimum width=14mm] (ff)
    {Fourier\\features};
    \node[io, left=8mm of ff] (xt) {$\mathbf{y}\in\mathbb{R}^d$};

    \coordinate (mid) at ($(branch.east)!0.5!(trunk.east)$);
    \node[readout, right=20mm of mid, anchor=center,
      minimum width=27mm] (attn)
    {$\displaystyle \mathbf{V}^\top\mathrm{softmax}\!\left(\frac{\mathbf{K}\mathbf{q}}{\sqrt{d_k}}\right) $};
    \node[readout, right=8mm of attn, minimum width=10mm] (post)
    {MLP\\\scriptsize tanh};
    \node[io, right=4mm of post, minimum width=12mm] (out)
    {$\widehat{s}(\mathbf{y};\mathbf{u})$};

    \draw[->] (u)  -- node[dim, above, fill=none] {$m$} (branch);
    \draw[->] (xt) -- node[dim, above, fill=none] {$d$} (ff);
    \draw[->] (ff) -- node[dim, above, fill=none] {$2m_f$} (trunk);

    \draw[-] (branch.east) -- node[dim, above, fill=none] {%
      $\mathbf{K}\!\in\!\mathbb{R}^{S\times d_k}$} (attn.north |- branch.east);
    \draw[-] (branch.east) -- node[dim, below, fill=none] {%
      $\mathbf{V}\!\in\!\mathbb{R}^{S\times d_v}$} (attn.north |- branch.east);
    \draw[->] (attn.north |- branch.east) -- (attn.north);

    \draw[-] (trunk.east)  -- node[dim, above, fill=none] {%
      $\mathbf{q}\!\in\!\mathbb{R}^{d_k}$} (attn.south |- trunk.east);
    \draw[->] (attn.south |- trunk.east) -- (attn.south);

    \draw[->] (attn) -- node[dim, above, fill=none] {$d_v$} (post);
    \draw[->] (post) -- (out);

    \node[plabel, blue!55!black,   above=1mm of branch] {Branch};
    \node[plabel, orange!60!black, below=1mm of trunk]  {Trunk};

  \end{tikzpicture}
  \caption{KerONet architecture. The branch consumes the full sensor vector $\mathbf{u}\in \mathbb{R}^m$ and emits $S$
    key-value pairs ($\mathbf{K}, \mathbf{V}$); the trunk emits a query vector $\mathbf{q}$ from the lifted query
    coordinate $\mathbf{y}$. A single softmax-weighted readout combines them, followed by a small post-readout MLP.}
  \label{fig:keronet-arch}
\end{figure}

KerONet retains the branch-trunk decomposition of DeepONet
\citep{lu2021deeponet} and replaces the bilinear readout with a single
softmax-weighted readout. The architecture has four components: a
trunk network that encodes the query coordinate, a branch network that
encodes the input function, a softmax readout that combines them, and
a post-readout MLP that maps the readout output to the scalar
solution value (Figure \ref{fig:keronet-arch}).

\paragraph{Trunk network.} The trunk maps a query coordinate $\mathbf{y}$ to a
$d_k$-dimensional query vector via a random Fourier feature lift \citep{tancik2020fourier} and an MLP.
The Fourier feature lift is described by
\begin{equation*}
  \gamma(\mathbf{y}) = [\sin(2\pi \mathbf{B} \mathbf{y}), \cos(2\pi \mathbf{B} \mathbf{y})]
\end{equation*}
where entries of $\mathbf{B} \in \mathbb{R}^{m_f \times d}$ are
sampled from $\mathcal{N}(0, \sigma^2)$ at initialization and held
fixed during training, producing a $2m_f$-dimensional lift.

The lift is followed by an MLP with GELU activations \citep{hendrycks2016gaussian}, producing the query embeddings:
\begin{equation*}
  \mathbf{q} = \mathrm{MLP}_\mathrm{trunk}(\gamma(\mathbf{y})) \in \mathbb{R}^{d_k}.
\end{equation*}
The MLP has hidden dimension $h_\mathrm{trunk}$ and depth
$\ell_\mathrm{trunk}$, with the final linear layer projecting to
$d_k$.

\paragraph{Branch network.} The branch consumes the full sensor vector
$\mathbf{u} \in \mathbb{R}^m$ and produces $S$ key-value pairs:
\begin{equation*}
  \mathbf{f} = \mathrm{MLP}_\mathrm{branch}(\mathbf{u}) \in \mathbb{R}^{S(d_k + d_v)},
  \qquad
  [\mathbf{K}, \mathbf{V}] = \mathrm{reshape}(\mathbf{f}; (S, d_k + d_v)),
\end{equation*}
where $\mathbf{K} \in \mathbb{R}^{S \times d_k}$ contains the $S$ keys
and $\mathbf{V} \in \mathbb{R}^{S \times d_v}$ contains the $S$ values.
The MLP has hidden dimension $h_\mathrm{branch}$ and depth
$\ell_\mathrm{branch}$, with GELU activations and a final linear layer
mapping directly to the flattened $(S, d_k + d_v)$ output.

\paragraph{Softmax readout.} The readout computes a query-dependent weighted
combination of the branch values:
\begin{equation*}
  \boldsymbol{\alpha} = \mathrm{softmax}\!\left(\frac{\mathbf{K}\mathbf{q}}{\sqrt{d_k}}\right) \in \mathbb{R}^{S},
  \qquad
  \mathbf{r} = \mathbf{V}^\top \boldsymbol{\alpha} \in \mathbb{R}^{d_v}.
\end{equation*}
The softmax operates over the $S$ latent slots produced by the branch.
The readout introduces no additional learnable parameters: keys, values,
and query are produced as the terminal outputs of the branch and trunk
networks, and the softmax and weighted sum are parameter-free operations.

\paragraph{Post-readout MLP.} A small tanh-activated MLP maps the readout
output to a scalar, plus a learnable scalar bias:
\begin{equation*}
  \widehat{s}(\mathbf{y}; \mathbf{u}) = \mathrm{MLP}_\mathrm{post}(\mathbf{r}) + b_0 \in \mathbb{R}.
\end{equation*}
The post-MLP has hidden dimension $h_\mathrm{post}$, with two
hidden tanh layers and a linear output projection.

\paragraph{Universal approximation.} KerONet inherits the universal
approximation property of operator learning architectures: the bilinear
sub-architecture obtained by setting branch keys to constants reduces to
the simplex-bilinear form of \citet{kissas2022learning}, which is universal
via the normalization-preservation argument over \citet{chen1995universal}'s
bilinear universal approximation theorem. The full theorem and proof are
stated in Appendix \ref{app:uat} (Theorem~\ref{thm:keronet-uat}). The
theorem is an expressivity check: it confirms that the softmax readout
preserves universality, but, unlike the quantitative lower bounds
discussed in Section~\ref{sec:within-simple-readout}, gives no guidance
on accuracy, parameter efficiency, or optimization at a finite
budget.

\subsection{Baseline architectures}

We compare KerONet against three baselines: physics-informed DeepONet
\citep{wang2021pideeponet}, the Physics-Informed Transformer (PIT)
\citep{dossantos2023pit}, and PINTO \citep{boya2025pinto}. The choice is
set by training regime: PIT and PINTO are the
published attention architectures designed for pure physics-informed
training, and PI-DeepONet is the foundational non-attention baseline.
Attention-based operators trained with data-driven or hybrid objectives
\citep{cao2021galerkin, hao2023gnot, li2023oformer} would have to be
evaluated outside the regime they were designed for or would introduce
a training-regime confound (Appendix~\ref{app:baselines}). KerONet
differs from PIT and PINTO both in how the input function is encoded
(one global branch network versus per-sensor tokens) and in how sensor
information is mixed at each query (a single softmax readout versus
iterated cross-attention); our claims primarily concern the mixing axis
(Appendix~\ref{subapp:arch}). PIT and PINTO are implemented following their published specifications,
including the input-coordinate lifting methods specified in each paper. For PI-DeepONet, we adopt the modern variant
with random Fourier features \citep{tancik2020fourier} in the trunk,
following \citet{sojitra2026fedonet}, who report substantial
improvements over the bare-MLP trunk. We use this variant rather than the original to provide the strongest available PI-DeepONet baseline.
Hyperparameters are tuned independently for each PDE under our unified
training protocol (Section \ref{sec:methods}). Architectural details for each baseline and comparisons to KerONet are
given in Appendix \ref{app:baselines}.

\section{Methods}\label{sec:methods}
We evaluate four physics-informed neural operator architectures on five
canonical partial differential equations under a common training and
evaluation protocol. Each architecture learns a solution operator
$\mathcal{G}_\theta : u_0 \mapsto s$ that maps an input
function $u_0$ on the spatial domain $\mathcal{X}$ ($\mathcal{X} = [0, 1]$ in 1D,
$[0, 1]^2$ in 2D) to the full spatiotemporal solution
$s$ on $\mathcal{X} \times [0, 1]$. The input function plays the role
of an initial condition for the four periodic PDEs of Appendices \ref{subsec:adv}--\ref{subsec:ac2d} and a
forcing function for the diffusion-reaction PDE of Appendix \ref{subsec:dr}. All models are
trained without simulation data, using only the PDE residual and
initial/boundary conditions as supervision \citep{wang2021pideeponet}.

We use $m=80$ sensor locations to discretize the input function in
all 1D experiments, after \citet{boya2025pinto} (PINTO), and a uniform
$9 \times 9$ grid ($m = 81$) in 2D. We deliberately hold $m$ fixed
across architectures, so that no choice of sensor discretization can
favor one of them. The
branch network input is the sensor vector
$\mathbf{u} = (u_0(\mathbf{x}_1), \ldots, u_0(\mathbf{x}_m)) \in \mathbb{R}^m$ on a uniform
grid $\mathbf{x}_i \in \mathcal{X}$. Test trajectories are evaluated on a
$101 \times 101$ space-time grid in 1D ($10{,}201$ query points per input
function) and on a $64 \times 64$ spatial grid at $101$ times in 2D.
Input functions are drawn from a Gaussian Random Field (GRF) on the
periodic torus with covariance $C = \alpha\, (-\Delta + \tau^2 I)^{-\beta}$,
with $\alpha = 390{,}625$, $\tau = 5$, $\beta = 4$. We adopt GRF
inputs following the canonical operator-learning benchmark convention
established in prior work
\citep{li2021fno, hao2023gnot, li2023oformer}. For 2D Allen-Cahn, the
draw from the 2D GRF with the same covariance is scaled and bounded by
$\tanh$ so that the initial condition is a saturated two-phase field
(Appendix~\ref{subsec:ac2d}). Boundary conditions are homogeneous Dirichlet for the diffusion-reaction PDE and periodic for the advection, Burgers, and both Allen-Cahn PDEs.

\paragraph{Training protocol.} All four architectures are trained for $20{,}000$
iterations with the AdamW optimizer
\citep{loshchilov2019adamw} and a cosine learning rate schedule
\citep{loshchilov2017sgdr} starting at $1 \times 10^{-3}$ and decaying
to $1 \times 10^{-5}$. Weight decay is set to $1 \times 10^{-4}$ and
masked from biases and scaling parameters. Each 1D PDE uses $N = 80$
training input functions sampled from the GRF distribution, and 2D
Allen-Cahn uses $N = 3{,}200$ due to the far greater diversity of the 2D input family (Appendix~\ref{subsec:ac2d}). For each
input function, supervision points are sampled uniformly at random
within the spatiotemporal domain at training-data generation time and
held fixed throughout training. In 1D, these are $200$ initial-condition points along
$t = 0$, $50$ boundary-condition pairs at $(0, t_i)$ and $(1, t_i)$ for
the three periodic PDEs (or $100$ Dirichlet boundary points split between
$x = 0$ and $x = 1$ for the diffusion-reaction PDE), and $2{,}000$ PDE
residual collocation points within $[0, 1] \times [0, 1]$. In 2D, these
are $1{,}600$ initial-condition points at $t = 0$, $400$ boundary-condition
pairs on each pair of opposite faces ($(0, y, t)$ with $(1, y, t)$, and
$(x, 0, t)$ with $(x, 1, t)$), and $3{,}000$ PDE residual collocation
points within $[0, 1]^2 \times [0, 1]$.
At each training iteration, we sample a mini-batch of $14$ input functions
uniformly without replacement from the $N$ training functions and use
it for both the residual and boundary/initial-condition supervision
losses; sampling is independent across iterations. Each selected
function contributes its full set of supervision points to that
iteration's loss evaluation.

\paragraph{Hyperparameter optimization.} Each architecture is
hyperparameter-tuned independently per PDE using Optuna
\citep{akiba2019optuna} with the Tree-structured Parzen Estimator (TPE) sampler, optimizing mean
relative $L^2$ error on a held-out validation set of $100$ input
functions. For the random Fourier feature lifts used in KerONet and
PI-DeepONet, we set $\sigma = 0.5$ across all PDEs, following the
median pairwise distance heuristic \citep{rahimi2007random, garreau2018median}.
Each architecture's trainable parameter count $|\theta|$ is capped at a budget $M$,
with $M = 200{,}000$ in the main study and $M \in \{100{,}000,\ 300{,}000,\ 500{,}000\}$
in the parameter-budget study (Appendix~\ref{app:budget}); trials with $|\theta| > M$
are pruned at construction.
For each PDE, we allocate a minimum of $15$ non-pruned trials per
architecture, and continue optimization for that PDE until best-so-far
validation rel-$L^2$ has been unchanged (to within $\epsilon = 10^{-8}$)
for two consecutive non-pruned trials in every architecture; if any
architecture has not yet converged at the $15$-trial mark, all four
architectures are extended together to preserve matched search budgets.
1D Allen-Cahn converged at the base $15$ trials; Burgers required $16$
non-pruned trials, advection $19$, 2D Allen-Cahn $20$, and
diffusion-reaction $24$.
The full pruning protocol, search spaces, and per-cell convergence
figures appear in Appendix~\ref{app:hpo}.

\paragraph{Loss function.} All physics-informed training minimizes the
unweighted sum of a boundary/initial-condition loss and a PDE residual
loss:
\begin{equation*}
  \mathcal{L}(\theta) = \mathcal{L}_{\mathrm{bcs}}(\theta) +
  \mathcal{L}_{\mathrm{res}}(\theta).
\end{equation*}
We hold the relative loss weighting fixed across all architectures and
PDEs, following the unweighted-sum protocol of \citet{boya2025pinto},
to avoid introducing a tuned-protocol confound into the architectural
comparison; adaptive loss-weighting schemes could change the ranking
and are not investigated (Appendix~\ref{app:limitations}).
$\mathcal{L}_{\mathrm{bcs}}$ enforces both the initial condition
(at $t = 0$) and the boundary condition. For the periodic PDEs, the
boundary loss is a paired matching constraint between opposite
boundaries ($x = 0$ and $x = 1$; both face pairs in 2D) at sampled times. For the Dirichlet PDE,
the boundary loss is a direct point match against the prescribed
boundary values. $\mathcal{L}_{\mathrm{res}}$ is the mean-squared PDE
residual at the per-input-function pool of collocation points
described under Training protocol.

\paragraph{Accuracy evaluation.} Each (architecture, PDE) cell is
trained and evaluated with five training seeds. Each seed independently re-rolls the GRF training-data
realization, the per-iteration mini-batch sampling indices, and the
model-parameter initialization, so reported variance reflects the
combined effect of all three sources of randomness. The test set used
for accuracy reporting is a fresh draw of $100$ input functions from
the GRF distribution, generated with a different RNG seed than the
validation set used during hyperparameter optimization (HPO); no input function appears in both the
HPO validation set and the evaluation test set. Reference solutions
for the test trajectories are computed with the numerical solvers
described in each PDE subsection of Appendix~\ref{app:problems}.
Accuracy is measured by the per-sample relative $L^2$ error
\begin{equation*}
  e_i = \frac{\| \widehat{s}_i - s_i \|_2}{\| s_i \|_2},
\end{equation*}
averaged over the $100$ test input functions and five seeds; the $\pm$ value is the sample
standard deviation of the five per-seed means. Pairwise comparisons
against KerONet are reported as bootstrap $95\%$ confidence intervals
on the difference of per-seed mean rel-$L^2$ errors
(Table~\ref{tab:pairwise} in Appendix~\ref{app:per-pde}). With $n = 5$
seeds, paired hypothesis tests have limited power; we therefore rely
on confidence intervals and direction-of-effect reporting.

\paragraph{Computational evaluation.} In addition to accuracy, we
report wall-clock training time on a single 24GB NVIDIA RTX 4090 GPU and
parameter counts (Appendix~\ref{app:per-pde}) for each
(architecture, PDE) configuration at its tuned hyperparameter setting.
We also report per-query inference
cost analytically as a function of architecture-specific
hyperparameters in Appendix \ref{app:complexity}.

\section{Results \& Discussion}
\begin{figure}
  \centering
  \includegraphics[width=\linewidth]{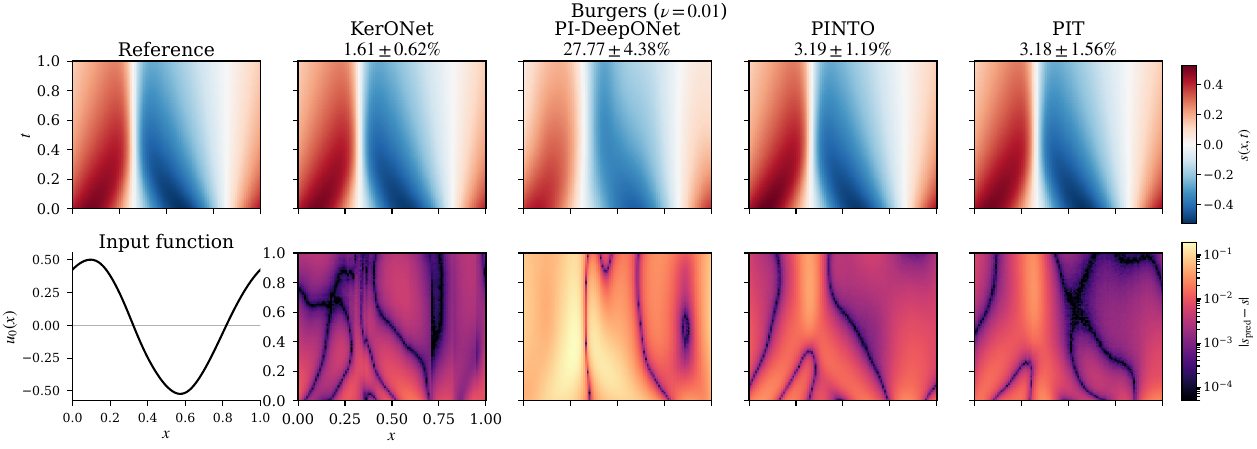}
  \includegraphics[width=\linewidth]{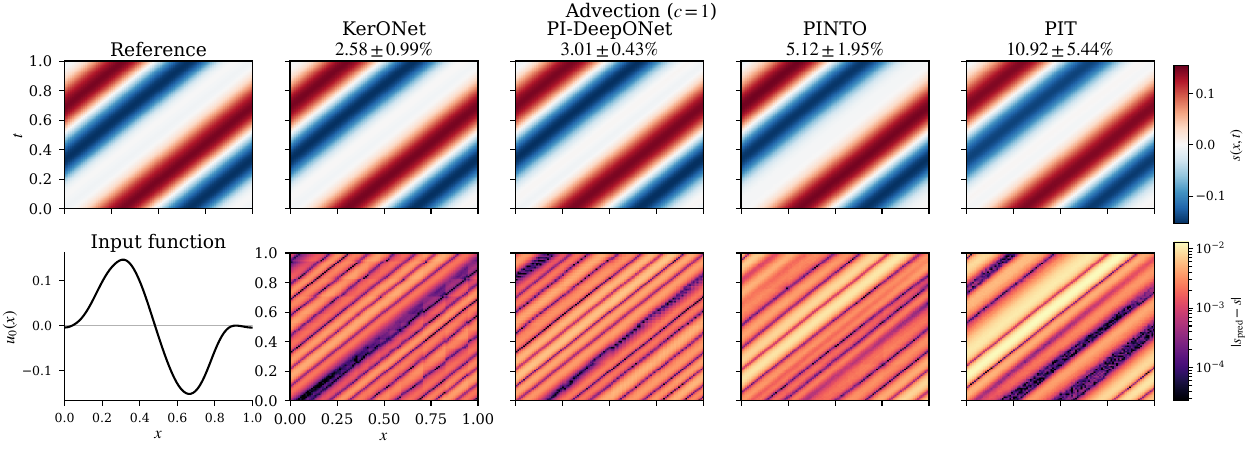}
  \caption{Spatiotemporal predictions (one training seed) and absolute errors of each architecture for an example input function of the Burgers (top) and advection (bottom) equations. Panel titles give rel-$L^2$ on this input (mean $\pm$ std over five seeds). 1D Allen-Cahn and diffusion-reaction are shown in Appendix~\ref{app:per-pde}.}
  \label{fig:solution_panels}
\end{figure}

We evaluate all four architectures on five PDEs under the
shared training and evaluation protocol described in the previous
section. Section~\ref{sec:headline}
reports the headline numbers at a $200{,}000$-parameter budget; subsequent subsections develop comparisons of KerONet to the baseline architectures.
Figure~\ref{fig:solution_panels} provides example spatiotemporal predictions and absolute errors for each architecture, Table~\ref{tab:main_results} reports summary accuracy metrics, and Table~\ref{tab:train_time} reports training times.
Additional figures and detailed per-PDE breakdowns appear in Appendix~\ref{app:per-pde}. Our findings are broadened to other parameter budgets in Appendix~\ref{app:budget} and we compare our results to published values in Appendix~\ref{app:compare}. All code for this work can be found in the public GitHub repository\footnote{\url{https://github.com/sddale/keronet}}.

\begin{table}[h]
  \centering
  \caption{Mean per-sample relative $L^2$ error (\%) on the five PDEs,
    aggregated across five training seeds and $100$ test input functions per
    seed. The $\pm$ value reports the (sample) standard deviation of
    per-seed mean errors. Bold: lowest mean error per PDE, and any
    architecture statistically indistinguishable from it. Every other difference from KerONet has a
    $95\%$ paired-bootstrap CI excluding zero, with all five seeds
    favoring KerONet (Table~\ref{tab:pairwise} in Appendix~\ref{app:per-pde}).}
  \label{tab:main_results}
  \begin{tabular}{lccccc}
    \toprule
    Method      & Burgers                  & Advection                & \begin{tabular}[b]{@{}c@{}}Diffusion-\\reaction\end{tabular} & \begin{tabular}[b]{@{}c@{}}Allen-Cahn\\(1D)\end{tabular} & \begin{tabular}[b]{@{}c@{}}Allen-Cahn\\(2D)\end{tabular} \\
    \midrule
    PI-DeepONet & 23.44 $\pm$ 2.51         & \textbf{1.89 $\pm$ 0.28} & \textbf{0.69 $\pm$ 0.08}                                     & 7.54 $\pm$ 9.78                                          & 15.92 $\pm$ 1.05                                         \\
    PIT         & 7.06 $\pm$ 1.54          & 6.59 $\pm$ 2.66          & 2.00 $\pm$ 0.67                                              & 5.72 $\pm$ 3.76                                          & 12.15 $\pm$ 1.83                                         \\
    PINTO       & 6.17 $\pm$ 1.66          & 3.42 $\pm$ 0.51          & 1.56 $\pm$ 0.51                                              & 3.48 $\pm$ 2.93                                          & \textbf{6.31 $\pm$ 0.29}                                 \\
    KerONet     & \textbf{3.13 $\pm$ 0.58} & \textbf{1.89 $\pm$ 0.26} & \textbf{0.63 $\pm$ 0.04}                                     & \textbf{1.31 $\pm$ 0.12}                                 & \textbf{6.41 $\pm$ 0.11}                                 \\
    \bottomrule
  \end{tabular}
\end{table}

\begin{table}[h]
  \centering
  \caption{Mean per-seed wall-clock training time (s) on the five PDEs, for
    a full $20{,}000$-iteration run at each architecture's HPO-selected
    configuration on a single NVIDIA RTX 4090, including JIT
    compilation. The $\pm$ value reports the (sample) standard deviation
    over the five training seeds. The last two columns give each
    architecture's total GPU-hours over the five PDEs for hyperparameter
    optimization (HPO) and five-seed evaluation (Eval.); over all four
    architectures these total $78.0$ and $17.1$ GPU-hours. The lowest
    value of the three attention architectures in each column is in bold.}
  \label{tab:train_time}
  \setlength{\tabcolsep}{3pt}
  \begin{tabular*}{\textwidth}{@{\extracolsep{\fill}}lccccccc}
    \toprule
    & \multicolumn{5}{c}{Training time per seed (s)} & \multicolumn{2}{c}{GPU-hours}                                                                                                                                                                                                                      \\
    \cmidrule(lr){2-6} \cmidrule(lr){7-8}
    Method      & Burgers                                        & Advection                     & \begin{tabular}[b]{@{}c@{}}Diffusion-\\reaction\end{tabular} & \begin{tabular}[b]{@{}c@{}}Allen-Cahn\\(1D)\end{tabular} & \begin{tabular}[b]{@{}c@{}}Allen-Cahn\\(2D)\end{tabular} & HPO           & Eval.         \\
    \midrule
    PI-DeepONet & 95 $\pm$ 6                                     & 84 $\pm$ 5                    & 137 $\pm$ 6                                                  & 160 $\pm$ 5                                              & 324 $\pm$ 6                                              & 7.35          & 1.11          \\
    \midrule
    PIT         & 854 $\pm$ 11                                   & 231 $\pm$ 13                  & 508 $\pm$ 8                                                  & 572 $\pm$ 10                                             & 2{,}509 $\pm$ 22                                         & 29.84         & 6.49          \\
    PINTO       & 1{,}000 $\pm$ 11                               & 555 $\pm$ 13                  & 653 $\pm$ 12                                                 & 645 $\pm$ 11                                             & 2{,}573 $\pm$ 20                                         & 31.88         & 7.54          \\
    KerONet     & \textbf{280 $\pm$ 5}                           & \textbf{127 $\pm$ 9}          & \textbf{216 $\pm$ 8}                                         & \textbf{310 $\pm$ 7}                                     & \textbf{491 $\pm$ 8}                                     & \textbf{8.92} & \textbf{1.98} \\
    \bottomrule
  \end{tabular*}
\end{table}

\subsection{Headline results}\label{sec:headline}

KerONet achieves the lowest mean rel-$L^2$ error on Burgers and
1D Allen-Cahn (Table~\ref{tab:main_results}), and is statistically tied
with PI-DeepONet on advection and diffusion-reaction and with PINTO on
2D Allen-Cahn. The two iterated-attention architectures
(PINTO, PIT) trail KerONet on every 1D PDE, with all five seeds favoring
KerONet in every comparison (Table~\ref{tab:pairwise} in
Appendix~\ref{app:per-pde}); in 2D, PIT
trails KerONet on all five seeds and PINTO matches it. KerONet is also
the fastest of the three attention architectures on every PDE,
training $1.8$--$5.2\times$ faster than PIT and PINTO
(Table~\ref{tab:train_time}).

\subsection{KerONet outperforms iterated cross-attention on every 1D PDE}\label{sec:keronet-wins}

KerONet is more accurate than both iterated-attention architectures on
every 1D PDE, showing lower per-seed rel-$L^2$ error across all five
seeds. The bootstrap $95\%$ confidence intervals all exclude zero
(Table~\ref{tab:pairwise}). The cross-PDE consistency of this finding rules out the natural
counter-hypothesis that PINTO and PIT happen to be poorly suited to
some specific PDE: in 1D, KerONet gives the lowest rel-$L^2$ whether the PDE
is linear hyperbolic (advection), nonlinear with near-shock formation
(Burgers), parabolic with smooth diffusion (diffusion-reaction), or bistable with
phase fronts (Allen-Cahn). The result holds across the parameter-budget
study (Appendix~\ref{app:budget}): on Burgers and 1D Allen-Cahn, KerONet
is the most accurate architecture at every budget from $100$k to $500$k.

\subsection{In 2D, KerONet ties PINTO: initial-condition fit versus learned dynamics}\label{sec:2d}
On 2D Allen-Cahn, KerONet is again more accurate than PIT on all five
seeds, and it is statistically tied with PINTO ($95\%$ CI on PINTO $-$ KerONet $[-0.40, +0.16]$\,pp; KerONet is more accurate on $3$
of $5$ seeds). PINTO reaches this accuracy with $5.2\times$ KerONet's
training time per run (Table~\ref{tab:train_time}) and $4.5\times$ its HPO compute ($11.6$ vs.\ $2.6$ GPU-hours), and the two remain tied at $500$k
(Appendix~\ref{app:budget}).
\begin{figure}
  \centering
  \includegraphics[width=0.8\textwidth]{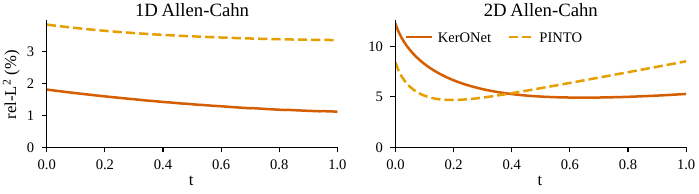}
  \caption{Rel-$L^2$ error of the predicted snapshot $s(\cdot, t)$ versus
    time for KerONet and PINTO on 1D (left) and 2D (right) Allen-Cahn,
    averaged over test inputs and seeds.}
  \label{fig:ac_error_by_time}
\end{figure}

The tie combines two different error profiles
(Figure~\ref{fig:ac_error_by_time}). KerONet's error is highest at
$t = 0$ ($12.2\%$, against PINTO's $8.4\%$) and falls to about $5\%$
from $t \approx 0.5$ on, while PINTO's is smallest near $t = 0.2$ and
grows to $8.5\%$ at $t = 1$, against KerONet's $5.3\%$. PINTO reconstructs the
initial condition more accurately; KerONet better captures the
interface dynamics that follow. This contrasts with 1D Allen-Cahn, where both architectures show a shallow negative slope across time (KerONet $1.81\%$ vs.\ PINTO $3.85\%$ at $t = 0$, $1.12\%$ vs.\ $3.37\%$
at $t = 1$), and KerONet leads throughout. This suggests that the
$t = 0$ deficit stems from the simple branch network we use, the
encoding axis of Appendix~\ref{subapp:arch}, rather than from the
softmax readout this work concerns. Iterated cross-attention thus
does not improve on KerONet's single-softmax readout in any of the
physical regimes our benchmark covers, and where it matches KerONet on average,
it does so at several times the cost.

\subsection{KerONet's advantage over the bilinear readout is PDE-dependent}\label{sec:within-simple-readout}

KerONet's softmax readout matches or exceeds the accuracy of
PI-DeepONet's bilinear readout on every PDE. KerONet wins decisively on Burgers ($\sim7.5\times$ lower error),
1D Allen-Cahn ($\sim5.8\times$ lower error), and 2D
Allen-Cahn ($\sim2.5\times$ lower error); on
advection and diffusion-reaction the two architectures are
statistically indistinguishable ($95\%$ CIs on the difference bracket
zero). This pattern is consistent with the
distinction between linear and nonlinear reconstruction established
for supervised operator learning by \citet{seidman2022nomad} and
\citet{lanthaler2023nonlinear}, which we apply here to the two
readouts.

PI-DeepONet's bilinear readout has the form
\begin{equation*}
  \widehat{s}(\mathbf{y}; \mathbf{u})
  = \sum_{j=1}^{p} b_j(\mathbf{u})\, t_j(\mathbf{y}) + b_0,
\end{equation*}
where $\{t_j(\mathbf{y})\}$ is a $\mathbf{u}$-independent basis
parameterized by the trunk and $\{b_j(\mathbf{u})\}$ are
$\mathbf{u}$-dependent coefficients. The universal approximation
theorem of \citet{chen1995universal} establishes that for any
continuous nonlinear operator and any $\epsilon > 0$, there exists a
finite basis size $p$ for which this form approximates the operator
to within $\epsilon$. At finite $p$, however, this is a linear
reconstruction: every prediction lies in the same $p$-dimensional
subspace, so the error is bounded below by how well that subspace
can approximate the solution manifold
$\{\mathcal{G}(u_0) : u_0 \in \mathcal{U}\}$ of the input family $\mathcal{U}$, as measured
by its Kolmogorov $n$-width \citep{kolmogorov1936, seidman2022nomad}
or by the tail eigenvalues of the output covariance
\citep{lanthaler2022error, lanthaler2023nonlinear}. Operators whose
solution manifolds vary smoothly with the input function admit
efficient fixed-basis approximation. Operators whose outputs contain
features localized at spatiotemporal positions that depend on the
input function do not: these lower bounds decay slowly with $p$,
since the basis must support localization at any of many possible
feature positions. \citet{lanthaler2023nonlinear} prove this for
DeepONet on linear advection with discontinuous inputs and on
inviscid Burgers.

KerONet's softmax readout, by contrast, has the form
\begin{equation*}
  \widehat{s}(\mathbf{y}; \mathbf{u})
  = \mathrm{MLP}\!\left(\sum_{j=1}^{S} \alpha_j(\mathbf{u}, \mathbf{y})\, \mathbf{v}_j(\mathbf{u})\right) + b_0,
  \qquad
  \boldsymbol{\alpha}(\mathbf{u}, \mathbf{y})
  = \mathrm{softmax}\!\left(\frac{\mathbf{K}(\mathbf{u})\, \mathbf{q}(\mathbf{y})}{\sqrt{d_k}}\right),
\end{equation*}
where $\boldsymbol{\alpha}(\mathbf{u}, \mathbf{y}) \in \mathbb{R}^{S}$
is the vector of softmax weights and $\alpha_j$ denotes its $j$-th
component. The basis-expansion structure mirrors PI-DeepONet's
bilinear readout, with one difference: the coefficient
$\alpha_j(\mathbf{u}, \mathbf{y})$ is a function of \emph{both} the
input $\mathbf{u}$ and the query $\mathbf{y}$, where PI-DeepONet's
$b_j(\mathbf{u})$ depends only on $\mathbf{u}$. The functions
$\mathbf{y} \mapsto \alpha_j(\mathbf{u}, \mathbf{y})$ therefore vary
with the input, so the prediction is not confined to a fixed
subspace and the lower bounds above do not directly apply. This is
the nonlinear reconstruction of \citet{lanthaler2023nonlinear},
here realized by a softmax over input-dependent keys rather than by
shift-DeepONet's input-dependent trunk shifts; the empirically motivated post-readout MLP
adds a further nonlinear decoding step, but is not required for this analysis (Appendix~\ref{app:ablation}). Within this framework, the softmax lets the architecture selectively activate different value slots for
different queries, localizing its representation in regions of
$(\mathbf{u}, \mathbf{y})$-space where the operator's output has
features whose locations vary with the input function.
Appendix~\ref{app:per-pde} applies this interpretation in per-PDE
detail.

\paragraph{The same structure orders iterated attention against PI-DeepONet.}
PIT and PINTO also reconstruct nonlinearly, and their ranking against
PI-DeepONet follows the same pattern: they outperform it where
input-dependent localized features dominate (Burgers and 2D Allen-Cahn),
trail it on the smooth advection and diffusion-reaction operators, and
are statistically inseparable from it on 1D Allen-Cahn. Their accuracy
changes little across this transition (PINTO: $3.42\%$ on advection,
$3.48\%$ on 1D Allen-Cahn), so their query-dependent mixing handles
localization but costs absolute accuracy where a fixed basis suffices.
KerONet is the only architecture that is best or statistically tied for
best on every PDE; Appendix~\ref{app:per-pde} gives per-PDE detail.

\subsection{Reproducibility across seeds}
Beyond mean accuracy, KerONet exhibits substantially tighter
seed-to-seed variability than the iterated-attention architectures
(Tables~\ref{tab:main_results} and~\ref{tab:budget_acc}, $\pm$ columns) on every PDE in our
benchmark. PI-DeepONet does so only on
advection and diffusion-reaction: its Burgers spread exceeds both
iterated-attention architectures', and one of its five 1D Allen-Cahn seeds
fails ($25.0\%$, against $2.8$--$3.5\%$ for the other four). The gap between KerONet and PIT ranges from
$\sim3\times$ on Burgers ($\pm 0.58\%$ vs.\ $\pm 1.54\%$) to
$\sim30\times$ on 1D Allen-Cahn ($\pm 0.12\%$ vs.\ $\pm 3.76\%$); the
KerONet-vs-PINTO gap follows the same pattern. KerONet's across-seed
variability is typically of the same
magnitude as test-set sampling noise. The iterated-attention
architectures' variability, by contrast, is wide enough on several
cells (PIT/1D Allen-Cahn at $\pm 3.76\%$, PINTO/1D Allen-Cahn at $\pm
  2.93\%$, PIT/advection at $\pm 2.66\%$) that the across-seed standard
deviation reaches a substantial fraction of the architecture's mean
error.

\subsection{Computational cost}\label{sec:cost}
Table~\ref{tab:train_time} reports the per-seed training time at each architecture's HPO-selected configuration on the five PDEs,
together with the GPU-hours for hyperparameter optimization and evaluation ($5$ PDEs $\times$ $4$ architectures $\times$ $5$ seeds);
the same metrics are given for the other evaluated parameter budgets in Appendix~\ref{app:budget}. KerONet is $1.8$--$5.1\times$ and $2.1$--$5.2\times$ faster
than PIT and PINTO, respectively, with the largest speedups on 2D
Allen-Cahn, consistent with the per-query inference-cost analysis in Appendix~\ref{app:complexity}.
Across every evaluated budget from $100$k to $500$k
(Appendix~\ref{app:budget}), the speedups are $1.8$--$7.2\times$ over
PIT and $2.1$--$7.4\times$ over PINTO.

\section{Conclusion}\label{sec:conclusion}
We introduced KerONet, a minimal-modification extension of PI-DeepONet
that replaces the bilinear readout with a single softmax-weighted readout
while preserving the branch-trunk decomposition, and proved, as an expressivity check, that it inherits universal approximation via reduction to a
simplex-bilinear form (Theorem~\ref{thm:keronet-uat}). Empirically,
across five canonical PDEs spanning linear transport, nonlinear near-shock formation, smooth
diffusion, bistable phase fronts, and curvature-driven interface motion, KerONet's single softmax readout
matches or exceeds the accuracy of iterated cross-attention on every
PDE and at every parameter budget we evaluate: it outperforms PINTO and PIT on every 1D PDE, with
all five seeds favoring KerONet on every cell, and in 2D it outperforms
PIT and is statistically tied with PINTO, a tie that reflects PINTO's closer fit to the initial condition and KerONet's closer fit to the dynamics that follow.
Iterated cross-attention does provide a real advantage over PI-DeepONet
on Burgers, where the heterogeneous test-set distribution challenges
a fixed bilinear basis at our parameter budgets, and on 2D Allen-Cahn,
but KerONet's single softmax readout captures the same advantage with higher reproducibility
and $2.3$--$7.4\times$ faster training.
Iterated cross-attention architectures do not justify
their additional complexity in the regimes our benchmarks cover.

\paragraph{Limitations and future work.}
Our benchmarks use fixed, uniform sensor grids on unit domains in one
and two spatial dimensions. Three-dimensional problems, irregular
geometries, and variable, shifted, or sparse sensor sets are untested,
as is sensitivity to the sensor count $m$, which we hold fixed across
architectures following \citet{boya2025pinto}.
An attention-based branch encoder is well-motivated in the operator-learning literature \citep{prasthofer2022vidon, tretiakov2025setonet}, would lift KerONet's fixed sensor count constraint, and could close its 2D initial-condition deficit while preserving the single-softmax readout and asymptotic per-query costs; we leave this modification to future work.
Our readout ablation (Appendix~\ref{app:ablation}) removes the
post-readout MLP, but uniform-weight and softmax-free readouts
\citep{cao2021galerkin} are untested, so the contribution of the
softmax is not fully separated from that of the key-value slot
structure. All architectures share the unweighted loss sum of
\citet{boya2025pinto}; alternative loss-balancing schemes are untested,
as are parameter budgets outside $100$k--$500$k. Additional
limitations are included in Appendix~\ref{app:limitations}.

\paragraph{Acknowledgements.}
We acknowledge the Colorado School of Mines Center for Hydrate Research industry consortium for funding this work.

\bibliographystyle{unsrtnat}
\bibliography{references}


\appendix
\let\appendixsection\section
\renewcommand{\section}{\FloatBarrier\appendixsection}

\section{Notation}\label{app:notation}

This appendix lists the symbols used throughout the paper, grouped by
role across Tables~\ref{tab:notation_problem}--\ref{tab:notation_grf}.
Architecture-specific symbols are organized by the architecture they
belong to; symbols shared across architectures are factored into their
own tables (MLP geometry; multi-head attention) to avoid duplication.
We use bold for vectors and matrices and plain italic for scalars.
Symbols local to the universal approximation theorem
(Appendix~\ref{app:uat}) are defined within that appendix and not
duplicated here. Symbols not listed have their conventional mathematical meanings:
$\Delta$ for the Laplacian, $I$ for the identity operator,
$\mathcal{O}(\cdot)$ for big-$O$ asymptotic notation,
$\mathbb{R}^n$ for $n$-dimensional real-valued vectors, and
$\mathcal{N}(\mu, \sigma^2)$ for the normal distribution with mean
$\mu$ and variance $\sigma^2$.

\begin{table}[h!]
  \centering
  \caption{Problem setup.}
  \label{tab:notation_problem}
  \begin{tabularx}{\linewidth}{lX}
    \toprule
    Symbol                                 & Description                                                                 \\
    \midrule
    $u_0$                                  & Input function (initial condition or forcing)                               \\
    $s(x, t)$                              & PDE solution                                                                \\
    $\mathcal{N}[s]$                       & PDE differential operator                                                   \\
    $\mathcal{G}$                          & Solution operator $u_0 \mapsto s$                                           \\
    $\widehat{s}(\mathbf{y};\,\mathbf{u})$ & Learned operator output (scalar)                                            \\
    $\mathbf{u}$                           & Sensor vector $(u_0(x_1), \ldots, u_0(x_m)) \in \mathbb{R}^m$               \\
    $\mathbf{y}$                           & Query coordinate: $(x, t)$ in 1D, $(x, y, t)$ in 2D                         \\
    $x_i$                                  & Sensor locations, $i = 1, \ldots, m$                                        \\
    $m$                                    & Sensor count ($m = 80$ in 1D, $81$ in 2D)                                   \\
    $d$                                    & Dimension of the query coordinate $\mathbf{y}$ ($d = 2$ in 1D, $3$ in 2D)   \\
    $\Omega$                               & PDE space-time domain ($\mathbf{y} \in \Omega$)                             \\
    $\mathcal{X}$                          & Spatial domain ($[0, 1]$ in 1D, $[0, 1]^2$ in 2D)                           \\
    $N$                                    & Number of training input functions ($N = 80$ in 1D, $3{,}200$ in 2D)        \\
    $|\theta|$                             & Number of trainable parameters                                              \\
    $M$                                    & Parameter budget, the cap on $|\theta|$ ($M = 200{,}000$ in the main study) \\
    \bottomrule
  \end{tabularx}
\end{table}

\begin{table}[h!]
  \centering
  \caption{Input-coordinate lifting.}
  \label{tab:notation_lift}
  \begin{tabularx}{\linewidth}{lX}
    \toprule
    Symbol               & Description                                                                                                          \\
    \midrule
    $\gamma(\mathbf{y})$ & Lifted query coordinate. Random Fourier features for KerONet and PI-DeepONet; sinusoidal positional encoding for PIT \\
    $\mathbf{B}$         & Random Fourier feature matrix $\in \mathbb{R}^{m_f \times d}$                                                        \\
    $m_f$                & Number of Fourier features                                                                                           \\
    $\sigma$             & Random Fourier feature bandwidth ($\sigma = 0.5$)                                                                    \\
    $p_\mathrm{e}$       & Sinusoidal positional-encoding dimension (PIT)                                                                       \\
    \bottomrule
  \end{tabularx}
\end{table}

\begin{table}[h!]
  \centering
  \caption{MLP geometry. Shared between KerONet and PI-DeepONet.}
  \label{tab:notation_mlp}
  \begin{tabularx}{\linewidth}{lX}
    \toprule
    Symbol                                     & Description                                      \\
    \midrule
    $h_\mathrm{trunk},\,\ell_\mathrm{trunk}$   & Trunk MLP hidden dimension and depth             \\
    $h_\mathrm{branch},\,\ell_\mathrm{branch}$ & Branch MLP hidden dimension and depth            \\
    $h_\mathrm{post}$                          & Post-readout MLP hidden dimension (KerONet only) \\
    \bottomrule
  \end{tabularx}
\end{table}

\begin{table}[h!]
  \centering
  \caption{KerONet-specific symbols.}
  \label{tab:notation_keronet}
  \begin{tabularx}{\linewidth}{lX}
    \toprule
    Symbol                & Description                                                  \\
    \midrule
    $\mathbf{q}$          & Query vector $\in \mathbb{R}^{d_k}$ (trunk output)           \\
    $\mathbf{K}$          & Key matrix $\in \mathbb{R}^{S \times d_k}$ (branch output)   \\
    $\mathbf{V}$          & Value matrix $\in \mathbb{R}^{S \times d_v}$ (branch output) \\
    $\mathbf{v}_j$        & $j$-th row of $\mathbf{V}$ (the $j$-th value vector)         \\
    $\boldsymbol{\alpha}$ & Softmax attention weights $\in \mathbb{R}^{S}$               \\
    $\alpha_j$            & $j$-th component of $\boldsymbol{\alpha}$                    \\
    $\mathbf{r}$          & Readout output vector $\in \mathbb{R}^{d_v}$                 \\
    $S$                   & Number of latent slots                                       \\
    $d_k$                 & Key (and query) dimension                                    \\
    $d_v$                 & Value dimension                                              \\
    $b_0$                 & Output bias (scalar)                                         \\
    \bottomrule
  \end{tabularx}
\end{table}

\begin{table}[h!]
  \centering
  \caption{PI-DeepONet-specific symbols.}
  \label{tab:notation_pideeponet}
  \begin{tabularx}{\linewidth}{lX}
    \toprule
    Symbol                    & Description                                                             \\
    \midrule
    $b_j(\mathbf{u})$         & $j$-th component of the branch output (scalar function of $\mathbf{u}$) \\
    $t_j(\gamma(\mathbf{y}))$ & $j$-th component of the trunk output (scalar function of $\mathbf{y}$)  \\
    $p$                       & Basis count (number of branch and trunk output components)              \\
    $b_0$                     & Output bias (scalar)                                                    \\
    \bottomrule
  \end{tabularx}
\end{table}

\begin{table}[h!]
  \centering
  \caption{Multi-head attention. Shared between PIT and PINTO.}
  \label{tab:notation_mha}
  \begin{tabularx}{\linewidth}{lX}
    \toprule
    Symbol             & Description                                         \\
    \midrule
    $\mathbf{W}_Q,\,\mathbf{W}_K,\,\mathbf{W}_V,\,\mathbf{W}_O$
                       & Query, key, value, and output projection operators. \\
    $d_\mathrm{model}$ & Model embedding dimension                           \\
    $d_k$              & Key dimension                                       \\
    $n_\mathrm{heads}$ & Number of attention heads                           \\
    $\mathrm{MHA}$     & Multi-head cross-attention block                    \\
    \bottomrule
  \end{tabularx}
\end{table}

\begin{table}[h!]
  \centering
  \caption{PIT-specific symbols.}
  \label{tab:notation_pit}
  \begin{tabularx}{\linewidth}{lX}
    \toprule
    Symbol                          & Description                                                                    \\
    \midrule
    $\phi$                          & Query encoder MLP                                                              \\
    $\psi$                          & Sensor encoder MLP                                                             \\
    $\mathbf{z}^{(\ell)}$           & Block-$\ell$ query representation $\in \mathbb{R}^{1 \times d_\mathrm{model}}$ \\
    $\widehat{\mathbf{z}}^{(\ell)}$ & Layer-normalized block input                                                   \\
    $\mathbf{Y}$                    & Sensor-token matrix $\in \mathbb{R}^{m \times d_\mathrm{model}}$
    (output of $\psi$)                                                                                               \\
    $\mathrm{LayerNorm}$            & Pre-norm applied to each block input                                           \\
    $L_\mathrm{b}$                  & Number of cross-attention blocks                                               \\
    \bottomrule
  \end{tabularx}
\end{table}

\begin{table}[h!]
  \centering
  \caption{PINTO-specific symbols.}
  \label{tab:notation_pinto}
  \begin{tabularx}{\linewidth}{lX}
    \toprule
    Symbol                            & Description                                                    \\
    \midrule
    $\mathbf{q}^{(\ell)}$             & Block-$\ell$ query representation (CAU iterate)                \\
    $\widetilde{\mathbf{q}}^{(\ell)}$ & Mid-block query representation (after attention,
    before FFN)                                                                                        \\
    $\mathrm{BPE},\,\mathrm{BVE},\,\mathrm{QPE}$
                                      & Boundary-position, boundary-value, and query-position encoders \\
    $\mathrm{FFN}$                    & Per-CAU feed-forward sublayer                                  \\
    $L_\mathrm{c}$                    & Number of cross-attention units (CAUs)                         \\
    \bottomrule
  \end{tabularx}
\end{table}

\begin{table}[h!]
  \centering
  \caption{Loss and evaluation.}
  \label{tab:notation_loss}
  \begin{tabularx}{\linewidth}{lX}
    \toprule
    Symbol                     & Description                          \\
    \midrule
    $\mathcal{L}$              & Total physics-informed loss          \\
    $\mathcal{L}_\mathrm{bcs}$ & Boundary- and initial-condition loss \\
    $\mathcal{L}_\mathrm{res}$ & PDE residual loss                    \\
    $e_i$                      & Per-sample relative $L^2$ error      \\
    \bottomrule
  \end{tabularx}
\end{table}

\begin{table}[h!]
  \centering
  \caption{Gaussian Random Field (input-function distribution).}
  \label{tab:notation_grf}
  \begin{tabularx}{\linewidth}{lX}
    \toprule
    Symbol   & Description                         \\
    \midrule
    $C$      & Covariance operator
    $\alpha\, (-\Delta + \tau^2 I)^{-\beta}$       \\
    $\alpha$ & Amplitude ($\alpha = 390{,}625$)    \\
    $\tau$   & Length-scale parameter ($\tau = 5$) \\
    $\beta$  & Smoothness exponent ($\beta = 4$)   \\
    \bottomrule
  \end{tabularx}
\end{table}
\FloatBarrier

\section{Universal Approximation Theorem for KerONet}
\label{app:uat}

We verify that KerONet inherits the universal approximation property standard
for operator learning architectures, by exhibiting simplex-bilinear forms as
a parameter-restricted sub-architecture.

\paragraph{Proof sketch.} The argument is by reduction to a
known-universal sub-architecture. Setting the branch keys to a
constant, $\mathbf{u}$-independent value reduces KerONet's softmax readout to the simplex-bilinear form
$\sum_{\ell=1}^S t_\ell(\mathbf{y})\, c_\ell(\mathbf{u})$, where
$t_\ell$ are produced by softmax of the trunk output and $c_\ell$
are continuous value functionals approximated by the branch. This is the form whose universality on
continuous operators is established by
\citet{kissas2022learning}, Theorem~2. The trunk and branch MLPs
are approximated by Cybenko--Hornik universal approximation
\citep{cybenko1989approximation, hornik1989multilayer}, the value
functionals $c_\ell$ are encoded via sensor evaluations
\citep{chen1995universal}, and a small open-simplex perturbation
keeps the trunk's log-weight targets bounded. Universality of the
full KerONet follows a fortiori, since its parameter space contains
the restricted form. The formal statement, supporting lemma, and
complete proof follow below.

\subsection{Setup}

Let $\mathcal{X} \subset \mathbb{R}^{d_x}$ and $\mathcal{Y} \subset \mathbb{R}^{d_y}$
be compact, and let $\mathcal{U} \subset C(\mathcal{X}; \mathbb{R})$ be a compact
set of input functions. Let $\mathcal{G}: \mathcal{U} \to C(\mathcal{Y}; \mathbb{R})$
be a continuous nonlinear operator.

For $m \in \mathbb{N}$, let $\{x_i\}_{i=1}^m \subset \mathcal{X}$ be sensor locations.
The \emph{sensor encoding} of $u \in \mathcal{U}$ is
$\mathbf{u}_{1:m} := (u(x_1), \ldots, u(x_m)) \in \mathbb{R}^m$.
Let $K_m := \{\mathbf{u}_{1:m} : u \in \mathcal{U}\} \subset \mathbb{R}^m$ denote
the image of the sensor encoding. Since $\mathcal{U}$ is compact and the sensor
evaluation map $u \mapsto \mathbf{u}_{1:m}$ is continuous, $K_m$ is compact.

Fix architectural hyperparameters $S \in \mathbb{N}$ (slot count) and
$d_k, d_v \in \mathbb{N}$ (key, value dimensions). Let
$\Delta_S := \{\mathbf{p} \in \mathbb{R}^S_{\geq 0} : \sum_\ell p_\ell = 1\}$
denote the probability simplex in $\mathbb{R}^S$.

A KerONet architecture is the parametric map
\begin{equation}
  \widehat{\mathcal{G}}_\theta(u)(y) = \mathrm{MLP}_{\text{post}}\!\left(
  \sum_{\ell=1}^{S} \alpha_\ell(\mathbf{u}_{1:m}, y)\, \mathbf{V}_\ell(\mathbf{u}_{1:m}) \right) + b_0,
  \label{eq:keronet}
\end{equation}
with components: branch keys $\mathbf{K}: \mathbb{R}^m \to \mathbb{R}^{S \times d_k}$,
branch values $\mathbf{V}: \mathbb{R}^m \to \mathbb{R}^{S \times d_v}$, trunk query
$\mathbf{q}: \mathcal{Y} \to \mathbb{R}^{d_k}$, attention weights
$\boldsymbol{\alpha}(\mathbf{u}_{1:m}, y) = \mathrm{softmax}( \mathbf{K}(\mathbf{u}_{1:m})\, \mathbf{q}(y) / \sqrt{d_k} )$,
post-MLP $\mathrm{MLP}_{\text{post}}: \mathbb{R}^{d_v} \to \mathbb{R}$, and bias
$b_0 \in \mathbb{R}$. All sub-networks are MLPs with continuous non-polynomial activations.

\subsection{Sub-architecture lemma}

\begin{lemma}[KerONet contains simplex-bilinear forms]
  \label{lem:keronet-contains-bilinear}
  For any $S \in \mathbb{N}$, any continuous functions
  $t_\ell: \mathcal{Y} \to (0, 1)$ with $\sum_\ell t_\ell(y) = 1$ for all
  $y \in \mathcal{Y}$, any continuous functions $b_\ell: K_m \to \mathbb{R}$,
  and any $\delta > 0$, there exists a KerONet parameter setting $\theta$ with
  $d_k = S$ and $d_v = 1$ such that
  \begin{equation*}
    \sup_{u \in \mathcal{U},\, y \in \mathcal{Y}}\,
    \left| \widehat{\mathcal{G}}_\theta(u)(y) - \sum_{\ell=1}^S t_\ell(y)\, b_\ell(\mathbf{u}_{1:m}) \right| < \delta.
  \end{equation*}
\end{lemma}

\begin{proof}
  Choose $d_k = S$ and $d_v = 1$. With $d_v = 1$, each row $\mathbf{V}_\ell$ of
  the value matrix is a scalar function $V_\ell: K_m \to \mathbb{R}$.

  \paragraph{Constant keys.}
  Set the branch's key output to be $u$-independent:
  $\mathbf{K}(\mathbf{u}_{1:m}) \equiv \sqrt{d_k}\, \mathbf{I}_S$
  where $\mathbf{I}_S$ is the $S \times S$ identity matrix. This is realized by
  zeroing the input weights of the branch's key-output layer and setting its
  biases to encode the rows of $\sqrt{d_k}\, \mathbf{I}_S$. With this choice,
  \begin{equation*}
    \boldsymbol{\alpha}(\mathbf{u}_{1:m}, y) = \mathrm{softmax}\!\left( \sqrt{d_k}\, \mathbf{I}_S\, \mathbf{q}(y) / \sqrt{d_k} \right)
    = \mathrm{softmax}( \mathbf{q}(y) ),
  \end{equation*}
  which is independent of $u$ as required.

  \paragraph{Trunk approximates log-weights.}
  Define $\boldsymbol{\rho}: \mathcal{Y} \to \mathbb{R}^S$ by
  $\rho_\ell(y) := \log t_\ell(y)$. Since $t_\ell(y) \in (0, 1)$ on the compact
  set $\mathcal{Y}$ and is continuous, $\boldsymbol{\rho}$ is continuous and
  bounded. Softmax recovers any
  positive normalized vector from its componentwise logarithm, so
  $\mathrm{softmax}(\boldsymbol{\rho}(y)) = \mathbf{t}(y)$ exactly. By
  Cybenko--Hornik universal approximation
  \citep{cybenko1989approximation,hornik1989multilayer}, for any $\delta_q > 0$
  there exists an MLP $\mathbf{q}: \mathcal{Y} \to \mathbb{R}^S$ such that
  $\sup_{y \in \mathcal{Y}} \|\mathbf{q}(y) - \boldsymbol{\rho}(y)\|_\infty < \delta_q$.
  By the mean value theorem applied to each softmax component, the resulting
  attention satisfies
  \begin{equation*}
    \sup_{y \in \mathcal{Y}}\, \|\boldsymbol{\alpha}(\cdot, y) - \mathbf{t}(y)\|_1 \leq S\, \delta_q.
  \end{equation*}

  \paragraph{Values approximate bilinear coefficients.}
  We refer to the value-output portion of the shared branch network as the
  ``value MLP''; Cybenko--Hornik applies to it as an independent MLP in its own
  right. With $d_v = 1$, the value MLP is a function
  $\mathbf{V}: K_m \to \mathbb{R}^S$ producing one scalar output per slot. By Cybenko--Hornik applied to
  vector-valued targets, there exists an MLP $\mathbf{V}$ such that
  \begin{equation*}
    \sup_{\mathbf{u}_{1:m} \in K_m} \max_\ell |V_\ell(\mathbf{u}_{1:m}) - b_\ell(\mathbf{u}_{1:m})| < \delta_V
  \end{equation*}
  for any prescribed $\delta_V > 0$.

  \paragraph{Post-MLP as identity.}
  With $d_v = 1$, $\mathrm{MLP}_{\text{post}}: \mathbb{R} \to \mathbb{R}$ has
  scalar input. We first fix the value MLP $\mathbf{V}$ and the trunk MLP $\mathbf{q}$ as
  constructed above, which determines the pre-MLP sum's range. Let
  $B := \sup_{\mathbf{u}_{1:m} \in K_m, \ell} |V_\ell(\mathbf{u}_{1:m})|$, finite
  by continuity of $V_\ell$ on compact $K_m$. Since $\boldsymbol{\alpha}(y) \in \Delta_S$
  is a convex combination, $|\sum_\ell \alpha_\ell(y) V_\ell(\mathbf{u}_{1:m})| \leq B$
  for all $(u, y) \in \mathcal{U} \times \mathcal{Y}$, so the range of the pre-MLP
  sum is contained in $[-B, B]$.

  Set $\mathrm{MLP}_{\text{post}}(s) = s$, realized exactly by a single linear
  layer with weight $1$ and zero bias. If the architecture mandates a strictly
  nonlinear post-MLP, the identity is approximated to precision $\delta_{\text{post}}$
  on the compact range $[-B, B]$ by Cybenko--Hornik, for any prescribed
  $\delta_{\text{post}} > 0$. Set $b_0 = 0$.

  \paragraph{Combine.}
  With these choices,
  \begin{equation*}
    \widehat{\mathcal{G}}_\theta(u)(y) = \mathrm{MLP}_{\text{post}}\!\left(
    \sum_{\ell=1}^S \alpha_\ell(y)\, V_\ell(\mathbf{u}_{1:m}) \right) + 0,
  \end{equation*}
  where $\alpha_\ell(y)$ is $u$-independent. Comparing to the target,
  \begin{align*}
    \widehat{\mathcal{G}}_\theta(u)(y) - \sum_\ell t_\ell(y)\, b_\ell(\mathbf{u}_{1:m})
     & = \big[ \mathrm{MLP}_{\text{post}}(S_\theta(u, y)) - S_\theta(u, y) \big]            \\
     & \quad + \sum_\ell (\alpha_\ell(y) - t_\ell(y))\, V_\ell(\mathbf{u}_{1:m})            \\
     & \quad + \sum_\ell t_\ell(y)\, (V_\ell(\mathbf{u}_{1:m}) - b_\ell(\mathbf{u}_{1:m})),
  \end{align*}
  where $S_\theta(u, y) := \sum_\ell \alpha_\ell(y) V_\ell(\mathbf{u}_{1:m})$.
  Using the post-MLP bound $|\mathrm{MLP}_{\text{post}}(s) - s| < \delta_{\text{post}}$
  on $[-B, B]$, the softmax stability bound, and the value approximation bound,
  \begin{equation*}
    \sup_{u, y}\, \left| \widehat{\mathcal{G}}_\theta(u)(y) - \sum_\ell t_\ell(y)\, b_\ell(\mathbf{u}_{1:m}) \right|
    \leq \delta_{\text{post}} + BS \delta_q + \delta_V.
  \end{equation*}
  Choose $\delta_{\text{post}}$, $\delta_q$, and $\delta_V$ such that
  $\delta_{\text{post}} + B S \delta_q + \delta_V < \delta$. This gives the
  conclusion.
\end{proof}

\subsection{Universal approximation}

\begin{theorem}[Universal approximation for KerONet]
  \label{thm:keronet-uat}
  For every continuous operator $\mathcal{G}: \mathcal{U} \to C(\mathcal{Y}; \mathbb{R})$
  and every $\epsilon > 0$, there exist $m, S, d_k, d_v \in \mathbb{N}$ (depending
  on $\epsilon$ and $\mathcal{G}$), sensor locations
  $\{x_i\}_{i=1}^m \subset \mathcal{X}$, and a KerONet parameter setting $\theta$
  such that
  \begin{equation*}
    \sup_{u \in \mathcal{U}}\, \sup_{y \in \mathcal{Y}}\,
    \left| \widehat{\mathcal{G}}_\theta(u)(y) - \mathcal{G}(u)(y) \right| < \epsilon.
  \end{equation*}
\end{theorem}

\begin{proof}
  We split the error into three contributions, each bounded by $\epsilon/3$:
  bilinear approximation on the function space, sensor encoding of the value
  functionals, and architectural realization.

  \paragraph{Bilinear approximation on the function space.}
  Kissas et al.\ \citep{kissas2022learning}, Theorem 2 establishes that for any
  continuous operator $\mathcal{G}: \mathcal{U} \to C(\mathcal{Y}; \mathbb{R}^{d_s})$ on compact domains and any
  $\epsilon' > 0$, there exist $S \in \mathbb{N}$ and, for $j = 1, \ldots, S$, functionals
  $v_{j,k}: \mathcal{U} \to \mathbb{R}$ and functions $\phi_j: \mathcal{Y} \to \mathbb{R}^{d_s}$ with
  $\phi_j(y) \in [0, 1]^{d_s}$ and $\sum_j \phi_j(y) = \mathbf{1}_{d_s}$ such that
  $\sup_{u, y} \|\mathcal{G}(u)(y) - \mathbb{E}_{\phi(y)}[v(u)]\| < \epsilon'$, where
  $(\mathbb{E}_{\phi(y)}[v(u)])_k = \sum_j \phi_{j,k}(y) v_{j,k}(u)$. The
  construction in their Appendix B yields continuous $\phi_j$ (as continuous
  combinations of positive and negative parts of an underlying continuous basis)
  and continuous $v_{j,k}$ (as scalar rescalings of continuous linear functionals
  on $C(\mathcal{Y}; \mathbb{R}^{d_s})$ composed with the continuous operator $\mathcal{G}$).

  Specializing to our scalar-output setting ($d_s = 1$) collapses the $k$-index,
  yielding $\phi_j: \mathcal{Y} \to [0, 1]$ and $v_j: \mathcal{U} \to \mathbb{R}$
  with the bilinear expression $\sum_j \phi_j(y) v_j(u)$. Renaming $j \to \ell$,
  $\phi \to \varphi$, $v \to c$, and applying Kissas Theorem 2 to
  $\mathcal{G}$ with $\epsilon' = \epsilon/4$ gives continuous $\varphi_\ell$ and
  $c_\ell$ such that
  \begin{equation}
    \sup_{u \in \mathcal{U},\, y \in \mathcal{Y}}\,
    \left| \sum_{\ell=1}^S \varphi_\ell(y)\, c_\ell(u) - \mathcal{G}(u)(y) \right| < \epsilon/4.
    \label{eq:kissas-bound}
  \end{equation}
  Their construction builds these $S = 2n + 1$ terms from an $n$-dimensional
  approximation of the compact image $\mathcal{G}(\mathcal{U}) \subset C(\mathcal{Y}; \mathbb{R})$.

  \paragraph{Open-simplex perturbation.}
  The weight vector $(\varphi_1(y), \ldots, \varphi_S(y))$ produced by Kissas Theorem 2
  lies in the closed simplex $\Delta_S$ and may touch its boundary, but
  Lemma~\ref{lem:keronet-contains-bilinear} requires every $t_\ell \in (0, 1)$, a point
  in the interior of $\Delta_S$, to ensure $\log t_\ell$ is bounded. For $S = 1$, the
  target $\sum_\ell \varphi_\ell(y) c_\ell(u)$ reduces to $c_1(u)$ with no
  $y$-dependence; softmax over a single coordinate is identically $1$, and the
  architectural realization is immediate from sensor encoding (\citet{chen1995universal}, \citet{lanthaler2022error}) followed by Cybenko--Hornik universal
  approximation on the compact set $K_m$, bypassing
  Lemma~\ref{lem:keronet-contains-bilinear}. Assume $S \geq 2$ in what follows.
  Note that the construction in the proof of \citet{kissas2022learning}, Theorem 2
  yields $S = 2n + 1 \geq 3$ for any $n \geq 1$, so $S \in \{1, 2\}$ arises
  only in degenerate cases. For any $\eta \in (0, 1/S)$, define
  \begin{equation*}
    t_\ell^\eta(y) := (1 - S\eta)\, \varphi_\ell(y) + \eta.
  \end{equation*}
  Then $t_\ell^\eta(y) \in [\eta,\, 1 - (S-1)\eta] \subset (0, 1)$ and
  $\sum_\ell t_\ell^\eta(y) = 1$ for all $y$. The induced error expands directly:
  \begin{align*}
    \sum_\ell \big( t_\ell^\eta(y) - \varphi_\ell(y) \big)\, c_\ell(u)
     & = \eta \sum_\ell c_\ell(u) - S\eta \sum_\ell \varphi_\ell(y)\, c_\ell(u).
  \end{align*}
  Let $C := \max_\ell \sup_{u \in \mathcal{U}} |c_\ell(u)|$, finite by continuity
  of $c_\ell$ on compact $\mathcal{U}$. The first term is bounded by $\eta S C$.
  The second term satisfies
  \begin{equation*}
    \left| \sum_\ell \varphi_\ell(y)\, c_\ell(u) \right|
    \leq C \sum_\ell \varphi_\ell(y) = C,
  \end{equation*}
  using $\sum_\ell \varphi_\ell(y) = 1$, hence the second contribution is bounded
  by $S \eta \cdot C$. Thus
  \begin{equation*}
    \sup_{u, y}\, \left| \sum_\ell \big( t_\ell^\eta(y) - \varphi_\ell(y) \big)\, c_\ell(u) \right|
    \leq 2 S \eta\, C.
  \end{equation*}
  Choose $\eta$ small enough that $2 S \eta\, C < \epsilon/12$. Combined with
  \eqref{eq:kissas-bound},
  \begin{equation}
    \sup_{u, y}\, \left| \sum_\ell t_\ell^\eta(y)\, c_\ell(u) - \mathcal{G}(u)(y) \right|
    < \epsilon/4 + \epsilon/12 = \epsilon/3.
    \label{eq:open-simplex-bound}
  \end{equation}

  \paragraph{Sensor encoding of the value functionals.}
  Each $c_\ell: \mathcal{U} \to \mathbb{R}$ is a continuous functional on the
  compact set $\mathcal{U} \subset C(\mathcal{X}; \mathbb{R})$. By Chen and
  Chen \citep{chen1995universal}, each individual $c_\ell$ admits a sensor-MLP
  approximation; applying the result to the finite collection
  $\{c_\ell\}_{\ell=1}^S$ and taking the union of the per-functional sensor sets
  yields common sensor locations $\{x_i\}_{i=1}^m \subset \mathcal{X}$ that
  suffice for all $S$ functionals simultaneously, with each MLP re-extended to
  the joint sensor vector. (Equivalently, this is the standard DeepONet
  branch-network construction for vector-valued operators; see
  \citet{lu2021deeponet}, Theorem 2 and \citet{lanthaler2022error},
  Section 3.3 for the encoder approximation theorem on compact $\mathcal{U}$.)
  For any $\delta_c > 0$ there exist continuous functions
  $\hat{c}_\ell: K_m \to \mathbb{R}$, realized as components of a vector-valued
  MLP on the shared sensor vector, such that
  \begin{equation*}
    \sup_{u \in \mathcal{U}}\, \max_\ell \left| \hat{c}_\ell(\mathbf{u}_{1:m}) - c_\ell(u) \right| < \delta_c.
  \end{equation*}
  Choose $\delta_c < \epsilon/3$. Using $\sum_\ell t_\ell^\eta = 1$,
  \begin{equation}
    \sup_{u, y}\, \left| \sum_\ell t_\ell^\eta(y)\, \hat{c}_\ell(\mathbf{u}_{1:m}) - \sum_\ell t_\ell^\eta(y)\, c_\ell(u) \right|
    \leq \delta_c < \epsilon/3.
    \label{eq:sensor-bound}
  \end{equation}

  \paragraph{Architectural realization.}
  The functions $t_\ell^\eta: \mathcal{Y} \to (0, 1)$ and
  $\hat{c}_\ell: K_m \to \mathbb{R}$ are continuous on compact domains and
  satisfy the hypotheses of Lemma~\ref{lem:keronet-contains-bilinear}. Applying
  the lemma with $\delta = \epsilon/3$, there exists a KerONet parameter
  setting $\theta$ (with $d_k = S$, $d_v = 1$) such that
  \begin{equation}
    \sup_{u, y}\, \left| \widehat{\mathcal{G}}_\theta(u)(y) - \sum_\ell t_\ell^\eta(y)\, \hat{c}_\ell(\mathbf{u}_{1:m}) \right| < \epsilon/3.
    \label{eq:architecture-bound}
  \end{equation}

  \paragraph{Combine.}
  By the triangle inequality applied to \eqref{eq:open-simplex-bound},
  \eqref{eq:sensor-bound}, and \eqref{eq:architecture-bound},
  \begin{equation*}
    \sup_{u \in \mathcal{U},\, y \in \mathcal{Y}}\,
    \left| \widehat{\mathcal{G}}_\theta(u)(y) - \mathcal{G}(u)(y) \right| < \epsilon. \qedhere
  \end{equation*}
\end{proof}

\subsection{Remarks}

\begin{remark}[Sub-architecture argument]
  \label{rem:sub-architecture}
  Lemma~\ref{lem:keronet-contains-bilinear} constructs a parameter-restricted
  KerONet with $u$-independent keys. The full KerONet, with $u$-dependent keys,
  contains this restricted form as a special case via parameter setting.
  Universality of the full architecture follows a fortiori, since restricting
  parameters can only shrink the realizable function class. The result says
  nothing about whether $u$-dependent keys give strictly more expressivity;
  that is an empirical question.
\end{remark}

\begin{remark}[Choice of $d_v$]
  \label{rem:dv-choice}
  Lemma~\ref{lem:keronet-contains-bilinear} uses $d_v = 1$ for clarity, reducing
  the architecture to the exact summation form of Kissas et al.\ Theorem 2 with
  $\mathrm{MLP}_{\text{post}}$ as identity. Practical KerONet uses $d_v > 1$ and
  a nonlinear post-MLP, which gives additional empirical flexibility but is not
  required for universality.
\end{remark}

\begin{remark}[Components of the proof]
  \label{rem:components}
  The proof composes three classical results:
  \begin{itemize}
    \item Bilinear universality with normalized weights on the function space:
          Kissas et al.\ \citep{kissas2022learning}, Theorem 2.
    \item Sensor-encoding sufficiency for continuous functionals on compact sets
          of input functions: Chen and Chen \citep{chen1995universal}, with the
          modern operator-learning treatment in \citep{lu2021deeponet} and
          \citep{lanthaler2022error}.
    \item MLP universality on compact subsets: Cybenko
          \citep{cybenko1989approximation} and Hornik et al.\ \citep{hornik1989multilayer}.
  \end{itemize}
\end{remark}

\section{Baseline Architectures}\label{app:baselines}
\subsection{Scope of architectural comparison}
KerONet is an attention-based physics-informed operator-learning
architecture. Our baseline set therefore consists of the published
attention-based architectures trained under pure physics-informed loss
(PIT, PINTO), together with the foundational non-attention baseline
PI-DeepONet. Several attention-based neural operators are trained
instead under hybrid data-physics objectives \citep{li2024pino} or in
fully data-driven settings \citep{cao2021galerkin, hao2023gnot,
  li2023oformer, chen2024positioninduced, alkin2024universal,
  wu2024transolver}. Including these in our baseline set would require
either evaluating them outside the regime they were designed for, or
introducing training-regime differences that would confound the
architectural comparison. We tune all four architectures under a
unified protocol.

\subsection{PI-DeepONet}
The standard physics-informed
DeepONet \citep{wang2021pideeponet} uses a branch network applied to the sensor vector and a trunk
network applied to the lifted query coordinate, combined through a
bilinear inner product:
\begin{equation*}
  \widehat{s}(\mathbf{y}; \mathbf{u}) =
  \sum_{j=1}^{p} b_j(\mathbf{u}) \cdot t_j(\gamma(\mathbf{y})) + b_0,
\end{equation*}
where $b_j$ and $t_j$ are the $j$-th outputs of the branch and trunk
networks respectively, $p$ is the basis count, and $b_0$ is a learnable
bias. We apply random Fourier features ($\gamma(\mathbf{y})$) in the trunk
(matching KerONet's trunk lift; Section~\ref{sec:keronet}), with the
branch operating directly on $\mathbf{u}$. PI-DeepONet uses
tanh activations throughout the branch and trunk, matching the
formulation of \citet{wang2021pideeponet}. Tanh is the standard
activation in physics-informed neural network and operator-learning
literature \citep{raissi2019pinns, karniadakis2021pinn} owing to its
smooth higher-order derivatives, which are required for
physics-informed residual computation. The combination of PI-DeepONet
with random Fourier features in the trunk is similar in spirit to the
Fourier-Embedded DeepONet (FEDONet) of \citet{sojitra2026fedonet},
who demonstrate $22$--$82\%$ relative error reduction
over bare-MLP DeepONet baselines through Fourier-feature lifting; we
retain tanh activations following the canonical PI-DeepONet convention
rather than the ReLU activations used by FEDONet.

\subsection{PIT}
The Physics-Informed Transformer (PIT) \citep{dossantos2023pit}
applies sinusoidal positional encoding \citep{vaswani2017attention} to the
query coordinate $\mathbf{y}$ and to each sensor location $x_i$. A query
encoder $\phi$ and a sensor encoder $\psi$ produce a single query token
$\mathbf{z}^{(0)} \in \mathbb{R}^{1 \times d_\mathrm{model}}$ and $m$ sensor
tokens $\mathbf{Y} \in \mathbb{R}^{m \times d_\mathrm{model}}$
respectively, where $\psi$ takes the concatenation of each sensor's
positional encoding with its scalar value. A stack of $L_\mathrm{b}$
cross-attention blocks then iteratively updates the query
representation following \citet{dossantos2023pit}'s equation (6):
\begin{align*}
  \widehat{\mathbf{z}}^{(\ell)} & = \mathrm{LayerNorm}(\mathbf{z}^{(\ell)}),   \\
  \mathbf{z}^{(\ell+1)}         & = \mathbf{z}^{(\ell)} + \mathrm{MLP}\!\left(
  \widehat{\mathbf{z}}^{(\ell)} + \mathrm{Cross\text{-}attention}(\widehat{\mathbf{z}}^{(\ell)}, \mathbf{Y})
  \right).
\end{align*}
The decoder is a learned MLP applied to the final query representation
$\mathbf{z}^{(L_\mathrm{b})}$. We search the block count
$L_\mathrm{b} \in \{1, 2, 3, 4\}$ during hyperparameter optimization.
The PIT paper does not disclose architectural hyperparameters,
parameter counts, or training details for its published Burgers and
2D-heat experiments; we therefore tune all PIT hyperparameters under
our HPO protocol and report the HPO-selected configuration as our PIT
result. We refer the reader to \citet{dossantos2023pit} for the full
architectural specification, and note that the acronym ``PIT'' here
refers to the Physics-Informed Transformer of dos Santos et al.,
distinct from the Position-induced Transformer of
\citet{chen2024positioninduced}.

\subsection{PINTO}
PINTO \citep{boya2025pinto} uses three tanh-MLP encoders that lift raw
coordinates into a shared embedding dimension: a boundary position
encoder (BPE) for each sensor position $(\mathbf{x}_i, 0)$ at $t = 0$, a boundary
value encoder (BVE) for each sensor value $u(x_i)$, and a query position
encoder (QPE) for the query coordinate $\mathbf{y}$. The encoded query
is iteratively updated through $L_\mathrm{c}$ cross-attention units (CAUs).
Each CAU applies standard multi-head cross-attention with explicit
projection matrices $\mathbf{W}_Q, \mathbf{W}_K, \mathbf{W}_V, \mathbf{W}_O$,
an attention-residual sum, and a feed-forward sublayer with its own
residual:
\begin{equation*}
  \widetilde{\mathbf{q}}^{(\ell)} = \mathbf{q}^{(\ell)} + \mathrm{MHA}\big(\mathbf{q}^{(\ell)};\, \mathrm{BPE}(x_{1:m}),\, \mathrm{BVE}(\mathbf{u})\big), \qquad
  \mathbf{q}^{(\ell+1)} = \widetilde{\mathbf{q}}^{(\ell)} + \mathrm{MLP}\big(\widetilde{\mathbf{q}}^{(\ell)}\big).
\end{equation*}
All CAUs share this identical structure, matching the schematic in the
PINTO paper's Figure 1; the reference codebase contains a special-case
final block for a subset of their PDEs, which we do not replicate. PINTO does not include
LayerNorm. Following the activations reported in the paper's Table B.5,
we use tanh activations rather than the Swish referenced in their equation
(8). After the final CAU, the query representation passes through a
tanh-activated output MLP and a final linear projection to the scalar
prediction. The default configuration uses $L_\mathrm{c} = 3$ CAUs;
we search $L_\mathrm{c} \in \{1, 2, 3, 4\}$ during hyperparameter optimization.

\subsection{Architectural comparison}\label{subapp:arch}

KerONet differs from PIT and PINTO along two independent axes. The
\emph{encoding} axis concerns how the input function enters the model:
PIT and PINTO tokenize it per sensor, while KerONet, like PI-DeepONet,
encodes the full sensor vector through a branch network. The \emph{mixing}
axis concerns how sensor information is combined at each query
coordinate: PIT and PINTO iterate cross-attention over several blocks,
while KerONet applies a single softmax readout. Our claims primarily concern the
mixing axis. Settings such as irregular geometries and variable or
sparse sensor sets are primarily questions about the encoding axis,
which the operator-learning literature addresses with set- or
attention-based branch networks \citep{prasthofer2022vidon,
  tretiakov2025setonet} and geometry-aware encoders
\citep{he2023deeponet, he2024geomdeeponet}; such an encoder could
replace KerONet's branch while leaving the softmax readout unchanged.
Following the original DeepONet, which used the simplest fully
connected sub-networks to demonstrate the architecture on its own
\citep{lu2021deeponet}, we keep KerONet's branch a plain MLP, so that
its differences from PI-DeepONet are confined to the readout. The
paragraphs below detail three points of comparison.

\paragraph{Encoding axis: per-sensor versus global encoding.} PIT and PINTO encode each sensor
independently: the sensor encoders ($\psi$ in PIT; BPE and BVE in
PINTO) are MLPs applied per-sensor, producing $m$ sensor tokens that
are mixed only inside the attention mechanism. KerONet's branch
network instead consumes the full sensor vector $\mathbf{u} \in \mathbb{R}^m$
in a single forward pass, producing $S$ global key-value slots that
each depend on the entire input function. The work of mixing across
sensor positions occurs in the branch MLP rather than inside the
attention.

\paragraph{Mixing axis: explicit versus fused projections.} Standard cross-attention applies
explicit projection matrices $\mathbf{W}_Q, \mathbf{W}_K, \mathbf{W}_V$
between the encoder outputs and the attention computation. PIT and
PINTO each maintain these matrices as separate operations, with output
projections $\mathbf{W}_O$ projecting attention outputs back to the
residual stream. In KerONet, these projections are absorbed into the
final linear layers of the trunk and branch MLPs: the trunk's final
layer maps to $d_k$ and serves as $\mathbf{W}_Q$; the branch's final
layer maps to $S(d_k + d_v)$ and produces both keys and values
directly. There is no separate projection step, no output projection,
and no residual stream feeding into a subsequent layer.

\paragraph{Mixing axis: single readout versus iterated attention.} PIT and PINTO apply
attention iteratively, with the query representation updated through
$L_\mathrm{b}$ or $L_\mathrm{c}$ blocks before the decoder. KerONet
applies the softmax readout exactly once. The query is computed by
the trunk, the keys and values are produced by the branch, the
softmax is evaluated, and the resulting $d_v$-dimensional vector
passes through the post-readout MLP. There is no iteration, no second
attention layer, and no architectural mechanism for repeated query
refinement.

\paragraph{Computational complexity.} The KerONet readout cost scales as
$\mathcal{O}(S(d_k + d_v))$ per query coordinate, independent of the
sensor count $m$. By contrast, each PIT block or PINTO CAU costs $\mathcal{O}(m \, d_k \, n_\mathrm{heads})$,
linear in $m$, so the total grows with the block or CAU count. For our
sensor counts ($m = 80$ in 1D, $81$ in 2D) and selected slot counts
($S = 4$--$16$ at $200$k, up to $64$ in the budget study;
Table~\ref{tab:components}), this is a constant-factor reduction at the readout; the more
substantive saving is the absence of iteration. We provide a complete
per-query inference-cost comparison in Appendix~\ref{app:complexity}.

\section{Problem Descriptions}\label{app:problems}
\subsection{Advection equation}\label{subsec:adv}

We consider the linear scalar advection equation
\begin{equation*}
  \partial_t s + c\, \partial_x s = 0,
  \qquad x \in [0, 1],\ t \in [0, 1],
\end{equation*}
with periodic boundary conditions and advection speed $c = 1.0$.
Initial conditions are drawn from the GRF specified in Section \ref{sec:methods}. This is
the simplest of our five test cases: the equation is linear and
hyperbolic, with characteristics that neither cross (no shock formation) nor decay (no smoothing). It admits the closed-form solution $s(x, t) = u_0((x - c t) \bmod 1)$
under periodic boundary conditions, which preserves the initial-condition (IC) profile exactly under uniform transport. It serves as both a
sanity check for transport-operator learning and a stringent test of
each architecture's ability to preserve high-frequency content under
pure advection.

The PDE residual loss is
\begin{equation*}
  \mathcal{L}_{\mathrm{res}}(\theta) =
  \frac{1}{|\mathcal{C}|} \sum_{(x, t) \in \mathcal{C}}
  \big| \partial_t \widehat{s}_\theta(x, t)
  + c\, \partial_x \widehat{s}_\theta(x, t) \big|^2,
\end{equation*}
where $\mathcal{C}$ is the set of collocation points associated with
the input functions in the current iteration's batch (drawn from the
fixed pool described under Training protocol in Section~\ref{sec:methods}) and derivatives are
computed by automatic differentiation.
Reference solutions are computed analytically via the closed-form
solution evaluated on the test grid; the absence of numerical solver
error makes advection a particularly clean comparison setting.

\subsection{Burgers equation}\label{subsec:burg}

The 1D viscous Burgers equation is
\begin{equation*}
  \partial_t s + s\, \partial_x s = \nu\, \partial_x^2 s,
  \qquad x \in [0, 1],\ t \in [0, 1],
\end{equation*}
with periodic boundary conditions and viscosity $\nu = 0.01$. Initial
conditions are drawn from the GRF specified in Section \ref{sec:methods}. Burgers is the
canonical operator-learning benchmark
\citep{li2021fno, wang2021pideeponet, boya2025pinto}: the nonlinear
advective term drives steepening fronts and near-shock structures,
while the viscous term provides smoothing. Its difficulty grows
sharply as $\nu$ decreases; at $\nu = 0.01$, solutions exhibit sharp
gradients that stress operator-learning methods.

The PDE residual loss is
\begin{equation*}
  \mathcal{L}_{\mathrm{res}}(\theta) =
  \frac{1}{|\mathcal{C}|} \sum_{(x, t) \in \mathcal{C}}
  \big| \partial_t \widehat{s}_\theta
  + \widehat{s}_\theta\, \partial_x \widehat{s}_\theta
  - \nu\, \partial_x^2 \widehat{s}_\theta \big|^2
\end{equation*}
where the set of collocation points $\mathcal{C}$ carries forward its definition from the previous subsection.
Reference solutions are computed using the fourth-order exponential
time-differencing Runge-Kutta (ETDRK4) scheme of \citet{kassam2005etdrk4} on a
periodic Fourier grid of $4{,}096$ points with 2/3-rule dealiasing
and time step $\Delta t = 10^{-4}$, then interpolated to the
evaluation grid.

\subsection{1D Allen-Cahn equation}\label{subsec:ac}

We consider the 1D Allen-Cahn equation
\begin{equation*}
  \partial_t s - \varepsilon^2\, \partial_x^2 s - (s - s^3) = 0,
  \qquad x \in [0, 1],\ t \in [0, 1],
\end{equation*}
with periodic boundary conditions and interface-width parameter
$\varepsilon^2 = 10^{-3}$. Initial conditions are drawn from the GRF
specified in Section \ref{sec:methods}, and bounded into the physical range $[-1, +1]$ by
applying $\tanh(\cdot)$ pointwise to the GRF samples; this ensures that
training and test trajectories begin in the physical range that the
bistable wells $s = \pm 1$ attract toward, rather than far outside it.
The interface width $\sqrt{\varepsilon^2} \approx 0.03$ is resolved on
our $101$-point evaluation grid with approximately 3 grid cells per
interface. The choice $\varepsilon^2 = 10^{-3}$ is somewhat milder
than the sharper-interface regimes used in some PINN-style Allen-Cahn
benchmarks; we adopt the larger value to maintain consistency with our
$101 \times 101$ evaluation grid across the four 1D PDEs.

Allen-Cahn introduces a bistable nonlinearity distinct from the other
three 1D PDEs in our benchmark: solutions rapidly saturate toward the
discrete-valued attractors $s = \pm 1$, with sharp transition fronts of
width $\sim \sqrt{\varepsilon^2}$ separating regions of opposite sign.
In one spatial dimension, these fronts have no curvature and are
effectively stationary after the initial saturation transient, so the
long-time solution is determined by the sign pattern of the initial
condition. The equation is second-order in space and its cubic nonlinearity
is local, avoiding the automatic-differentiation pathologies of higher-order operators while still
producing solutions with input-dependent localized features---the phase
boundary locations---that distinguish operator architectures.

The PDE residual loss is
\begin{equation*}
  \mathcal{L}_{\mathrm{res}}(\theta) =
  \frac{1}{|\mathcal{C}|} \sum_{(x, t) \in \mathcal{C}}
  \big| \partial_t \widehat{s}_\theta
  - \varepsilon^2\, \partial_x^2 \widehat{s}_\theta
  - (\widehat{s}_\theta - \widehat{s}_\theta^3) \big|^2.
\end{equation*}
Reference solutions are computed by ETDRK4 on a periodic Fourier grid
of $4{,}096$ points with linear part $L = -\varepsilon^2 k^2$ and
time step $\Delta t = 10^{-4}$.

\subsection{2D Allen-Cahn equation}\label{subsec:ac2d}

The 2D benchmark is the Allen-Cahn equation
\begin{equation*}
  \partial_t s - \varepsilon^2 (\partial_x^2 s + \partial_y^2 s) - (s - s^3) = 0,
  \qquad (x, y) \in [0, 1]^2,\ t \in [0, 1],
\end{equation*}
with periodic boundary conditions in $x$ and $y$ and
$\varepsilon^2 = 10^{-2}$ (interface width $\approx 0.1$). Initial
conditions are drawn from a periodic 2D GRF with the same covariance
operator as the 1D benchmarks (Section~\ref{sec:methods}), normalized to unit standard deviation,
scaled by $2.8$, and bounded into $[-1, 1]$ by $\tanh$. We chose
$\varepsilon^2$ and the amplitude so that the nonlinear dynamics are
substantial within the space-time domain $[0, 1]^3$. At this
amplitude the initial condition is a saturated two-phase field, so the
dynamics are interface relaxation and curvature-driven motion.
The branch input is the initial condition on a uniform periodic
$9 \times 9$ sensor grid ($m = 81$); the trunk query is
$\mathbf{y} = (x, y, t) \in [0, 1]^3$.

The 2D input family is far more diverse than that of the 1D benchmarks. On the
sensor vectors the branch receives, $99\%$ of the variance of the 2D
family requires $59$ principal components, against $3$ for the 1D
families, and its intrinsic dimension, estimated from how the
nearest-neighbor distance scales with $N$, is $9.2$ against $3.9$. At the 1D input function count
($N = 80$), an unseen 2D input lies a median $72\%$ relative $L^2$ from
its nearest training input, against $27$--$28\%$ for the 1D families,
so training on $80$ functions would undersample the 2D input space to a
degree that confounds the architectural comparison with a data-coverage
deficit. For this reason, we train on $N = 3{,}200$ input functions.
At this count, the distance falls to $47\%$, which is still sparser
coverage than the 1D benchmarks receive at $N = 80$. Because training
is physics-informed, a larger $N$ needs no reference solutions, and our mini-batch
training cost does not depend on $N$.

Reference solutions are computed by ETDRK4 on a $96 \times 96$
periodic Fourier grid with linear part
$L = -\varepsilon^2 |\mathbf{k}|^2$ and time step
$\Delta t = 5 \times 10^{-3}$, then interpolated periodically
(bilinear) to a $64 \times 64$ spatial evaluation grid at $101$
uniformly spaced times ($413{,}696$ query points per test function).

\subsection{Diffusion-reaction equation}\label{subsec:dr}

We consider the forced diffusion-reaction equation
\begin{equation*}
  \partial_t s = D\, \partial_x^2 s + k\, s^2 + f(x),
  \qquad x \in [0, 1],\ t \in [0, 1],
\end{equation*}
with diffusivity $D = 0.01$ and reaction rate $k = 0.01$, following
\citet{wang2021pideeponet}. Boundary and initial conditions are
homogeneous: $s(0, t) = s(1, t) = 0$ and $s(x, 0) = 0$. The input
function for this PDE is the spatial forcing term $f(x)$, drawn from
the GRF specified in Section \ref{sec:methods}; in contrast to the four periodic PDEs, the
input function is the forcing rather than the initial condition. This
is the standard PI-DeepONet diffusion-reaction benchmark.

This case requires three modifications relative to Section~\ref{sec:methods}. First, the
branch network input is $f(x)$ rather than $u_0(x)$, evaluated at the
$m = 80$ sensor locations. Second, the boundary loss is a direct
Dirichlet match against zero (not a paired periodic match), enforced
at sampled boundary points $\{(0, t_i)\}$ and $\{(1, t_i)\}$ along
with initial-condition supervision $s(x_i, 0) = 0$. Third, the
PDE-residual term targets the forcing function rather than zero:
\begin{equation*}
  \mathcal{L}_{\mathrm{res}}(\theta) =
  \frac{1}{|\mathcal{C}|} \sum_{(x, t) \in \mathcal{C}}
  \big| \partial_t \widehat{s}_\theta
  - D\, \partial_x^2 \widehat{s}_\theta
  - k\, \widehat{s}_\theta^2
  - f(x) \big|^2,
\end{equation*}
where the same $f(x)$ that conditions the branch network appears in
the residual target. Reference solutions are computed using the method
of lines with second-order centered finite differences in space on the
$101$-point evaluation grid, integrated in time using the LSODA implicit
solver \citep{petzold1983lsoda} via SciPy \citep{virtanen2020scipy}.
The $101$-point grid is sufficient as a reference because the smooth
GRF forcing, linear diffusion, and small-coefficient quadratic reaction
together produce solutions with characteristic length scale
$\sqrt{Dt} \sim 0.1$, well-resolved at this spacing.

\section{Hyperparameter optimization}\label{app:hpo}

This appendix documents the hyperparameter optimization (HPO) procedure
referenced in Section \ref{sec:methods}, including the search spaces explored
for each architecture, the configurations selected for each
(architecture, PDE) cell, and the convergence behavior of the optimizer.
It covers the $20$ main cells (four architectures on five PDEs) at
$200$k, all of which use the search space of
Table~\ref{tab:search_space}. The budget study
(Appendix~\ref{app:budget}) follows the same objective, pruning,
sampler, and extension rule; its per-budget search spaces are in
Table~\ref{tab:budget_space}, and its trial counts and HPO compute are
in Table~\ref{tab:budget_hpo}. Table~\ref{tab:components}
gives the readout size of every budget-study selection, and the code
release contains every selected configuration.

\subsection{Optimization protocol}\label{app:hpo:protocol}

We used Optuna \citep{akiba2019optuna} with the Tree-structured Parzen
Estimator (TPE) sampler to perform independent hyperparameter searches
for each (architecture, PDE) cell of the evaluation grid. Each cell
produced a separate Optuna study; the studies are persisted as SQLite
databases and the search-space tables and trial histories below are
generated directly from these artifacts.

\paragraph{Objective.} Each trial trains the candidate configuration
for the full $20{,}000$-iteration training schedule described in
Section \ref{sec:methods} and reports the mean per-sample relative $L^2$
error on a held-out validation set of $100$ input functions, drawn from
the same GRF distribution as training but with a disjoint RNG seed.
The validation seed is also disjoint from the test seed used for
final evaluation, so HPO selection cannot leak into the test-set
results. TPE minimizes this metric.

\paragraph{Pruning.} We use Optuna's \texttt{MedianPruner}
\citep{akiba2019optuna} with a single intermediate checkpoint at
iteration $5{,}000$ (one quarter of the training schedule).
At this checkpoint each trial reports its current mean validation
rel-$L^2$; the pruner terminates the trial if this value exceeds the
median of all previously completed trials' iteration-$5{,}000$
values. The first $5$ trials of each cell run to completion
unconditionally to seed the median estimate (Optuna's
\texttt{n\_startup\_trials} parameter). Pruned trials do not count
toward the trial-budget target.

\paragraph{Parameter cap.} All architectures are constrained to
$|\theta| \le M$ trainable parameters, with $M = 200{,}000$ in the main
study. Configurations with $|\theta| > M$ are pruned at trial
construction without training, so the parameter budget acts as a
hard constraint on the search space rather than a soft regularizer.

\paragraph{Trial budget and extension rule.} We allocate a minimum budget of
$15$ non-pruned trials per cell. We adopt a pre-specified
extension rule: for a given PDE, optimization continues for all architectures until each architecture shows constant best-so-far validation rel-$L^2$ with a patience of $2$ non-pruned trials. 1D Allen-Cahn met this criterion at the base $15$ trials. Burgers required one extension round ($16$ trials), driven by the PIT cell. Diffusion-reaction required $24$ trials for all-cell convergence while advection required $19$; in both of these cases, the KerONet and PIT cells were the driving force for extension. 2D Allen-Cahn required $20$ trials, driven by the KerONet cell. Convergence traces are included in Figure \ref{fig:convergence}.

\paragraph{Sampler initialization.} TPE was seeded deterministically
(\texttt{sampler\_seed=42}). Optuna's default startup behavior counts
the first $10$ trials by trial index---including pruned ones---as
random-sampled before TPE's surrogate model takes over. Subsequent trials depend on the
sequence of returned validation losses and are therefore not strictly
reproducible across runs, but the qualitative shape of the search is
stable.

\paragraph{Within-cell randomness.} Within a single Optuna study, the
training-data realization is held fixed across trials (\texttt{train\_seed=0}) to isolate architectural choice from data-realization noise.
Per-iteration mini-batch sampling indices are seeded by
\texttt{trial.number}. The multi-seed final evaluation re-rolls
training data, batch indices, and parameter initialization
independently per seed (see Section \ref{sec:methods}).

\paragraph{Compute budget.} Each HPO study ran on a single 24GB NVIDIA RTX 4090 GPU. Total wall-clock cost across the $20$ main cells was approximately $78.0$ GPU-hours, of which $47.6$ were for the $16$ 1D cells (Table~\ref{tab:train_time}); the budget-study HPO compute is in Table~\ref{tab:budget_hpo}.

\subsection{Search spaces}\label{app:hpo:search-spaces}

The search spaces included in Table \ref{tab:search_space} were chosen to bracket the published
hyperparameter values for each architecture and to span the regions
where reasonable configurations fit within the $200{,}000$-parameter
budget. Choices that would have produced configurations exceeding the
budget were left in the search space and pruned at construction. Where
PIT and PINTO admit the same per-head architectural quantity (e.g.,
key dimension), we equalize the search ranges for the two
architectures so that neither is given a structurally smaller envelope
than the other; the PINTO ranges are taken as the reference per
\citet{boya2025pinto}, with PIT's range matched to them.

\begin{table}[h!]
  \centering
  \caption{Hyperparameter optimization search space for each architecture.}
  \begin{tabularx}{\linewidth}{l X l X }
  \\[-2mm]
  \multicolumn{2}{c}{KerONet} & \multicolumn{2}{c}{PI-DeepONet}                                                  \\
  \toprule
  Hyperparameter              & Choices                         & Hyperparameter         & Choices               \\
  \midrule
  $S$                         & \{4, 8, 16, 32\}                & $p$                    & \{64, 128, 192, 256\} \\
  $h_\mathrm{branch}$         & \{96, 128, 192\}                & $h_\mathrm{branch}$    & \{96, 128, 192, 256\} \\
  $\ell_\mathrm{branch}$      & \{2, 3, 4\}                     & $\ell_\mathrm{branch}$ & \{2, 3, 4, 5\}        \\
  $d_k$                       & \{16, 32, 64\}                                                                   \\
  $d_v$                       & \{16, 32, 64\}                                                                   \\
  $m_f$                       & \{32, 64, 128\}                 & $m_f$                  & \{32, 64, 128\}       \\
  $h_\mathrm{trunk}$          & \{96, 128, 192\}                & $h_\mathrm{trunk}$     & \{96, 128, 192, 256\} \\
  $\ell_\mathrm{trunk}$       & \{2, 3, 4\}                     & $\ell_\mathrm{trunk}$  & \{2, 3, 4, 5\}        \\
  $h_\mathrm{post}$           & \{16, 32, 64\}                                                                   \\
  \bottomrule                                                                                                    \\[-2mm]
  \multicolumn{2}{c}{PIT}     & \multicolumn{2}{c}{PINTO}                                                        \\

  \toprule
  Hyperparameter              & Choices                         & Hyperparameter         & Choices               \\
  \midrule
  $L_\mathrm{b}$              & \{1, 2, 3, 4\}                  & $L_\mathrm{c}$         & \{1, 2, 3, 4\}        \\
  $n_\mathrm{heads}$          & \{1, 2, 4\}                     & $n_\mathrm{heads}$     & \{1, 2, 4\}           \\
  $d_\mathrm{model}$          & \{32, 64, 96, 128\}             & $d_\mathrm{model}$     & \{32, 64, 96, 128\}   \\
  $d_k$                       & \{32, 64, 96, 128\}             & $d_k$                  & \{32, 64, 96, 128\}   \\
  $p_\mathrm{e}$              & \{16, 32, 64\}                                                                   \\
  \bottomrule
\end{tabularx}
  \label{tab:search_space}
\end{table}

\subsection{Selected hyperparameters}\label{app:hpo:selected}
The hyperparameter values selected by our HPO protocol for each (architecture, PDE)
cell are reported in Table \ref{tab:best_hparams}. Each cell's
selected configuration is the one minimizing validation rel-$L^2$
across all completed (non-pruned) trials in that study.

\begin{table}
  \centering
  \caption{Hyperparameters selected by HPO at $200$k, divided by architecture and PDE. The last column gives the selected trial's validation rel-$L^2$ (\%).}
  \begin{tabularx}{\textwidth}{Xcccccccccc}
  \\[-2mm]
  \multicolumn{11}{c}{KerONet}                                                                                                                                                                 \\
  \toprule
  PDE                 & $S$              & $h_\mathrm{branch}$  & $\ell_\mathrm{branch}$  & $d_k$ & $d_v$ & $m_f$ & $h_\mathrm{trunk}$ & $\ell_\mathrm{trunk}$ & $h_\mathrm{post}$ & val.\ rel-$L^2$ \\
  \midrule
  Burgers             & 16               & 96                   & 2                    & 32    & 32    & 64    & 128                & 3                  & 16                & 2.002           \\
  Advection           & 4                & 192                  & 2                    & 16    & 64    & 32    & 96                 & 4                  & 32                & 1.202           \\
  Diffusion-reaction & 4                & 128                  & 2                    & 32    & 64    & 128   & 192                & 2                  & 64                & 0.455           \\
  Allen-Cahn          & 8                & 128                  & 2                    & 16    & 16    & 32    & 192                & 4                  & 64                & 0.921           \\
  2D Allen-Cahn       & 8                & 192                  & 2                    & 32    & 32    & 64    & 96                 & 4                  & 16                & 5.691           \\
  \bottomrule                                                                                                                                                                                  \\[-2mm]
  \multicolumn{11}{c}{PI-DeepONet}                                                                                                                                                             \\
  \toprule
  PDE                 & $p$              & $h_\mathrm{branch}$  & $\ell_\mathrm{branch}$  &       &       & $m_f$ & $h_\mathrm{trunk}$ & $\ell_\mathrm{trunk}$ &                   & val.\ rel-$L^2$ \\
  \midrule
  Burgers             & 192              & 192                  & 3                    &       &       & 32    & 96                 & 2                  &                   & 20.36           \\
  Advection           & 128              & 128                  & 3                    &       &       & 64    & 96                 & 5                  &                   & 1.449           \\
  Diffusion-reaction & 128              & 96                   & 3                    &       &       & 128   & 96                 & 4                  &                   & 0.348           \\
  Allen-Cahn          & 128              & 128                  & 3                    &       &       & 64    & 96                 & 5                  &                   & 2.049           \\
  2D Allen-Cahn       & 64               & 192                  & 3                    &       &       & 64    & 96                 & 4                  &                   & 14.56           \\
  \bottomrule                                                                                                                                                                                  \\[-2mm]
  \multicolumn{11}{c}{PIT}                                                                                                                                                                     \\
  \toprule
  PDE                 & $L_{\mathrm{b}}$ & $n_{\mathrm{heads}}$ & $d_{\mathrm{model}}$ & $d_k$ &       & $p_\mathrm{e}$ &                    &                    &                   & val.\ rel-$L^2$ \\
  \midrule
  Burgers             & 2                & 4                    & 96                   & 32    &       & 32    &                    &                    &                   & 3.396           \\
  Advection           & 1                & 4                    & 96                   & 32    &       & 64    &                    &                    &                   & 2.193           \\
  Diffusion-reaction  & 3                & 1                    & 64                   & 64    &       & 32    &                    &                    &                   & 0.856           \\
  Allen-Cahn          & 2                & 4                    & 64                   & 32    &       & 32    &                    &                    &                   & 1.721           \\
  2D Allen-Cahn       & 2                & 4                    & 96                   & 32    &       & 32    &                    &                    &                   & 8.662           \\
  \bottomrule                                                                                                                                                                                  \\[-2mm]
  \multicolumn{11}{c}{PINTO}                                                                                                                                                                   \\
  \toprule
  PDE                 & $L_{\mathrm{c}}$ & $n_{\mathrm{heads}}$ & $d_{\mathrm{model}}$ & $d_k$ &       &       &                    &                    &                   & val.\ rel-$L^2$ \\
  \midrule
  Burgers             & 3                & 4                    & 64                   & 32    &       &       &                    &                    &                   & 2.62            \\
  Advection           & 4                & 4                    & 64                   & 32    &       &       &                    &                    &                   & 1.836           \\
  Diffusion-reaction  & 3                & 2                    & 96                   & 32    &       &       &                    &                    &                   & 0.746           \\
  Allen-Cahn          & 4                & 1                    & 96                   & 32    &       &       &                    &                    &                   & 1.325           \\
  2D Allen-Cahn       & 4                & 4                    & 32                   & 64    &       &       &                    &                    &                   & 5.474           \\
  \bottomrule
\end{tabularx}

  \label{tab:best_hparams}
\end{table}

A few patterns emerge from the selected configurations. KerONet's branch
depth $\ell_\mathrm{branch}$ is selected at the minimum of $2$ on all
five benchmarks: the parameter budget for the branch is dominated by the
terminal $S(d_k + d_v)$ projection, so HPO consistently trades branch
depth for output capacity. PI-DeepONet's trunk hidden width
$h_\mathrm{trunk}$ is uniformly at the minimum ($96$) on all five
benchmarks, and its basis count $p$ stays below the maximum of $256$ ($128$
on three 1D PDEs, $192$ on Burgers, $64$ on 2D Allen-Cahn). PIT and PINTO diverge sharply on iterated-attention depth:
PIT's selected $L_\mathrm{b}$ never reaches the maximum of $4$ (best
values $1$, $2$, $2$, $3$ in 1D and $2$ in 2D), while PINTO's $L_\mathrm{c}$ sits at the upper end
($3$, $3$, $4$, $4$ in 1D and $4$ in 2D). The two architectures share the cross-attention family
but differ in block structure---PIT uses a single residual per block,
PINTO uses two---and the HPO selections suggest PINTO's two-residual
structure extracts more per-block value than PIT's, justifying its
preference for deeper iteration.

\subsection{Slot-count response}\label{app:hpo:s-sweep}

\begin{figure}[h]
  \centering
  \includegraphics[width=\linewidth]{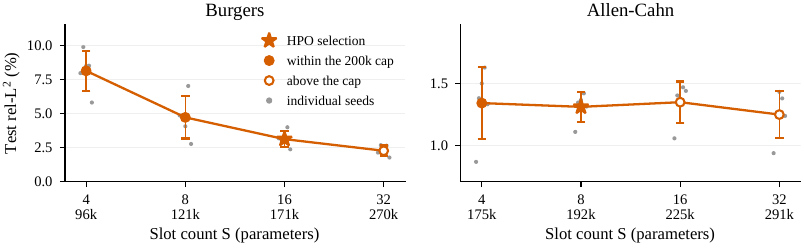}
  \caption{KerONet's slot-count response on Burgers and 1D Allen-Cahn: test
    rel-$L^2$ (mean $\pm$ sample standard deviation over five seeds; grey dots are
    individual seeds) when only $S$ is varied from the HPO-selected configuration
    (star). Tick labels give each configuration's parameter count; hollow markers
    exceed the $200$k cap.}
  \label{fig:s_sweep}
\end{figure}

Figure~\ref{fig:s_sweep} shows how KerONet's accuracy responds to its slot
count $S$ on Burgers and 1D Allen-Cahn. Each curve starts from the HPO-selected
configuration (Table~\ref{tab:best_hparams}; $S = 16$ and $8$) and varies only
$S \in \{4, 8, 16, 32\}$, with every other hyperparameter fixed; each point is
evaluated over five seeds as in Section~\ref{sec:methods}. Because the branch's
terminal projection has $S(d_k + d_v)$ outputs, the parameter count grows with
$S$ (from $96$k to $270$k on Burgers and from $175$k to $291$k on 1D Allen-Cahn).
The sweep therefore varies slot count and capacity together, and three of its
points exceed the $200$k cap of the main comparison (Burgers $S = 32$;
1D Allen-Cahn $S = 16$ and $32$).

On Burgers, the error falls steadily with $S$, from $8.15\%$ at $S = 4$ to
$2.28\%$ at $S = 32$. On 1D Allen-Cahn it is flat: every setting lies between
$1.25\%$ and $1.35\%$, closer together than one across-seed standard
deviation, although the parameter count rises by $66\%$ across the sweep. The
flat curve is not an artifact of the sweep's span. In the budget study, where
every hyperparameter is re-tuned at each budget, KerONet's 1D Allen-Cahn error
also improves only modestly ($1.51\%$ at $100$k to $1.23\%$ at $500$k), while
its Burgers error nearly halves ($3.55\%$ to $1.90\%$;
Appendix~\ref{app:budget}). A few slots already represent the 1D Allen-Cahn
operator, consistent with mKerONet matching KerONet there with $S = 4$ scalar
values (Appendix~\ref{app:ablation}).

\subsection{Convergence behavior}\label{app:hpo:convergence}

\begin{figure}[t!]
  \centering
  \begin{subfigure}[t]{0.49\textwidth}
    \includegraphics[width=\linewidth]{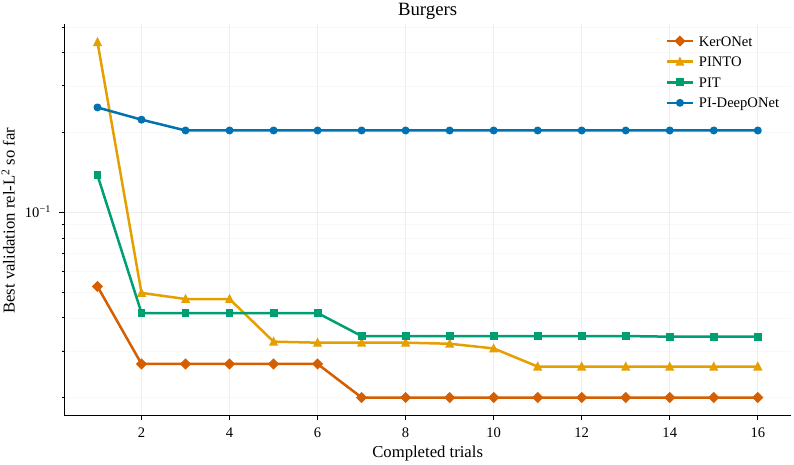}
  \end{subfigure}
  \hfill
  \begin{subfigure}[t]{0.49\linewidth}
    \includegraphics[width=\linewidth]{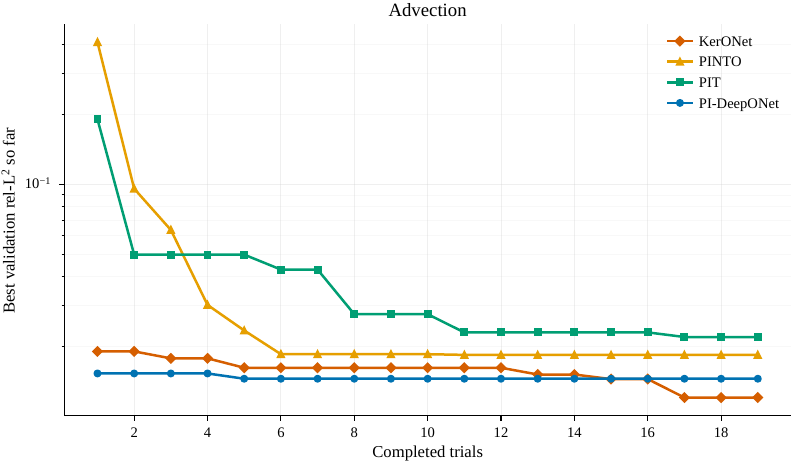}
  \end{subfigure}
  \\[0.5em]
  \begin{subfigure}[t]{0.49\linewidth}
    \includegraphics[width=\linewidth]{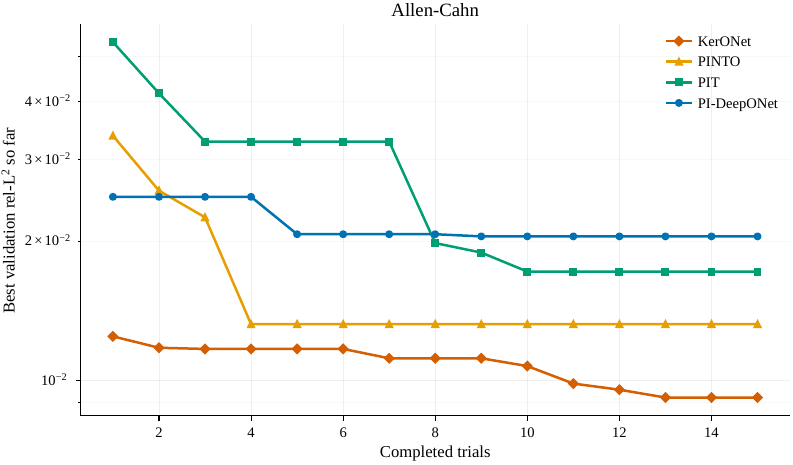}
  \end{subfigure}
  \hfill
  \begin{subfigure}[t]{0.49\linewidth}
    \includegraphics[width=\linewidth]{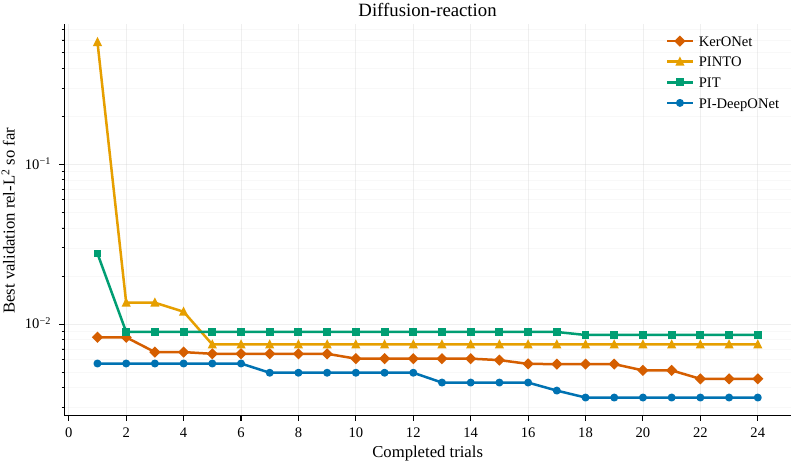}
  \end{subfigure}
  \\[0.5em]
  \begin{subfigure}[t]{0.49\linewidth}
    \includegraphics[width=\linewidth]{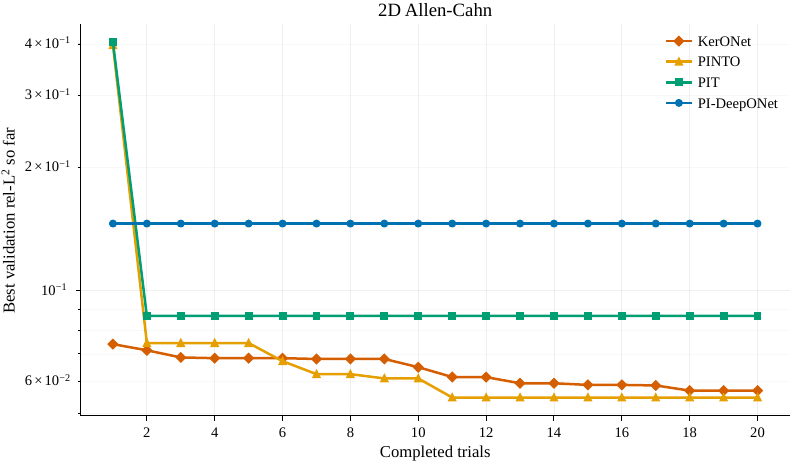}
  \end{subfigure}
  \caption{HPO convergence behavior per PDE. Each panel shows the best
    validation rel-$L^2$ seen so far as a function of completed
    (non-pruned) trial number, with a separate line per architecture.}
  \label{fig:convergence}
\end{figure}

Figure~\ref{fig:convergence} reports the best validation rel-$L^2$
seen so far across completed trials, one panel per PDE, with one line
per architecture. Trial counts follow the extension rule of Appendix~\ref{app:hpo:protocol}.

\section{Per-query inference cost}\label{app:complexity}

This appendix derives the per-query inference cost of KerONet, PI-DeepONet, and PINTO
analytically as a function of their hyperparameters. PIT's cost follows from the PINTO derivation.
We focus on the asymptotic count of multiply-accumulate operations (MACs) at inference
time, treating elementwise operations (LayerNorm, GELU, tanh, softmax)
as $\mathcal{O}(d)$ and dropping them from the leading-order
expressions. Constant-factor and lower-order overhead are noted in the
prose where they affect realistic operating regimes.

We separate two settings:
\begin{enumerate}
  \item \textbf{Single-query inference.} Evaluate
        $\widehat{s}(\mathbf{y}; \mathbf{u})$ for one query
        coordinate $\mathbf{y}$ given a sensor vector $\mathbf{u}$.
        This is the cost of a single forward pass.

  \item \textbf{Cached-branch inference.} Evaluate
        $\widehat{s}(\cdot; \mathbf{u})$ at $Q$ query coordinates
        sharing a single $\mathbf{u}$. The sensor-dependent
        computation is performed once and reused, so the amortized
        per-query cost differs from the single-query cost. This
        regime corresponds to evaluation of the PDE residual loss
        during training (where many collocation points share each
        input function) and to typical deployment, where a trained
        operator is queried at many spatiotemporal points for each
        input function of interest.
\end{enumerate}
All four architectures support cached-branch inference: KerONet and
PI-DeepONet by virtue of their explicit branch-trunk decomposition,
PIT and PINTO by caching their sensor-token encoder outputs across
queries while re-running the cross-attention blocks per query.

\subsection{Per-architecture cost}\label{app:complexity:per-arch}

Each expression below counts MACs for the components dependent on the
indicated input regime. Lower-case $h_\bullet$ and $\ell_\bullet$ denote MLP hidden dimension and
number of $h_\bullet$-width hidden layers respectively, so an MLP with
parameters $(h_\bullet, \ell_\bullet)$ contains $\ell_\bullet + 1$
weight matrices in total: one input projection, $\ell_\bullet - 1$
hidden-to-hidden, and one output projection. $m$ is the sensor count; $m_f$ is the random Fourier feature count;
$d$ is the query-coordinate dimension ($d = 2$ for $(x, t)$ in 1D
and $d = 3$ for $(x, y, t)$ in 2D).

\subsubsection{KerONet}\label{app:complexity:keronet}

KerONet's branch produces $S$ key--value pairs from the sensor vector;
the trunk produces a query vector from the lifted query coordinate;
the readout is a single softmax-weighted sum.

\paragraph{Branch (sensor-dependent).} The branch is a GELU MLP
$\mathbb{R}^m \to \mathbb{R}^{S(d_k + d_v)}$ with $\ell_\mathrm{branch}$
hidden layers of width $h_\mathrm{branch}$. The MAC count decomposes
across its weight matrices as
\begin{equation*}
  \underbrace{m \cdot h_\mathrm{branch}}_{\text{input layer}}
  \;+\;
  \underbrace{(\ell_\mathrm{branch} - 1) \cdot h_\mathrm{branch}^2}_{\text{hidden-to-hidden}}
  \;+\;
  \underbrace{h_\mathrm{branch} \cdot S(d_k + d_v)}_{\text{output projection to } S \text{ slots}}.
\end{equation*}

\paragraph{Trunk (query-dependent).} The trunk first lifts $\mathbf{y}$
via random Fourier features, then applies a GELU MLP
$\mathbb{R}^{2 m_f} \to \mathbb{R}^{d_k}$ with $\ell_\mathrm{trunk}$
hidden layers:
\begin{equation*}
  \underbrace{d \cdot m_f}_{\text{Fourier projection } 2 \pi \mathbf{B} \mathbf{y}}
  \;+\;
  \underbrace{2 m_f \cdot h_\mathrm{trunk}}_{\text{input layer}}
  \;+\;
  \underbrace{(\ell_\mathrm{trunk} - 1) \cdot h_\mathrm{trunk}^2}_{\text{hidden-to-hidden}}
  \;+\;
  \underbrace{h_\mathrm{trunk} \cdot d_k}_{\text{output projection}}.
\end{equation*}
The sin/cos elementwise operations on the projection output are
$\mathcal{O}(m_f)$ and dropped from the leading order.

\paragraph{Readout (query-dependent).} Given the cached
$\mathbf{K} \in \mathbb{R}^{S \times d_k}$ and
$\mathbf{V} \in \mathbb{R}^{S \times d_v}$ from the branch, the
readout computes
$\boldsymbol{\alpha} = \mathrm{softmax}(\mathbf{K} \mathbf{q} / \sqrt{d_k})$
and $\mathbf{r} = \mathbf{V}^\top \boldsymbol{\alpha}$:
\begin{equation*}
  \underbrace{S \cdot d_k}_{\mathbf{K} \mathbf{q} \;\text{(scores)}}
  \;+\;
  \underbrace{S \cdot d_v}_{\mathbf{V}^\top \boldsymbol{\alpha} \;\text{(weighted sum)}}.
\end{equation*}
The softmax itself is parameter-free and elementwise, contributing
$\mathcal{O}(S)$.

\paragraph{Post-MLP (query-dependent).} A two-hidden-layer tanh MLP
$\mathbb{R}^{d_v} \to \mathbb{R}$ with hidden width $h_\mathrm{post}$:
\begin{equation*}
  \underbrace{d_v \cdot h_\mathrm{post}}_{\text{input layer}}
  \;+\;
  \underbrace{h_\mathrm{post}^2}_{\text{hidden-to-hidden}}
  \;+\;
  \underbrace{h_\mathrm{post} \cdot 1}_{\text{output to scalar}}.
\end{equation*}

In the cached-branch regime, only the trunk, readout, and post-MLP
costs contribute per query; the branch is amortized across queries.
For typical KerONet configurations
($h_\mathrm{trunk} \approx h_\mathrm{branch} \gg d_k, d_v, h_\mathrm{post}$),
the trunk MLP $\mathcal{O}(\ell_\mathrm{trunk} \cdot h_\mathrm{trunk}^2)$
dominates the per-query cost; the readout's $\mathcal{O}(S(d_k + d_v))$
contribution is small in comparison, so the per-query cost is nearly
insensitive to the slot count $S$.

\subsubsection{PI-DeepONet}\label{app:complexity:pi-deeponet}

PI-DeepONet's branch produces $p$ basis coefficients; the trunk
produces $p$ basis values; the readout is a dot product. The branch and trunk MLP structures match KerONet's (input projection,
$\ell_\bullet - 1$ hidden-to-hidden matrices, output projection) but
use tanh activations rather than GELU and produce $p$-dimensional
outputs from both networks.

\paragraph{Branch (sensor-dependent).} A tanh MLP
$\mathbb{R}^m \to \mathbb{R}^p$ with $\ell_\mathrm{branch}$ hidden
layers of width $h_\mathrm{branch}$:
\begin{equation*}
  m \cdot h_\mathrm{branch}
  \;+\;
  (\ell_\mathrm{branch} - 1) \cdot h_\mathrm{branch}^2
  \;+\;
  h_\mathrm{branch} \cdot p.
\end{equation*}

\paragraph{Trunk (query-dependent).} Same Fourier-lift-plus-MLP
structure as KerONet, with output dimension $p$ instead of $d_k$:
\begin{equation*}
  d \cdot m_f
  \;+\;
  2 m_f \cdot h_\mathrm{trunk}
  \;+\;
  (\ell_\mathrm{trunk} - 1) \cdot h_\mathrm{trunk}^2
  \;+\;
  h_\mathrm{trunk} \cdot p.
\end{equation*}

\paragraph{Readout (query-dependent).} Bilinear inner product between
the branch and trunk outputs, plus learnable bias:
\begin{equation*}
  \underbrace{p}_{\langle \mathbf{b}, \mathbf{t} \rangle}.
\end{equation*}

In the cached-branch regime, the trunk dominates per-query cost; the
bilinear readout adds only $p$ MACs.

\subsubsection{PINTO}\label{app:complexity:pinto}

PINTO uses three tanh-MLP encoders that lift raw coordinates and
values to $d_\mathrm{model}$-dimensional embeddings: a boundary
position encoder (BPE) for each sensor position $(\mathbf{x}_i, 0)$ at
$t = 0$, a boundary value encoder (BVE) for each sensor value
$u(x_i)$, and a query position encoder (QPE) for the query
coordinate $\mathbf{y}$. The BPE and BVE are applied per sensor and
can be cached across queries; the QPE runs per query.
$L_\mathrm{c}$ cross-attention units iteratively update the query.

\paragraph{BPE + BVE (sensor-dependent).} Each is a tanh MLP with one
hidden layer of width $d_\mathrm{model}$, applied to all $m$ sensors:
\begin{equation*}
  m \cdot \big[
  \underbrace{d \cdot d_\mathrm{model}}_{\text{BPE input layer (}\mathbb{R}^d \to \mathbb{R}^{d_\mathrm{model}}\text{)}}
  \;+\; \underbrace{d_\mathrm{model}^2}_{\text{BPE output projection}}
  \;+\; \underbrace{1 \cdot d_\mathrm{model}}_{\text{BVE input layer (}\mathbb{R}^1 \to \mathbb{R}^{d_\mathrm{model}}\text{)}}
  \;+\; \underbrace{d_\mathrm{model}^2}_{\text{BVE output projection}}
  \big].
\end{equation*}

\paragraph{QPE (query-dependent).} Tanh MLP
$\mathbb{R}^d \to \mathbb{R}^{d_\mathrm{model}}$ with one hidden
layer:
\begin{equation*}
  d \cdot d_\mathrm{model}
  \;+\;
  d_\mathrm{model}^2.
\end{equation*}

\paragraph{Cross-attention unit $\times L_\mathrm{c}$
  (query-dependent).} Each CAU applies multi-head cross-attention
with standard linear projections
$\mathbf{W}_Q, \mathbf{W}_K, \mathbf{W}_V, \mathbf{W}_O$, followed by
a feed-forward sublayer; both with residual connections. All units
have identical structure in our implementation, matching the
uniform-block design of the published PINTO architecture
(Appendix~\ref{app:baselines}):
\begin{align*}
  L_\mathrm{c} \cdot \Big[
   & \underbrace{d_\mathrm{model} \cdot n_\mathrm{heads} \cdot d_k}_{\mathbf{W}_Q \text{ on } 1 \text{ query token}}
    \;+\; \underbrace{m \cdot d_\mathrm{model} \cdot n_\mathrm{heads} \cdot d_k}_{\mathbf{W}_K \text{ on } m \text{ sensor tokens}}
  \;+\; \underbrace{m \cdot d_\mathrm{model} \cdot n_\mathrm{heads} \cdot d_k}_{\mathbf{W}_V \text{ on } m \text{ sensor tokens}} \\
   & \;+\; \underbrace{n_\mathrm{heads} \cdot m \cdot d_k}_{\text{scores}}
    \;+\; \underbrace{n_\mathrm{heads} \cdot m \cdot d_k}_{\text{attention applied}}
  \;+\; \underbrace{n_\mathrm{heads} \cdot d_k \cdot d_\mathrm{model}}_{\mathbf{W}_O \text{ on } 1 \text{ token}}                 \\
   & \;+\; \underbrace{2 \cdot d_\mathrm{model}^2}_{\text{FFN sublayer on } 1 \text{ token}}
    \Big].
\end{align*}

\paragraph{Output head (query-dependent).} A two-layer tanh MLP
$\mathbb{R}^{d_\mathrm{model}} \to \mathbb{R}^{d_\mathrm{model}}$
followed by a final linear projection to a scalar:
\begin{equation*}
  \underbrace{2 \cdot d_\mathrm{model}^2}_{\text{output MLP}}
  \;+\;
  \underbrace{d_\mathrm{model}}_{\text{linear to scalar}}.
\end{equation*}

In the cached-branch regime, BPE and BVE run once per input function,
and the per-CAU projections
$\mathbf{K} = \mathrm{BPE}(\text{sensors})\, \mathbf{W}_K$ and
$\mathbf{V} = \mathrm{BVE}(\text{sensors})\, \mathbf{W}_V$ are
themselves cacheable per (input function, CAU). After this caching,
the per-query cost reduces to the QPE, plus $L_\mathrm{c}$ CAUs
each contributing $\mathbf{W}_Q$ on the query, the attention scores
$\mathbf{Q}\mathbf{K}^\top$ and application
$\boldsymbol{\alpha}\mathbf{V}$, the output projection
$\mathbf{W}_O$, and the FFN sublayer, plus the output head. The dominant linear-in-$m$ per-query cost in each CAU is
the attention itself at $2 n_\mathrm{heads} m d_k$ MACs.

\subsection{Asymptotic comparison}\label{app:complexity:asymptotic}

Dropping lower-order terms and constant factors, the cached-branch
per-query cost of each architecture reduces to the expressions of Table \ref{tab:complexity}, below.

\begin{table}[h]
  \centering
  \caption{Leading-order per-query inference cost in the
    cached-branch regime. The KerONet and PI-DeepONet costs are
    independent of $m$. The PIT and PINTO costs split into an
    $m$-dependent attention term and an $m$-independent overhead
    from non-attention components.}
  \label{tab:complexity}
  \begin{tabular}{ll}
    \toprule
    Architecture & Cached-branch per-query cost (leading-order MACs)                                                                                                                                                 \\
    \midrule
    KerONet      & $\mathcal{O}\big( \ell_\mathrm{trunk} \cdot h_\mathrm{trunk}^2 + S(d_k + d_v) \big)$                                                                                                              \\
    PI-DeepONet  & $\mathcal{O}\big( \ell_\mathrm{trunk} \cdot h_\mathrm{trunk}^2 + h_\mathrm{trunk} \cdot p \big)$                                                                                                  \\
    PIT          & $\mathcal{O}\big( L_\mathrm{b} \cdot n_\mathrm{heads} \cdot m \cdot d_k \big) + \mathcal{O}\big( L_\mathrm{b} \cdot d_\mathrm{model} \cdot (d_\mathrm{model} + n_\mathrm{heads} \cdot d_k) \big)$ \\
    PINTO        & $\mathcal{O}\big( L_\mathrm{c} \cdot n_\mathrm{heads} \cdot m \cdot d_k \big) + \mathcal{O}\big( L_\mathrm{c} \cdot d_\mathrm{model} \cdot (d_\mathrm{model} + n_\mathrm{heads} \cdot d_k) \big)$ \\
    \bottomrule
  \end{tabular}
\end{table}

The asymptotic distinction is between the two architectures whose
readouts mix sensor information once during the sensor-dependent
forward pass (KerONet and PI-DeepONet) and the two architectures
whose readouts re-mix sensor information at every attention block
during the query-dependent forward pass (PIT and PINTO). For the
former, increasing $m$ raises the cost of the (cached) branch but
leaves the per-query cost untouched; for the latter, increasing $m$
scales the per-query cost linearly. At the sensor counts used in our
experiments ($m = 80$ in 1D, $81$ in 2D), the $m$-dependent and $m$-independent
contributions in PIT and PINTO are typically comparable in
magnitude; the linear-in-$m$ scaling becomes the dominant cost only
for substantially larger sensor counts.

\section{Additional results}\label{app:per-pde}
\begin{figure}[h]
  \centering
  \includegraphics[width=\linewidth]{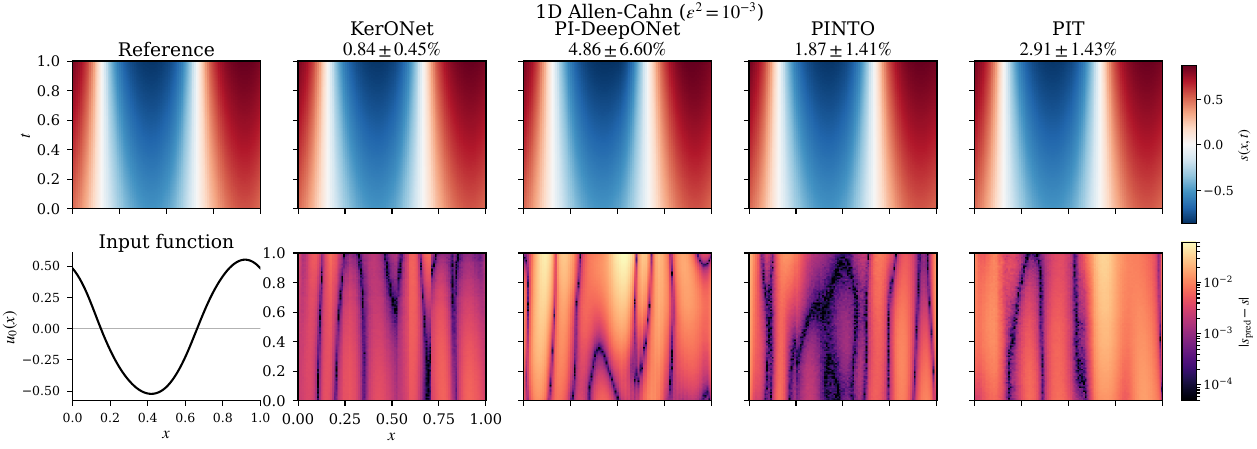}
  \includegraphics[width=\linewidth]{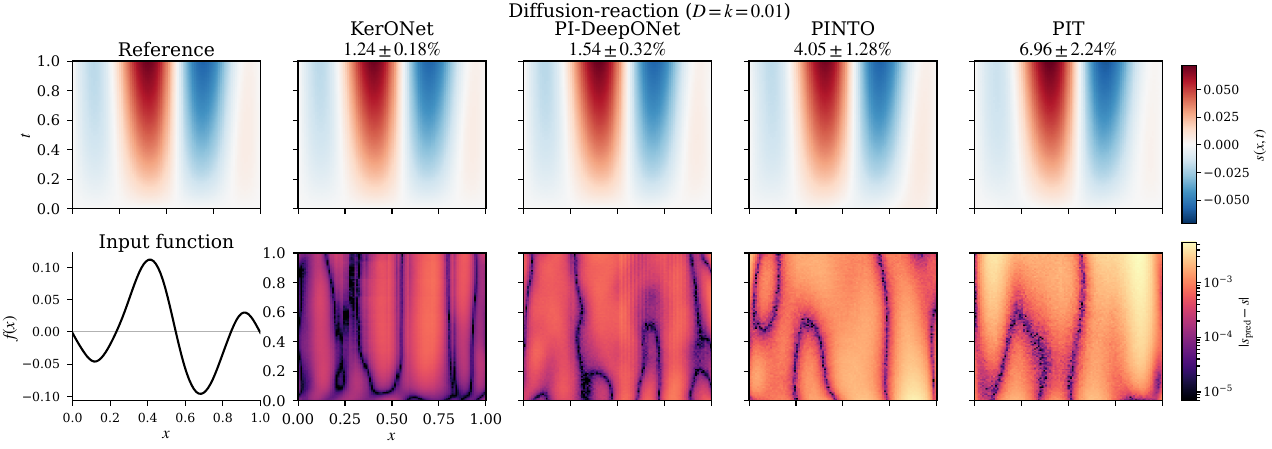}
  \caption{Spatiotemporal predictions and absolute errors for each architecture corresponding to an example input function for 1D Allen-Cahn (top) and diffusion-reaction (bottom). Top row of each sub-figure: reference solution and per-architecture predictions (shared diverging colormap). Bottom row: absolute error on a shared logarithmic colormap. Predictions are from one training seed; the number above each panel is that architecture's rel-$L^2$ on this input function (mean $\pm$ standard deviation over five seeds).}
  \label{fig:solution_panels_app}
\end{figure}

\begin{figure}[h]
  \centering
  \includegraphics[width=0.82\linewidth]{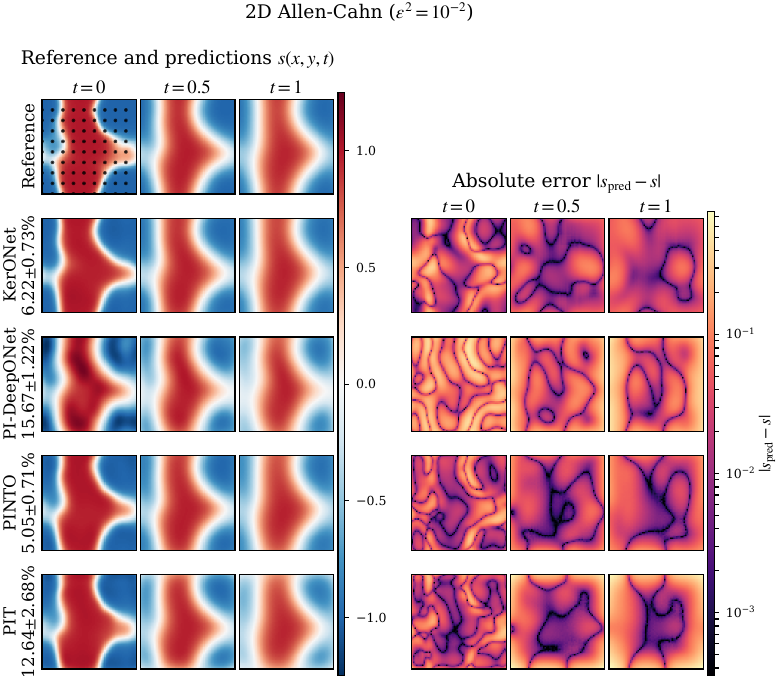}
  \caption{Predictions and absolute errors on 2D Allen-Cahn ($200$k) for an example test input function
    (seed $0$), at $t = 0$, $1/2$, and $1$. Left: reference solution and
    per-architecture predictions on a shared diverging colormap; the reference at $t = 0$ is the input
    function, with the $9 \times 9$ sensor grid marked. Right: absolute error $|s_\mathrm{pred} - s|$ on a
    shared logarithmic colormap. Row labels give each architecture's rel-$L^2$ on this input function
    (mean $\pm$ standard deviation over five seeds).}
  \label{fig:solution_panels_2d}
\end{figure}

\begin{figure}[h]
  \centering
  \begin{subfigure}[t]{0.49\textwidth}
    \includegraphics[width=\linewidth]{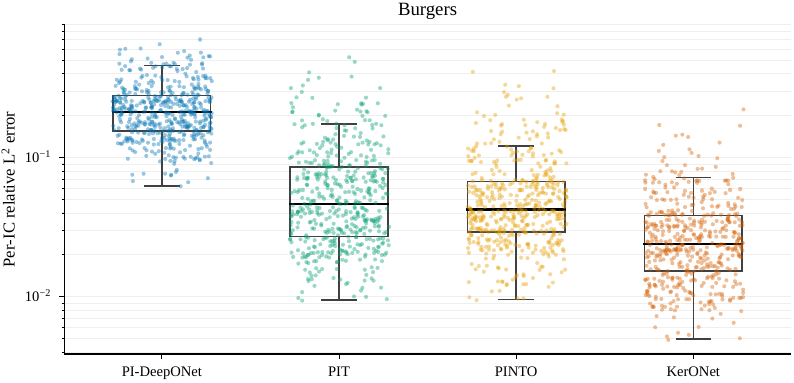}
  \end{subfigure}
  \hfill
  \begin{subfigure}[t]{0.49\linewidth}
    \includegraphics[width=\linewidth]{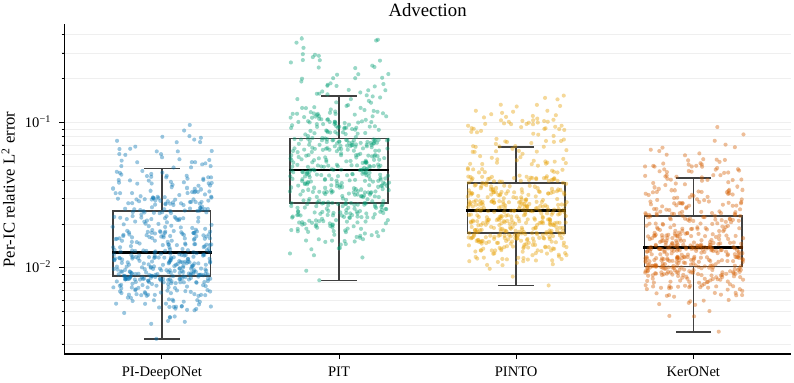}
  \end{subfigure}
  \\[0.5em]
  \begin{subfigure}[t]{0.49\linewidth}
    \includegraphics[width=\linewidth]{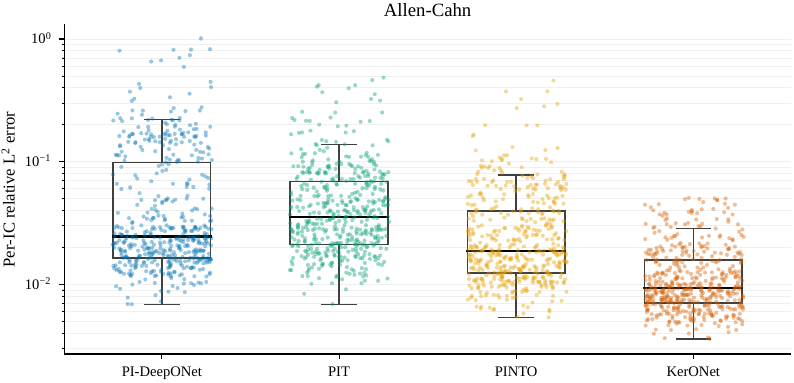}
  \end{subfigure}
  \hfill
  \begin{subfigure}[t]{0.49\linewidth}
    \includegraphics[width=\linewidth]{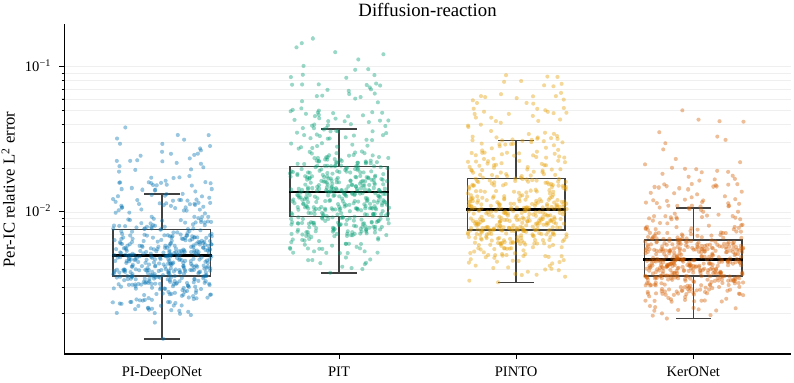}
  \end{subfigure}
  \\[0.5em]
  \begin{subfigure}[t]{0.49\linewidth}
    \includegraphics[width=\linewidth]{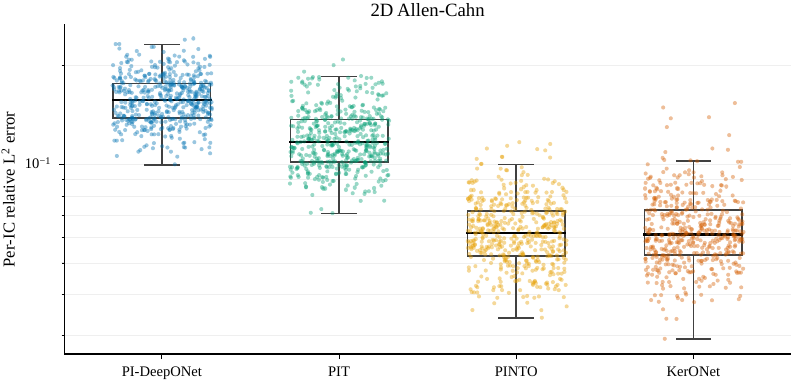}
  \end{subfigure}
  \caption{Strip plots of per-input-function relative $L^2$ error for each (architecture, PDE) cell. Each point is one (seed, input function) pair, with pseudo-random horizontal jitter for visibility. Boxes mark the median and interquartile range (IQR); whiskers extend to the most extreme points within $1.5$ IQR of the box.}
  \label{fig:strip_plot}
\end{figure}

\begin{figure}[h]
  \centering
  \begin{subfigure}[t]{0.49\textwidth}
    \includegraphics[width=\linewidth]{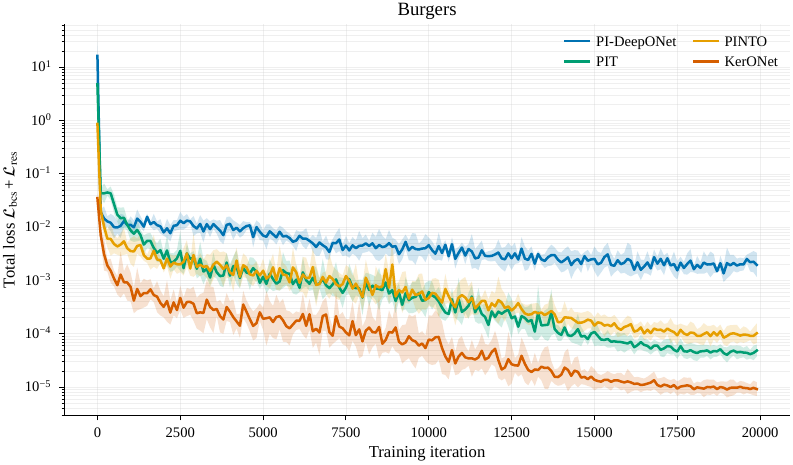}
  \end{subfigure}
  \hfill
  \begin{subfigure}[t]{0.49\linewidth}
    \includegraphics[width=\linewidth]{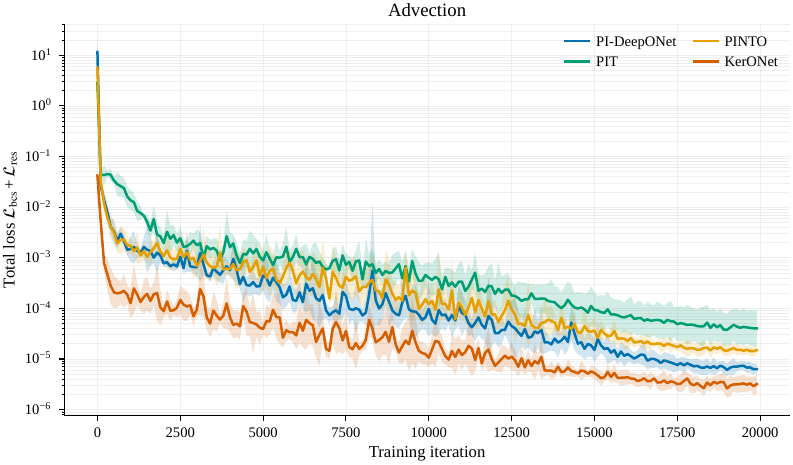}
  \end{subfigure}
  \\[0.5em]
  \begin{subfigure}[t]{0.49\linewidth}
    \includegraphics[width=\linewidth]{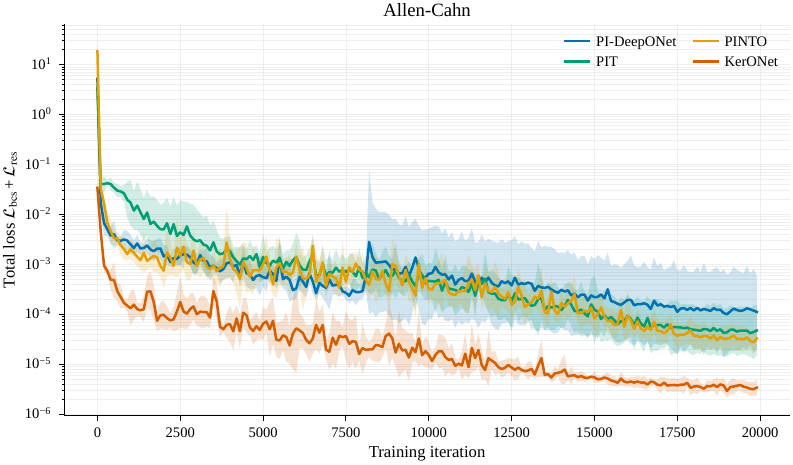}
  \end{subfigure}
  \hfill
  \begin{subfigure}[t]{0.49\linewidth}
    \includegraphics[width=\linewidth]{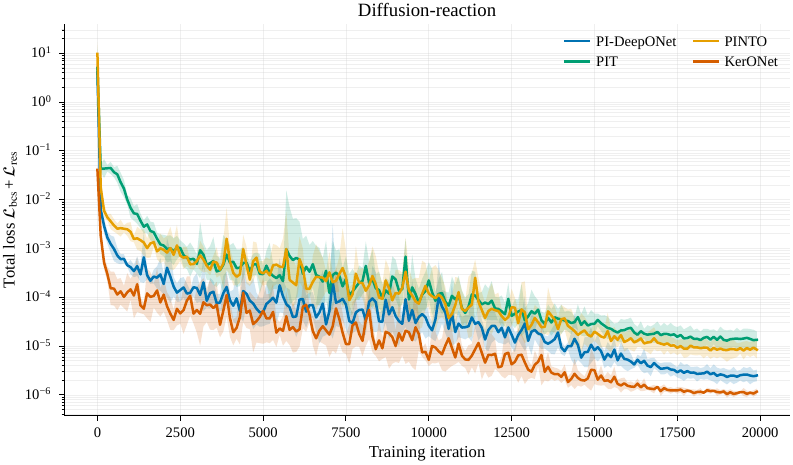}
  \end{subfigure}
  \\[0.5em]
  \begin{subfigure}[t]{0.49\linewidth}
    \includegraphics[width=\linewidth]{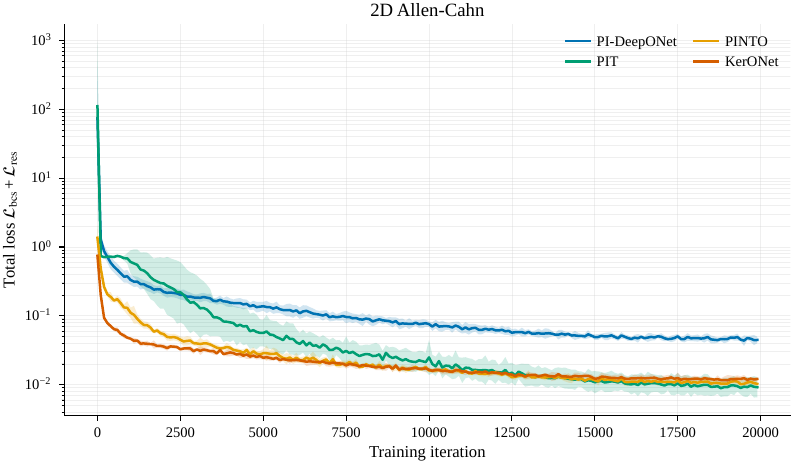}
  \end{subfigure}
  \caption{Training loss curves for each (architecture, PDE) cell. Lines show the geometric mean over the five training seeds; shaded regions span $\pm 1$ standard deviation of $\log_{10}$ loss.}
  \label{fig:loss}
\end{figure}

Table~\ref{tab:pairwise} reports the pairwise comparison of each
baseline against KerONet behind the significance statements of
Section~\ref{sec:headline}.
Table~\ref{tab:results_detail} reports per-PDE detail for each (architecture, PDE) cell, including
HPO-selected parameter counts and per-seed mean training time. Figure \ref{fig:solution_panels_app} shows example spatiotemporal solutions and model errors for 1D Allen-Cahn and diffusion-reaction (see Figure \ref{fig:solution_panels} for corresponding Burgers and advection plots), and Figure~\ref{fig:solution_panels_2d} shows predictions and errors on 2D Allen-Cahn at three times. Per-input-function results are summarized in Figure \ref{fig:strip_plot} and Figure \ref{fig:loss} shows the training loss curves for each cell.

\begin{table}[h]
  \centering
  \caption{Per-cell evaluation details. Relative $L^2$ error is reported as mean $\pm$ std over training seeds. Training time is reported as mean wall-clock time over training seeds.}
  \label{tab:results_detail}
  \begin{tabularx}{\textwidth}{llccrr}
    \toprule
    PDE                                 & Method      & Seeds              & rel-$L^2$ error     & Parameters & Train time \\
    \midrule
    \multirow{4}{*}{Burgers}            & PI-DeepONet & \multirow{4}{*}{5} & 23.44 $\pm$ 2.51 \% & 160,897    & 95s        \\
                                        & PIT         &                    & 7.06 $\pm$ 1.54 \%  & 174,433    & 854s       \\
                                        & PINTO       &                    & 6.17 $\pm$ 1.66 \%  & 145,985    & 1000s      \\
                                        & KerONet     &                    & 3.13 $\pm$ 0.58 \%  & 170,898    & 280s       \\
    \midrule
    \multirow{4}{*}{Advection}          & PI-DeepONet & \multirow{4}{*}{5} & 1.89 $\pm$ 0.28 \%  & 121,953    & 84s        \\
                                        & PIT         &                    & 6.59 $\pm$ 2.66 \%  & 115,201    & 231s       \\
                                        & PINTO       &                    & 3.42 $\pm$ 0.51 \%  & 187,521    & 555s       \\
                                        & KerONet     &                    & 1.89 $\pm$ 0.26 \%  & 153,266    & 127s       \\
    \midrule
    \multirow{4}{*}{Diffusion-reaction} & PI-DeepONet & \multirow{4}{*}{5} & 0.69 $\pm$ 0.08 \%  & 103,841    & 137s       \\
                                        & PIT         &                    & 2.00 $\pm$ 0.67 \%  & 94,145     & 508s       \\
                                        & PINTO       &                    & 1.56 $\pm$ 0.51 \%  & 177,889    & 653s       \\
                                        & KerONet     &                    & 0.63 $\pm$ 0.04 \%  & 177,378    & 216s       \\
    \midrule
    \multirow{4}{*}{1D Allen-Cahn}      & PI-DeepONet & \multirow{4}{*}{5} & 7.54 $\pm$ 9.78 \%  & 121,953    & 160s       \\
                                        & PIT         &                    & 5.72 $\pm$ 3.76 \%  & 102,209    & 572s       \\
                                        & PINTO       &                    & 3.48 $\pm$ 2.93 \%  & 171,841    & 645s       \\
                                        & KerONet     &                    & 1.31 $\pm$ 0.12 \%  & 191,954    & 310s       \\
    \midrule
    \multirow{4}{*}{2D Allen-Cahn}      & PI-DeepONet & \multirow{4}{*}{5} & 15.92 $\pm$ 1.05 \% & 148,737    & 324s       \\
                                        & PIT         &                    & 12.15 $\pm$ 1.83 \% & 180,577    & 2509s      \\
                                        & PINTO       &                    & 6.31 $\pm$ 0.29 \%  & 148,353    & 2573s      \\
                                        & KerONet     &                    & 6.41 $\pm$ 0.11 \%  & 195,858    & 491s       \\
    \bottomrule
  \end{tabularx}
\end{table}

\begin{table}[h]
  \centering
  \caption{Pairwise comparisons against KerONet. Each row reports
    $\Delta\,\text{rel-}L^2 = \text{baseline} - \text{KerONet}$ in percentage
    points; positive values indicate that the baseline architecture has
    higher rel-$L^2$ error than KerONet. Confidence intervals are
    $10{,}000$-replicate paired bootstrap on per-seed means.}
  \label{tab:pairwise}
  \begin{tabularx}{\textwidth}{Xlrcl}
    \toprule
    PDE                                    & Baseline    & $\Delta$ rel-$L^2$ (pp) & Seeds favoring KerONet & 95\% CI (pp)        \\
    \midrule
    \multirow{3}{*}{Burgers}               & PI-DeepONet & $+20.31$                & 5/5                    & $[+18.31,\,+22.23]$ \\
                                           & PIT         & $+3.92$                 & 5/5                    & $[+2.42,\,+5.22]$   \\
                                           & PINTO       & $+3.04$                 & 5/5                    & $[+1.68,\,+4.36]$   \\
    \midrule
    \multirow{3}{*}{Advection}             & PI-DeepONet & $-0.004$                & 2/5                    & $[-0.35,\,+0.40]$   \\
                                           & PIT         & $+4.70$                 & 5/5                    & $[+2.59,\,+6.81]$   \\
                                           & PINTO       & $+1.52$                 & 5/5                    & $[+1.20,\,+1.85]$   \\
    \midrule
    \multirow{3}{2cm}{Diffusion- reaction} & PI-DeepONet & $+0.05$                 & 3/5                    & $[-0.002,\,+0.13]$  \\
                                           & PIT         & $+1.37$                 & 5/5                    & $[+0.85,\,+1.88]$   \\
                                           & PINTO       & $+0.92$                 & 5/5                    & $[+0.60,\,+1.40]$   \\
    \midrule
    \multirow{3}{2cm}{Allen-Cahn (1D)}     & PI-DeepONet & $+6.23$                 & 5/5                    & $[+1.66,\,+15.01]$  \\
                                           & PIT         & $+4.41$                 & 5/5                    & $[+1.89,\,+7.68]$   \\
                                           & PINTO       & $+2.16$                 & 5/5                    & $[+0.78,\,+4.78]$   \\
    \midrule
    \multirow{3}{2cm}{Allen-Cahn (2D)}     & PI-DeepONet & $+9.50$                 & 5/5                    & $[+8.72,\,+10.26]$  \\
                                           & PIT         & $+5.74$                 & 5/5                    & $[+4.58,\,+7.43]$   \\
                                           & PINTO       & $-0.11$                 & 3/5                    & $[-0.40,\,+0.16]$   \\
    \bottomrule
  \end{tabularx}
\end{table}

\subsection{Interpretation}
The interpretations below connect the empirical patterns of
Section~\ref{sec:within-simple-readout} to the distinction between
linear and nonlinear reconstruction developed by
\citet{seidman2022nomad} and \citet{lanthaler2023nonlinear}. We do
not directly inspect the learned representations of any
architecture.

\paragraph{Burgers.}
The Burgers test set spans a range of behaviors depending on IC
amplitude: high-amplitude ICs develop sharp viscous fronts at
input-dependent locations, low-amplitude ICs evolve near-linearly
without front formation, and intermediate ICs span the transition.
A fixed basis $\{t_j(\mathbf{y})\}$ must support all three regimes
simultaneously; the bilinear basis form cannot efficiently span the
near-shock-forming and smooth-evolution regimes together, consistent
with slow Kolmogorov $n$-width decay of the Burgers solution manifold
under heterogeneous IC distributions. \citet{lanthaler2023nonlinear}
prove a lower bound of this kind for DeepONet on inviscid Burgers,
where shocks form; at $\nu = 0.01$ our fronts are viscously smoothed
but sharp, so we expect the same mechanism in attenuated form rather
than the bound itself. KerONet's query-dependent
softmax activates different basis values for different
$(\mathbf{u}, \mathbf{y})$ pairs, providing a mechanism for handling
input-distribution heterogeneity that the fixed bilinear basis
lacks. We observe a $\sim 7.5\times$ accuracy gap over
PI-DeepONet ($3.13\%$ vs.\ $23.44\%$), consistent with this mechanism.
PINTO and PIT, whose iterated cross-attention also provides
query-dependent feature mixing, similarly outperform PI-DeepONet's
bilinear basis ($6.17\%$ and $7.06\%$ respectively). Both nonetheless
trail KerONet in mean accuracy ($1.97\times$ KerONet's error for PINTO
and $2.26\times$ for PIT) and have wider seed-standard deviation ($\pm 1.66\%$
for PINTO and $\pm 1.54\%$ for PIT vs.\ KerONet's $\pm 0.58\%$),
consistent with iterated cross-attention being a less efficient
implementation of the same query-dependent mechanism at our training
budget.

\paragraph{1D Allen-Cahn.}
At $\varepsilon^2 = 10^{-3}$, Allen-Cahn solutions saturate rapidly
toward bistable wells (within $t \approx 0.1$) and
then remain effectively static: in 1D, fronts have no curvature and
do not move. The operator-learning signal is therefore the
front-position pattern set in the long-time solution by the IC's
sign pattern rather than front dynamics. KerONet is more accurate
than PI-DeepONet on every seed ($1.31\%$ vs.\ a mean of $7.54\%$, the
second-largest gap in our benchmark; one PI-DeepONet seed fails at
$25.0\%$, and even against the other four, which average $3.17\%$,
KerONet's advantage is $\sim 2.4\times$), because the operator must place
sharp transitions at IC-determined locations: KerONet's softmax
localizes basis activation to those positions, while the fixed
bilinear basis must approximate localized features through dense
coverage of all possible positions. The gap is smaller than Burgers'
$\sim 7.5\times$ because Allen-Cahn's bistable dynamics drive every
IC to the same long-time structure (a piecewise-constant $\pm 1$
pattern with sharp transitions), differing only in the positions of
those transitions; the Burgers test set ranges across qualitatively
different solution behaviors as IC amplitude varies. Neither PINTO
($3.48\%$) nor PI-DeepONet ($7.54\%$) shows a stable advantage over
the other: per-seed results range from $1.83\%$ to $8.70\%$ for PINTO
and from $2.80\%$ to $25.0\%$ for PI-DeepONet, so the mean comparison
is dominated by seed-to-seed inconsistency rather than a stable
architectural difference ($95\%$ CI on the difference
$[-2.63, +13.91]$\,pp). PIT reaches $5.72\%$. All three exhibit wide
seed variability on Allen-Cahn ($\pm 2.93\%$ for PINTO, $\pm 3.76\%$
for PIT, $\pm 9.78\%$ for PI-DeepONet, against KerONet's
$\pm 0.12\%$), suggesting that their optimization is more sensitive to
initialization on this PDE, or to training-budget effects we do not
isolate in this benchmark. Iterated cross-attention does not
significantly outperform PI-DeepONet's fixed basis on this PDE under
our HPO and training protocols.

\paragraph{2D Allen-Cahn.}
In 2D, the saturated initial condition relaxes into curved interfaces
that move under curvature (Appendix~\ref{subsec:ac2d}), so the
operator's output has localized features whose positions depend on the
input function and change over time. KerONet is $\sim 2.5\times$ more
accurate than PI-DeepONet ($6.41\%$ vs.\ $15.92\%$, lower on all five
seeds), and both iterated-attention architectures also improve on
PI-DeepONet (PINTO $6.31\%$, PIT $12.15\%$), consistent with the
localization argument above. Unlike in 1D, PINTO matches KerONet.
Averaged over all test inputs and seeds, KerONet's error is largest at
$t = 0$ ($12.2\%$ rel-$L^2$) and about $5\%$ from $t = 0.5$ on, while
the errors of PINTO and PIT are smallest at
$t = 0.1$--$0.25$ and grow toward $t = 1$ ($8.5\%$, $17.9\%$; KerONet $5.3\%$). The KerONet--PINTO tie of
Table~\ref{tab:main_results} thus combines PINTO's closer fit to the
initial condition ($8.4\%$ against $12.2\%$ at $t = 0$) with KerONet's
closer fit to the later dynamics.

\paragraph{Diffusion-reaction.}
The operator is a forced parabolic equation with weak reaction
($k = 0.01$). Linearizing around $s \equiv 0$ gives
$\partial_t s = D \partial_x^2 s + f(x)$, a linear operator that
maps $f$ to $s$ as a sum of input-dependent coefficients (linear
functionals of $f$) times fixed query-dependent Green's-function
modes. This linear structure is exactly representable by
PI-DeepONet's bilinear readout: $b_j(f)$ can learn the linear
functional and $t_j(\mathbf{y})$ can learn the Green's-function mode.

PI-DeepONet ($0.69 \pm 0.08\%$) and KerONet ($0.63 \pm 0.04\%$) are
statistically tied on this PDE: the bootstrap $95\%$ CI on the
difference is $[-0.002, +0.13]$ percentage points and brackets zero,
and KerONet is more accurate on $3$ of $5$ seeds. The bilinear
readout's structural fit to smooth linear-in-input operators makes
PI-DeepONet competitive here, and KerONet matches it. PINTO ($1.56\%$) and PIT ($2.00\%$) substantially
trail the simple-readout architectures on this PDE. Their iterated
cross-attention's query-dependent flexibility offers no advantage on
a problem whose Green's-function structure is well-matched by a fixed
basis, and the transformer-style machinery introduces optimization overhead
that manifests as higher mean error.

\paragraph{Advection.}
The operator $\mathcal{G}(u_0)(x, t) = u_0((x - ct) \bmod 1)$ is the
cleanest possible: a periodic translation. KerONet and PI-DeepONet (both $1.89\%$)
are within seed noise of each other ($95\%$ CI on the paired difference
brackets zero), showing that both simple readouts can
express this translation operator efficiently within the smoothness
class of our GRF inputs. This is consistent with \citet{lanthaler2023nonlinear},
whose lower bound for linear reconstruction on advection is driven by
discontinuous inputs: because each solution is a fixed translation of
a smooth GRF sample, its covariance spectrum decays as quickly as
that of the input, and a fixed basis remains efficient.
PINTO ($3.42\%$) and PIT ($6.59\%$) both trail the
simple-readout architectures here due to the overhead of the iterated machinery
with no compensating benefit. PIT exhibits substantially wider seed
variation than PINTO on this PDE ($\pm 2.66\%$ vs.\ $\pm 0.51\%$), with
per-seed mean errors for PIT ranging from $3.67\%$ to $9.42\%$, while
PINTO's stay between $2.86\%$ and $4.21\%$. We do not isolate whether
the cause is loss-landscape multimodality, training-budget effects,
or hyperparameter sensitivity.

\begin{figure}
  \centering
  \includegraphics[width=0.5\linewidth]{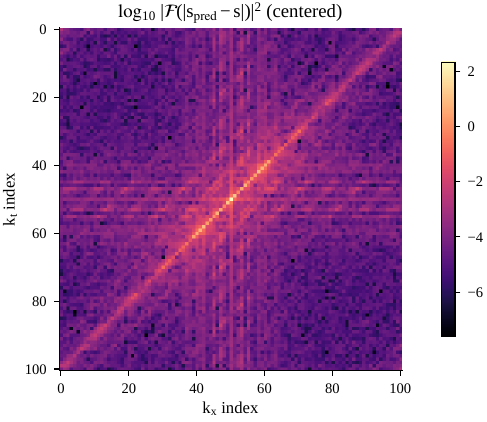}
  \caption{Centered 2D FFT power ($\log_{10}$ scale) of KerONet's
    absolute prediction error on advection. Spectral power
    concentrates along a diagonal ridge through the origin, the
    dual of physical-space structure aligned with the
    characteristic direction $x = ct$.}
  \label{fig:advection_error_fft}
\end{figure}

KerONet's absolute-error map exhibits structure aligned with the
equation's characteristic direction $x = ct$
(Figure~\ref{fig:solution_panels}, advection panel). A 2D Fourier
analysis of the error confirms this directly: spectral power
concentrates along a diagonal ridge in the centered $(k_x, k_t)$
plane (Figure~\ref{fig:advection_error_fft}), the dual of structure
aligned with the characteristic in physical space. This is consistent
with KerONet's softmax having learned a characteristic-aligned
attention pattern. The resulting error is small in magnitude (peak
$4.14\times10^{-3}$, median $1.21\times10^{-3}$) and architecturally
informative rather than pathological.

\subsection{Comparison with published numbers}\label{app:compare}
Our paper-faithful PINTO implementation, with uniform cross-attention
units per the schematic in \citet{boya2025pinto}'s Figure~1, achieves
$3.42\% \pm 0.51\%$ rel-$L^2$ on advection and $6.17\% \pm 1.66\%$ on Burgers.
The PINTO paper reports $2.85\%$ and $5.24\%$ on unseen inputs, but these are
not directly comparable: its released code averages the pointwise error
$|s - \widehat{s}|/(1 + |s|)$ over all test points rather than computing a
relative $L^2$ norm, its advection inputs are PDEBench sums of sinusoids at
advection speed $0.1$ scored over $t \in [0, 2]$, its Burgers inputs come from
a Gaussian random field with unstated parameters scored over $t \in [0, 10]$,
and its hyperparameters were selected differently (Section~\ref{sec:methods}).

Our PI-DeepONet baseline, in contrast, achieves
$1.89\% \pm 0.28\%$ on advection, outperforming our PINTO
implementation and substantially below the
$11.26\% \pm 11.42\%$ baseline reported in the same PINTO paper.
The gap between our PI-DeepONet baseline and theirs reflects, beyond the
metric and data differences above, three differences in the baseline itself: the random Fourier feature lift
in our trunk, a technique \citet{sojitra2026fedonet} report delivers
22--82\% improvement over bare-MLP DeepONets across canonical
operator-learning benchmarks, including $24\%$ on 1D Burgers and
$47\%$ on Allen-Cahn; systematic Optuna-based HPO with held-out
validation, in contrast to manual hyperparameter selection on the
test set; and modern optimizer and learning-rate schedule choices
(AdamW with cosine annealing). The $\pm 11.42\%$ reported by
\citet{boya2025pinto} is, per its released code, the spread of the pointwise
error over all test points rather than an across-seed spread, and is not
comparable to our $\pm 0.28\%$.

The architectural ranking implied by \citet{boya2025pinto} does not survive
on three of the five PDEs we evaluate. PI-DeepONet outperforms
PINTO on advection ($1.89\%$ vs.\ $3.42\%$) and diffusion-reaction
($0.69\%$ vs.\ $1.56\%$). On 1D Allen-Cahn the two are
not statistically separable (PI-DeepONet $7.54\%$, PINTO $3.48\%$;
$95\%$ CI on the difference $[-2.63, +13.91]$\,pp), with both means
driven by unstable seeds. Only on Burgers and 2D Allen-Cahn does PINTO
clearly outperform PI-DeepONet ($6.17\%$ vs.\ $23.44\%$ and $6.31\%$
vs.\ $15.92\%$)---the two PDEs where PI-DeepONet's error is highest
under our protocol---which is consistent with our discussion in Section~\ref{sec:within-simple-readout}: query-dependent feature mixing helps where the operator's output has
input-dependent localized features and the input distribution is
heterogeneous enough to defeat a fixed basis of tractable size.

The result on advection and diffusion-reaction is not a claim that the original
PINTO result was incorrect. Rather, it demonstrates that the apparent
cross-PDE uniform advantage of iterated cross-attention reported in
their comparison is sensitive to baseline tuning and protocol
choices: under a baseline tuned to modern operator-learning
standards, the advantage is not universal.

For PIT \citep{dossantos2023pit}, the original paper reports results
on Burgers and 2D heat, neither of which directly overlaps our 1D
benchmark suite (our Burgers protocol uses GRF inputs and a different
domain than PIT's $10$-mode sinusoidal Burgers). Furthermore, the PIT
paper does not disclose architectural hyperparameters, parameter
counts, or training budgets, so we cannot verify that our HPO-selected
configurations correspond to the configurations the PIT authors would
have preferred. Our PIT implementation faithfully realizes the
architecture specified in \citet{dossantos2023pit}'s
equation~(6)---LayerNorm, multi-head cross-attention with linear
$\mathbf{W}_Q, \mathbf{W}_K, \mathbf{W}_V, \mathbf{W}_O$ projections
with biases (the paper's prose contains a brief, unelaborated
reference to ``MLPs'' for these projections; we interpret it as
bias-inclusion since equation~(6) shows linear projections), and
an outer MLP whose input is the sum of the normalized query and the
attention output (see Appendix~\ref{app:baselines})---with
hyperparameters tuned independently per-PDE under our HPO protocol.
Our reported PIT numbers should be interpreted as
PIT-as-specified-by-the-paper, not as a reproduction of any specific
PIT-paper result.

\section{Parameter-budget study}\label{app:budget}

The main results use a parameter budget of $M = 200{,}000$. To test
whether the architectural ranking depends on this choice, we repeat the
comparison at $M = 100$k, $300$k, and $500$k on Burgers and 1D
Allen-Cahn, and at $M = 500$k on 2D Allen-Cahn. Each
(PDE, $M$, architecture) cell is tuned independently with the
protocol of Section~\ref{sec:methods}, with trials pruned when
$|\theta| > M$ and the search space rescaled to span configurations
that fit within $M$
(Table~\ref{tab:budget_space}; the $200$k spaces are those of
Table~\ref{tab:search_space}). Each selected configuration is then
trained for five seeds and evaluated on the same test set as the main
results. Accuracy is reported in Table~\ref{tab:budget_acc}, pairwise
comparisons in Table~\ref{tab:budget_pairwise}, parameter counts and
training times in Table~\ref{tab:budget_cost}, and HPO compute in
Table~\ref{tab:budget_hpo}. The $200$k columns reproduce
Tables~\ref{tab:main_results} and~\ref{tab:pairwise}.

Within each (PDE, budget) group, the
four studies were extended together under the convergence rule of
Section~\ref{sec:methods} until the best-so-far criterion held for every
architecture; Table~\ref{tab:budget_hpo} gives the resulting number of
non-pruned trials.
\begin{table}[h]
  \centering
  \caption{Budget study: mean per-sample rel-$L^2$ (\%) $\pm$ sample
    standard deviation of per-seed means, five seeds. Bold: lowest mean
    error per column within each PDE, and any architecture statistically
    indistinguishable from it (Table~\ref{tab:budget_pairwise}).}
  \label{tab:budget_acc}
  \small
  \begin{tabular}{llcccc}
    \toprule
    PDE                            & Method      & $100$k                   & $200$k                   & $300$k                   & $500$k                   \\
    \midrule
    \multirow{4}{*}{Burgers}       & PI-DeepONet & 20.30 $\pm$ 1.50         & 23.44 $\pm$ 2.51         & 29.74 $\pm$ 6.58         & 23.31 $\pm$ 1.81         \\
                                   & PIT         & 7.15 $\pm$ 2.07          & 7.06 $\pm$ 1.54          & 9.03 $\pm$ 2.77          & 6.43 $\pm$ 2.29          \\
                                   & PINTO       & 9.04 $\pm$ 2.30          & 6.17 $\pm$ 1.66          & 6.63 $\pm$ 1.80          & 5.90 $\pm$ 2.19          \\
                                   & KerONet     & \textbf{3.55 $\pm$ 0.56} & \textbf{3.13 $\pm$ 0.58} & \textbf{2.43 $\pm$ 0.63} & \textbf{1.90 $\pm$ 0.31} \\
    \midrule
    \multirow{4}{*}{1D Allen-Cahn} & PI-DeepONet & 3.08 $\pm$ 0.56          & 7.54 $\pm$ 9.78          & 9.00 $\pm$ 10.75         & 3.98 $\pm$ 0.95          \\
                                   & PIT         & 6.67 $\pm$ 3.03          & 5.72 $\pm$ 3.76          & 6.86 $\pm$ 4.39          & 10.03 $\pm$ 5.96         \\
                                   & PINTO       & 4.63 $\pm$ 2.58          & 3.48 $\pm$ 2.93          & 4.03 $\pm$ 2.64          & 2.07 $\pm$ 0.41          \\
                                   & KerONet     & \textbf{1.51 $\pm$ 0.06} & \textbf{1.31 $\pm$ 0.12} & \textbf{1.24 $\pm$ 0.32} & \textbf{1.23 $\pm$ 0.07} \\
    \midrule
    \multirow{4}{*}{2D Allen-Cahn} & PI-DeepONet & ---                      & 15.92 $\pm$ 1.05         & ---                      & 16.80 $\pm$ 1.08         \\
                                   & PIT         & ---                      & 12.15 $\pm$ 1.83         & ---                      & 10.06 $\pm$ 0.69         \\
                                   & PINTO       & ---                      & \textbf{6.31 $\pm$ 0.29} & ---                      & \textbf{5.47 $\pm$ 1.24} \\
                                   & KerONet     & ---                      & \textbf{6.41 $\pm$ 0.11} & ---                      & \textbf{6.15 $\pm$ 0.08} \\
    \bottomrule
  \end{tabular}
\end{table}

\begin{table}[h]
  \centering
  \caption{Budget study: pairwise comparisons against KerONet, computed
    as in Table~\ref{tab:pairwise}. Each cell gives
    $\Delta\,\text{rel-}L^2 = \text{baseline} - \text{KerONet}$ (pp), its
    $95\%$ bootstrap CI, and the number of seeds favoring KerONet.}
  \label{tab:budget_pairwise}
  \footnotesize
  \setlength{\tabcolsep}{2pt}
  \begin{tabular}{llccc}
    \toprule
    PDE                            & Budget & vs.\ PI-DeepONet                   & vs.\ PIT                         & vs.\ PINTO                      \\
    \midrule
    \multirow{4}{*}{Burgers}       & $100$k & $+16.74$ $[+15.60,\,+18.08]$ (5/5) & $+3.60$ $[+1.78,\,+5.42]$ (5/5)  & $+5.48$ $[+3.84,\,+7.18]$ (5/5) \\
                                   & $200$k & $+20.31$ $[+18.31,\,+22.23]$ (5/5) & $+3.92$ $[+2.42,\,+5.22]$ (5/5)  & $+3.04$ $[+1.68,\,+4.36]$ (5/5) \\
                                   & $300$k & $+27.30$ $[+22.80,\,+32.84]$ (5/5) & $+6.60$ $[+4.77,\,+8.39]$ (5/5)  & $+4.19$ $[+2.80,\,+5.40]$ (5/5) \\
                                   & $500$k & $+21.41$ $[+20.22,\,+22.65]$ (5/5) & $+4.53$ $[+2.75,\,+6.54]$ (5/5)  & $+4.00$ $[+2.44,\,+5.58]$ (5/5) \\
    \midrule
    \multirow{4}{*}{1D Allen-Cahn} & $100$k & $+1.57$ $[+1.19,\,+2.05]$ (5/5)    & $+5.16$ $[+3.21,\,+7.74]$ (5/5)  & $+3.12$ $[+1.43,\,+5.24]$ (5/5) \\
                                   & $200$k & $+6.23$ $[+1.66,\,+15.01]$ (5/5)   & $+4.41$ $[+1.89,\,+7.68]$ (5/5)  & $+2.16$ $[+0.78,\,+4.78]$ (5/5) \\
                                   & $300$k & $+7.77$ $[+2.27,\,+17.61]$ (5/5)   & $+5.62$ $[+2.61,\,+9.20]$ (5/5)  & $+2.79$ $[+0.92,\,+4.76]$ (5/5) \\
                                   & $500$k & $+2.75$ $[+2.06,\,+3.54]$ (5/5)    & $+8.80$ $[+4.81,\,+14.09]$ (5/5) & $+0.84$ $[+0.50,\,+1.18]$ (5/5) \\
    \midrule
    \multirow{2}{*}{2D Allen-Cahn} & $200$k & $+9.50$ $[+8.72,\,+10.26]$ (5/5)   & $+5.74$ $[+4.58,\,+7.43]$ (5/5)  & $-0.11$ $[-0.40,\,+0.16]$ (3/5) \\
                                   & $500$k & $+10.65$ $[+9.85,\,+11.51]$ (5/5)  & $+3.91$ $[+3.39,\,+4.41]$ (5/5)  & $-0.68$ $[-1.40,\,+0.36]$ (1/5) \\
    \bottomrule
  \end{tabular}
\end{table}

\begin{table}[h]
  \centering
  \caption{Budget study: parameter count (thousands) and mean per-seed
    training time (s) of each HPO-selected configuration, measured as in
    Section~\ref{sec:methods}.}
  \label{tab:budget_cost}
  \footnotesize
  \setlength{\tabcolsep}{4pt}
  \begin{tabular}{llrrrrrrrr}
    \toprule
                                   &        & \multicolumn{2}{c}{PI-DeepONet} & \multicolumn{2}{c}{PIT} & \multicolumn{2}{c}{PINTO} & \multicolumn{2}{c}{KerONet}                                       \\
    \cmidrule(lr){3-4} \cmidrule(lr){5-6} \cmidrule(lr){7-8} \cmidrule(lr){9-10}
    PDE                            & Budget & Params                          & Time                    & Params                    & Time                        & Params & Time      & Params & Time  \\
    \midrule
    \multirow{4}{*}{Burgers}       & $100$k & 51.4                            & 126.0                   & 96.4                      & 726.0                       & 68.6   & 552.5     & 84.8   & 178.0 \\
                                   & $200$k & 160.9                           & 95.3                    & 174.4                     & 854.0                       & 146.0  & 1{,}000.1 & 170.9  & 279.6 \\
                                   & $300$k & 231.1                           & 239.8                   & 219.1                     & 624.1                       & 280.8  & 1{,}390.4 & 228.0  & 270.3 \\
                                   & $500$k & 485.0                           & 149.1                   & 395.9                     & 1{,}214.7                   & 198.4  & 1{,}113.8 & 327.8  & 273.2 \\
    \midrule
    \multirow{4}{*}{1D Allen-Cahn} & $100$k & 88.5                            & 100.6                   & 57.7                      & 438.4                       & 81.1   & 466.4     & 91.3   & 175.5 \\
                                   & $200$k & 122.0                           & 159.6                   & 102.2                     & 571.7                       & 171.8  & 645.2     & 192.0  & 309.9 \\
                                   & $300$k & 189.6                           & 200.6                   & 126.2                     & 496.5                       & 270.4  & 783.3     & 194.9  & 278.5 \\
                                   & $500$k & 150.8                           & 205.0                   & 310.7                     & 1{,}010.0                   & 439.6  & 890.8     & 374.9  & 339.1 \\
    \midrule
    \multirow{2}{*}{2D Allen-Cahn} & $200$k & 148.7                           & 324.2                   & 180.6                     & 2{,}509.0                   & 148.4  & 2{,}573.1 & 195.9  & 491.1 \\
                                   & $500$k & 159.1                           & 206.2                   & 168.9                     & 3{,}507.3                   & 370.0  & 3{,}617.8 & 413.0  & 486.6 \\
    \bottomrule
  \end{tabular}
\end{table}

\begin{table}[h]
  \centering
  \caption{Budget study: HPO compute per study (GPU-hours over completed
    and pruned trials, including extension trials) on the hardware of
    Section~\ref{sec:methods}, and the number of non-pruned trials per
    architecture at which each group met the convergence criterion.
    The budget study used $128.0$ GPU-hours for HPO and $27.9$ for five-seed evaluation. HPO
    compute for the $200$k studies is reported in Table~\ref{tab:train_time}.}
  \label{tab:budget_hpo}
  \small
  \begin{tabular}{llrrrrr}
    \toprule
    PDE                            & Budget & Trials & PI-DeepONet & PIT   & PINTO & KerONet \\
    \midrule
    \multirow{3}{*}{Burgers}       & $100$k & 22     & 0.83        & 5.89  & 4.62  & 1.79    \\
                                   & $300$k & 19     & 1.48        & 5.82  & 8.92  & 2.27    \\
                                   & $500$k & 15     & 1.10        & 6.10  & 5.04  & 1.53    \\
    \midrule
    \multirow{3}{*}{1D Allen-Cahn} & $100$k & 17     & 0.57        & 2.21  & 2.58  & 0.97    \\
                                   & $300$k & 16     & 0.85        & 2.55  & 3.70  & 1.60    \\
                                   & $500$k & 22     & 1.31        & 6.16  & 6.23  & 2.26    \\
    \midrule
    2D Allen-Cahn                  & $500$k & 21     & 2.70        & 28.39 & 17.65 & 2.87    \\
    \bottomrule
  \end{tabular}
\end{table}

\begin{table}[h]
  \centering
  \caption{Budget-study search spaces, in the notation of
    Table~\ref{tab:search_space}. Every space is shared across PDEs.}
  \label{tab:budget_space}
  \footnotesize
  \begin{tabular}{llccc}
    \toprule
    Architecture                 & Hyperparameter                                & $100$k               & $300$k                 & $500$k                    \\
    \midrule
    \multirow{6}{*}{KerONet}     & $S$                                           & \{4, 8, 16, 32\}     & \{4, 8, 16, 32\}       & \{16, 32, 64, 128\}       \\
                                 & $h_\mathrm{branch}$, $h_\mathrm{trunk}$       & \{72, 96, 144\}      & \{128, 160, 224\}      & \{112, 144, 208\}         \\
                                 & $\ell_\mathrm{branch}$, $\ell_\mathrm{trunk}$ & \{2, 3, 4\}          & \{2, 3, 4\}            & \{2, 3, 4\}               \\
                                 & $d_k$, $d_v$                                  & \{8, 16, 32\}        & \{20, 40, 80\}         & \{16, 32, 64\}            \\
                                 & $m_f$                                         & \{24, 48, 96\}       & \{32, 64, 128\}        & \{32, 64, 128\}           \\
                                 & $h_\mathrm{post}$                             & \{8, 16, 32\}        & \{16, 32, 64\}         & \{16, 32, 64\}            \\
    \midrule
    \multirow{4}{*}{PI-DeepONet} & $p$                                           & \{48, 96, 144, 192\} & \{96, 192, 288, 384\}  & \{192, 384, 576, 768\}    \\
                                 & $h_\mathrm{branch}$, $h_\mathrm{trunk}$       & \{64, 96, 128, 192\} & \{128, 160, 224, 320\} & \{128, 192, 288, 384\}    \\
                                 & $\ell_\mathrm{branch}$, $\ell_\mathrm{trunk}$ & \{2, 3, 4, 5\}       & \{2, 3, 4, 5\}         & \{2, 3, 4, 5\}            \\
                                 & $m_f$                                         & \{16, 32, 64\}       & \{32, 64, 128\}        & \{32, 64, 128\}           \\
    \midrule
    \multirow{4}{*}{PIT}         & $L_\mathrm{b}$                                & \{1, 2, 3, 4\}       & \{1, 2, 3, 4\}         & \{2, 3, 4, 5\}            \\
                                 & $n_\mathrm{heads}$                            & \{1, 2, 4\}          & \{1, 2, 4\}            & \{2, 4, 8\}               \\
                                 & $d_\mathrm{model}$, $d_k$                     & \{24, 48, 64, 96\}   & \{48, 80, 112, 160\}   & \{40, 72, 104, 136, 160\} \\
                                 & $p_\mathrm{e}$                                & \{16, 32, 64\}       & \{16, 32, 64\}         & \{16, 32, 64\}            \\
    \midrule
    \multirow{3}{*}{PINTO}       & $L_\mathrm{c}$                                & \{1, 2, 3, 4\}       & \{1, 2, 3, 4\}         & \{2, 3, 4, 5\}            \\
                                 & $n_\mathrm{heads}$                            & \{1, 2, 4\}          & \{1, 2, 4\}            & \{2, 4, 8\}               \\
                                 & $d_\mathrm{model}$, $d_k$                     & \{24, 48, 64, 96\}   & \{48, 80, 112, 160\}   & \{40, 72, 104, 136, 160\} \\
    \bottomrule
  \end{tabular}
\end{table}

\paragraph{Findings.} On Burgers, KerONet has the lowest error at
every budget, and its error falls monotonically from $3.55\%$ at
$100$k to $1.90\%$ at $500$k, while no baseline improves consistently
with budget. Every comparison favors KerONet on all five seeds with a
CI excluding zero, and its margin over the next-best architecture does
not narrow ($2.0$--$3.1\times$ across budgets). On 1D Allen-Cahn,
KerONet again has the lowest error at every budget, falling from
$1.51\%$ to $1.23\%$, but its margin over PINTO narrows at $500$k, from
$2.7$--$3.3\times$ at $100$k--$300$k to $1.7\times$ ($2.07\%$ vs.\
$1.23\%$; CI $[+0.50, +1.18]$\,pp, 5/5 seeds).
PI-DeepONet's large spread at $300$k reflects one seed that fails to
converge ($28.1\%$), with the other four at $3.1$--$6.5\%$, as at
$200$k ($25.0\%$, against $2.8$--$3.5\%$).
On 2D Allen-Cahn, KerONet and PINTO remain
statistically tied at $500$k, and both improve on their $200$k errors
(KerONet $6.41\% \to 6.15\%$, PINTO $6.31\% \to 5.47\%$). PINTO is
more accurate on $4$ of $5$ seeds; its wider spread ($\pm 1.24\%$)
reflects one seed at $7.56\%$, with the other four at
$4.6$--$5.6\%$. Across all cells, KerONet trains $2.1$--$7.4\times$
faster than PINTO and $1.8$--$7.2\times$ faster than PIT.

\section{Readout ablation}\label{app:ablation}

KerONet differs from PI-DeepONet in its softmax readout, its
$d_v$-dimensional value slots, and its post-readout MLP. To isolate the
softmax, we evaluate \emph{mKerONet}, which keeps KerONet's branch, trunk, and
Fourier lift but sets $d_v = 1$ and removes the post-readout MLP:
\begin{equation*}
  \widehat{s}(\mathbf{y}; \mathbf{u})
  = \sum_{j=1}^{S} \alpha_j(\mathbf{u}, \mathbf{y})\, v_j(\mathbf{u}) + b_0,
  \qquad
  \boldsymbol{\alpha}(\mathbf{u}, \mathbf{y})
  = \mathrm{softmax}\!\left(\frac{\mathbf{K}(\mathbf{u})\, \mathbf{q}(\mathbf{y})}{\sqrt{d_k}}\right),
\end{equation*}
where the $v_j(\mathbf{u})$ are scalars produced by the branch---the sub-architecture used in the
proof of Theorem~\ref{thm:keronet-uat}
(Remark~\ref{rem:dv-choice}). Each
prediction is a convex combination of $S$ branch outputs. mKerONet
differs from PI-DeepONet only in the readout and in its
activation (GELU versus tanh).
Any advantage over PI-DeepONet therefore predominantly comes from the
input-dependent softmax weighting, not from added decoder capacity. mKerONet is tuned with the protocol of
Section~\ref{sec:methods} over KerONet's search space with $d_v$ and
$h_\mathrm{post}$ removed, at the $200$k cap on all five benchmarks and
additionally at $500$k on 2D Allen-Cahn (Appendix~\ref{app:budget});
each study ran until the best-so-far criterion held, with at least as
many non-pruned trials as the architectures it is compared against
($17$, $19$, $24$, $15$, $21$, and $21$, in the row order of
Table~\ref{tab:ablation}).
Selected configurations are evaluated over five seeds on the same test
sets as the other architectures.

\begin{table}[h]
  \centering
  \caption{Readout ablation: mean per-sample rel-$L^2$ (\%) $\pm$
    sample standard deviation of per-seed means, five seeds. $\Delta$ is
    baseline $-$ mKerONet in percentage points (positive: mKerONet more
    accurate), with $95\%$ bootstrap CIs computed as in
    Table~\ref{tab:pairwise} and the number of seeds favoring mKerONet.
    Budgets are $200$k unless marked. The lowest error per row, and any
    architecture statistically indistinguishable from it, is in bold.}
  \label{tab:ablation}
  \footnotesize
  \setlength{\tabcolsep}{2pt}
  \begin{tabular}{lccccc}
    \toprule
    PDE            & PI-DeepONet              & KerONet                  & mKerONet                 & $\Delta$ vs.\ PI-DeepONet          & $\Delta$ vs.\ KerONet           \\
    \midrule
    Burgers        & 23.44 $\pm$ 2.51         & 3.13 $\pm$ 0.58          & \textbf{2.33 $\pm$ 0.46} & $+21.11$ $[+19.37,\,+22.70]$ (5/5) & $+0.80$ $[+0.35,\,+1.25]$ (5/5) \\
    Advection      & \textbf{1.89 $\pm$ 0.28} & \textbf{1.89 $\pm$ 0.26} & \textbf{1.97 $\pm$ 0.18} & $-0.08$ $[-0.34,\,+0.27]$ (1/5)    & $-0.08$ $[-0.32,\,+0.17]$ (1/5) \\
    Diff.-reaction & \textbf{0.69 $\pm$ 0.08} & \textbf{0.63 $\pm$ 0.04} & 2.34 $\pm$ 3.45          & $-1.65$ $[-4.69,\,-0.08]$ (0/5)    & $-1.71$ $[-4.81,\,-0.11]$ (0/5) \\
    1D Allen-Cahn  & 7.54 $\pm$ 9.78          & \textbf{1.31 $\pm$ 0.12} & \textbf{1.38 $\pm$ 0.20} & $+6.16$ $[+1.72,\,+14.75]$ (5/5)   & $-0.07$ $[-0.28,\,+0.12]$ (2/5) \\
    2D Allen-Cahn  & 15.92 $\pm$ 1.05         & \textbf{6.41 $\pm$ 0.11} & 7.07 $\pm$ 0.28          & $+8.84$ $[+8.14,\,+9.58]$ (5/5)    & $-0.66$ $[-0.94,\,-0.48]$ (0/5) \\
    \quad $500$k   & 16.80 $\pm$ 1.08         & \textbf{6.15 $\pm$ 0.08} & \textbf{6.10 $\pm$ 0.10} & $+10.70$ $[+9.93,\,+11.55]$ (5/5)  & $+0.05$ $[-0.03,\,+0.14]$ (2/5) \\
    \bottomrule
  \end{tabular}
\end{table}

\begin{table}[h]
  \centering
  \caption{Readout size of each HPO-selected configuration: KerONet's
    value components $S d_v$ (with $S \times d_v$), mKerONet's $S$ scalar
    values, and PI-DeepONet's basis size $p$ (with the largest value in
    its search space).}
  \label{tab:components}
  \footnotesize
  \begin{tabular}{llrrr}
    \toprule
    PDE                            & Budget & KerONet $S d_v$            & mKerONet $S$ & PI-DeepONet $p$ (max) \\
    \midrule
    \multirow{4}{*}{Burgers}       & $100$k & $256$ ($16 \times 16$)     & ---          & $48$ ($192$)          \\
                                   & $200$k & $512$ ($16 \times 32$)     & $32$         & $192$ ($256$)         \\
                                   & $300$k & $320$ ($16 \times 20$)     & ---          & $288$ ($384$)         \\
                                   & $500$k & $1{,}024$ ($64 \times 16$) & ---          & $768$ ($768$)         \\
    \midrule
    Advection                      & $200$k & $256$ ($4 \times 64$)      & $8$          & $128$ ($256$)         \\
    Diffusion-reaction             & $200$k & $256$ ($4 \times 64$)      & $4$          & $128$ ($256$)         \\
    \midrule
    \multirow{4}{*}{1D Allen-Cahn} & $100$k & $256$ ($32 \times 8$)      & ---          & $96$ ($192$)          \\
                                   & $200$k & $128$ ($8 \times 16$)      & $4$          & $128$ ($256$)         \\
                                   & $300$k & $160$ ($8 \times 20$)      & ---          & $96$ ($384$)          \\
                                   & $500$k & $1{,}024$ ($32 \times 32$) & ---          & $192$ ($768$)         \\
    \midrule
    \multirow{2}{*}{2D Allen-Cahn} & $200$k & $256$ ($8 \times 32$)      & $32$         & $64$ ($256$)          \\
                                   & $500$k & $1{,}024$ ($32 \times 32$) & $32$         & $384$ ($768$)         \\
    \bottomrule
  \end{tabular}
\end{table}

\paragraph{Findings.} The softmax readout alone retains KerONet's
advantage over PI-DeepONet wherever KerONet has one: mKerONet is more
accurate than PI-DeepONet on Burgers, 1D Allen-Cahn, and 2D Allen-Cahn
(at both budgets), on all five seeds. Relative to KerONet, it is
statistically tied on advection, 1D Allen-Cahn, and 2D Allen-Cahn at
$500$k and more accurate on Burgers, indicating that on these benchmarks, the parameters spent on the
vector-valued slots and the post-readout MLP yield similar benefits when invested elsewhere.
The exceptions are 2D Allen-Cahn at $200$k, where
KerONet is more accurate on all five seeds
($\Delta = -0.66$ $[-0.94,\,-0.48]$\,pp), and diffusion-reaction,
where one of five mKerONet seeds fails to converge ($8.5\%$) and the
other four ($0.74$--$0.86\%$) still trail KerONet
($0.63 \pm 0.04\%$). On advection, mKerONet,
KerONet, and PI-DeepONet are statistically tied.

Readout size does not explain the advantage
(Table~\ref{tab:components}). KerONet's value space is often larger
than PI-DeepONet's basis, but mKerONet matches or exceeds KerONet's
advantage over PI-DeepONet with $4$, $32$, and $32$ scalar values on
1D Allen-Cahn, Burgers, and 2D Allen-Cahn at $500$k, against PI-DeepONet
bases of $128$, $192$, and $384$ functions; on 2D Allen-Cahn at $200$k
it retains $8.8$ of KerONet's $9.5$\,pp advantage with $32$ values
against $p = 64$. On Burgers, PI-DeepONet's selected
basis grows with the budget and reaches the largest available
($p = 768$) at $500$k without closing the gap ($23.31\%$ vs.\
$1.90\%$; Table~\ref{tab:budget_acc}).

\section{Limitations}\label{app:limitations}

This appendix expands the disclosure of limitations begun in the main
body. We organize them into five categories: methodological scope,
comparison scope, problem scope, theoretical scope, and reproducibility.

\subsection{Methodological scope}

\paragraph{Statistical power.} Statistical power is limited by our
five-seed budget; we report bootstrap confidence intervals as the
primary statistic. Each (architecture, PDE) cell is evaluated over
five training seeds, with each seed independently re-rolling the GRF
training-data realization, per-iteration mini-batch indices, and
model-parameter initialization. With $n = 5$, paired hypothesis tests
have limited power, particularly for detecting small effects. The
seed-direction count (e.g., ``5/5 seeds favoring KerONet'') in
Table~\ref{tab:pairwise} complements the bootstrap CIs by reporting
consistency of effect direction without distributional assumptions;
we observe consistent direction on the comparisons we highlight, but
the small sample limits absolute statistical strength. A larger seed
budget would improve precision but was not feasible within our
compute envelope (Table~\ref{tab:train_time}). The seed-standard-deviation
columns of Table~\ref{tab:main_results} should be read as descriptive
of seed-to-seed variability rather than as precise estimators of the
true population standard deviation.

\paragraph{Training protocol.} We report accuracy at a fixed training
protocol of $20{,}000$ iterations with fixed optimizer,
learning-rate schedule, loss weighting, batch size,
and supervision-point counts; whether
modifying this protocol would produce qualitatively different results
is a question we do not investigate. Protocol-uniformity is a
deliberate methodological choice---varying the protocol per
architecture would introduce a tuned-protocol confound---but means
that any architecture-protocol interaction is unobserved. Adaptive
loss-weighting schemes (e.g., NTK-based, gradient-balancing) could
change the architectural ranking, particularly on PDEs where one
loss term dominates the other; we do not investigate these
interactions. The mini-batch and supervision-point counts follow
\citet{boya2025pinto}; we did not perform a sensitivity analysis on
these.

\paragraph{Evaluation metrics.} Our comparison is scoped to accuracy
and training-cost metrics under a fixed sensor count. Accuracy is
reported as mean per-sample relative $L^2$ error; cost is reported
as wall-clock training time on a single 24GB NVIDIA RTX 4090 GPU. Other
norms ($L^\infty$ for worst-case error, $H^1$ for derivative-sensitive
comparisons, energy or dissipation diagnostics for physical-quantity
preservation) might rank architectures differently. Inference cost is
characterized asymptotically in Appendix~\ref{app:complexity} but not
benchmarked empirically. Memory cost is not separately reported.
Long-time integration beyond the training time-domain ($t > 1$) is not
tested, nor is out-of-distribution generalization beyond the GRF input
distribution. Wall-clock training time includes JIT compilation
overhead, which is amortized differently across architectures with
different graph-construction costs; for the $20{,}000$-iteration
budget this is a small fraction of total time but is not separately
reported.

\subsection{Comparison scope}

\paragraph{Baseline selection.} Our baselines are PI-DeepONet
\citep{wang2021pideeponet}, PIT \citep{dossantos2023pit}, and PINTO
\citep{boya2025pinto}---three published architectures designed for
physics-informed operator learning under pure-physics
training. Other operator-learning architectures (GNOT, OFormer,
Transolver, ONO~\citep{xiao2024orthogonalattention}, FNO variants, etc.) are excluded as detailed in
Appendix~\ref{app:baselines}: in the literature they are trained in
data-driven or hybrid regimes, and adapting them to pure
physics-informed training would introduce its own confounds. Our
architectural claims are therefore scoped to the iterated-attention
versus single-softmax-readout comparison within physics-informed
training.

\paragraph{Per-architecture hyperparameter envelopes.} Each
architecture is tuned independently per PDE under our $200{,}000$-parameter
cap, with search ranges chosen to bracket published recommendations
and span feasible regions of the budget (Appendix~\ref{app:hpo:search-spaces}).
Search envelopes are equalized where natural, but the architectures' intrinsic parameter allocations differ. We rely on TPE to
find good configurations within each envelope, but cannot exclude
that a different search budget or sampler would shift hyperparameter
selections and hence architectural ranking. The $15$--$24$ non-pruned
trials per cell, though motivated by observed convergence, are small for the dimensionality of the search spaces. The single-checkpoint pruning at iteration $5{,}000$ may prematurely cut configurations that benefit from late-training dynamics, though we have no direct evidence this affected the
selected configurations.

\paragraph{Activation and initialization confounds.} The four
architectures are not activation-matched; each is equipped with its published recommendation. We adopt the published activations to give each architecture its intended inductive bias rather than impose a uniform activation that would conflict with published convention; the trade-off is that isolated effects of activation versus readout structure cannot be
disentangled from our results. Initialization is Glorot-uniform across
all architectures, matching standard convention.

\subsection{Problem scope}

\paragraph{Spatial dimension and geometry.} Four of our five PDEs are
1D in space on $[0,1]$, and 2D Allen-Cahn is posed on the periodic unit
square; all share the temporal axis $[0,1]$ and use fixed, uniform
sensor grids. We present
KerONet as a general operator-learning architecture and evaluate it
in its base form; three-dimensional problems, irregular geometries,
specific PDE families, and characteristic failure modes may
benefit from architectural adaptations---analogous to how FNO \citep{li2021fno} and
related neural operators have been specialized into variants such
as GINO \citep{li2023gino} for large-scale 3D irregular geometries,
U-FNO \citep{wen2022ufno} for multiphase flow, and MWT
\citep{gupta2021mwt} for multi-scale dynamics via multiwavelet
bases---that we do
not develop here. Our results characterize the base architecture;
whether a KerONet family adapted to such settings would compete
with other purpose-built operators is an open question.

\paragraph{Boundary condition types.} Four PDEs use periodic boundary conditions; one
uses homogeneous Dirichlet. We do not test Neumann, Robin, time-varying,
or non-homogeneous Dirichlet conditions. Architectural choices that
interact with boundary handling (explicit boundary embedding versus
soft enforcement via boundary loss) are not differentially evaluated.

\paragraph{Input function distribution.} All five PDEs use Gaussian
random field inputs with fixed covariance parameters. Other input
distributions---sinusoidal superpositions, Gaussian mixtures, piecewise
linear or piecewise constant inputs, sparse or discontinuous
inputs---are not tested.

\paragraph{Reference solution accuracy.} Burgers and 1D Allen-Cahn
reference trajectories are computed by ETDRK4 on a $4{,}096$-point
periodic Fourier grid with $\Delta t = 10^{-4}$, then interpolated to
the $101 \times 101$ evaluation grid; diffusion-reaction reference
trajectories are computed by LSODA \citep{petzold1983lsoda} on the
$101$-point FD grid directly; advection uses the analytic closed-form
solution; 2D Allen-Cahn references use ETDRK4 on a $96 \times 96$
grid with $\Delta t = 5 \times 10^{-3}$, which agrees with a
$256 \times 256$, $\Delta t = 10^{-3}$ solve to $0.08\%$ mean rel-$L^2$.
Reference solver accuracy is not uniform across PDEs, and
the $4{,}096 \to 101$ interpolation introduces a small downsampling
error on Burgers and 1D Allen-Cahn. Apart from the 2D check, we do not perform sensitivity
analysis on reference-solver parameters and cannot rule out that the
sub-percent rel-$L^2$ floors observed for some
(architecture, PDE) cells are partially attributable to reference-solver
error rather than architectural limitation.

\subsection{Theoretical scope}

\paragraph{Universal approximation is asymptotic.} Theorem~\ref{thm:keronet-uat}
establishes that KerONet can approximate any continuous nonlinear
operator on a compact set of input functions to arbitrary precision,
given sufficient $m$, $S$, $d_k$, $d_v$, and sub-network capacity. The
theorem is non-quantitative: it gives no rate of convergence, no
bound on $S$ as a function of $\epsilon$, and no guidance on
optimization. The empirical advantage of KerONet observed at our
$100{,}000$--$500{,}000$-parameter budgets is consistent with the theorem but not
implied by it; an architecture with universal approximation can
underperform another universal architecture at any finite parameter
count. We do not pursue tighter approximation bounds (e.g., Kolmogorov
$n$-width arguments, rate-of-convergence theorems, or
parameter-efficiency lower bounds) in this work.

\paragraph{Optimization landscape.} KerONet's softmax readout induces
a loss landscape we do not analyze. The empirical observation that
KerONet's training is more reproducible across seeds than the
iterated-attention architectures is consistent with a smoother loss
landscape but is not evidence of one; we provide no theoretical
characterization. The mechanistic explanations in
Section~\ref{sec:within-simple-readout} and
Appendix~\ref{app:per-pde} are interpretations of the empirical
patterns we observe, not derivations from architectural first
principles, and should not be read as predictions of KerONet's
behavior on PDEs outside our benchmark.

\subsection{Reproducibility}

\paragraph{Implementation and hardware.} All experiments use JAX \citep{jax2018github} with
XLA compilation on a single 24GB NVIDIA RTX 4090 GPU. Floating-point
operation ordering and library kernel choices in JAX/XLA differ from
those of PyTorch or TensorFlow; bit-exact reproduction in another
framework is not expected, though qualitative architectural rankings
should be stable. Wall-clock timings (Tables~\ref{tab:train_time}
and~\ref{tab:results_detail}, Section~\ref{sec:cost}) are hardware-specific: relative orderings
across architectures are expected to hold on other modern GPUs, but
absolute timings will vary with hardware and software-stack versions.
Seeds are specified and fixed for all model initialization, data generation, and batch/point sampling.
Exact seeds can be found in the GitHub repository\footnote{\url{https://github.com/sddale/keronet}}.

\paragraph{HPO determinism.} The Optuna TPE sampler is seeded
deterministically; within a study, each
trial's training-data realization is fixed and per-iteration
mini-batch indices are seeded by trial number. Subsequent TPE trials
depend on the sequence of validation losses returned by previously
completed trials, however, so the trial sequence is not strictly
reproducible across re-runs of the optimization. The qualitative
shape of the search and the best-so-far convergence behavior
(Figure~\ref{fig:convergence}) are stable; the specific
HPO-selected configurations could differ if the optimization were
re-run, though we have no evidence that the architectural ranking
is sensitive to this variation.

\section{Broader Impacts}\label{app:impacts}

KerONet is a foundational architecture for physics-informed operator
learning. The most direct anticipated impact is positive: faster and
more data-efficient surrogates for scientific computing, with
potential applications in climate modeling, materials science, and
engineering design where labeled training data is scarce or
expensive to generate. By demonstrating that a single-softmax readout
can match or exceed iterated cross-attention on a benchmark of
physics-informed PDEs, KerONet may also reduce the compute budget
required to train operator surrogates relative to transformer-based
alternatives.

Regarding risks, the work has no direct path to negative
applications: it does not involve human subjects, personal data,
generative modeling of sensitive content, or any other vector for
misuse. Generic considerations apply to any physics-informed
surrogate---miscalibrated or out-of-distribution predictions in
safety-critical settings could cause downstream harm if deployed
without external validation---and standard scientific-computing
practice (uncertainty quantification, validation against
high-fidelity solvers) is the appropriate mitigation.

\newpage
\section*{NeurIPS Paper Checklist}

\begin{enumerate}
      \item {\bf Claims}
      \item[] Question: Do the main claims made in the abstract and introduction accurately reflect the paper's contributions and scope?
      \item[] Answer: \answerYes{}
      \item[] Justification: The abstract and introduction state four
            main claims, each supported by a specific component of the paper:
            (i)~KerONet, a single-softmax-readout extension of PI-DeepONet's
            branch-trunk decomposition, is specified in
            Section~\ref{sec:keronet}; (ii)~a universal approximation theorem
            (Theorem~\ref{thm:keronet-uat}) is summarized in Section~\ref{sec:keronet}
            and stated and proved in Appendix~\ref{app:uat}; (iii)~the empirical comparison
            against PI-DeepONet, PIT, and PINTO on five PDEs (four canonical 1D
            benchmarks and 2D Allen-Cahn) is
            reported in Section~\ref{sec:headline} with pairwise comparisons in
            Table~\ref{tab:pairwise} (Appendix~\ref{app:per-pde}), training times in
            Table~\ref{tab:train_time}, and compute costs in
            Section~\ref{sec:cost}; and (iv)~the architectural conclusion that,
            on these benchmarks, query-dependent feature mixing can be realized
            without the transformer machinery usually built around it follows
            from the head-to-head accuracy,
            reproducibility, and training-time results in Sections~\ref{sec:keronet-wins}--\ref{sec:cost}.
            The scope of the claims---five PDEs in one and two spatial
            dimensions, under
            physics-informed training at matched parameter budgets
            ($100{,}000$--$500{,}000$) and a
            unified training/HPO protocol---is stated explicitly in the abstract
            and introduction. Limitations, including the fixed sensor grids, and
            future work are noted in
            Section~\ref{sec:conclusion} with expanded discussion in
            Appendix~\ref{app:limitations}.

      \item {\bf Limitations}
      \item[] Question: Does the paper discuss the limitations of the work performed by the authors?
      \item[] Answer: \answerYes{}
      \item[] Justification: The main limitations are stated in Section~\ref{sec:conclusion} under ``Limitations and Future work'': fixed, uniform sensor grids; untested three-dimensional problems, irregular geometries, and variable or sparse sensor sets; untested uniform-weight and softmax-free readouts; untested loss-balancing schemes; and parameter budgets outside $100$k--$500$k. Appendix~\ref{app:limitations} expands on these and on further methodological, comparison, problem, theoretical, and reproducibility limitations.

      \item {\bf Theory assumptions and proofs}
      \item[] Question: For each theoretical result, does the paper provide the full set of assumptions and a complete (and correct) proof?
      \item[] Answer: \answerYes
      \item[] Justification: The paper presents one theoretical result,
            Theorem~\ref{thm:keronet-uat}. All assumptions are stated explicitly in the
            setup section preceding the theorem and
            summarized in the theorem statement. A sketch introduces the proof. The complete formal proof
            appears in Appendix~\ref{app:uat}, with the supporting
            Lemma~\ref{lem:keronet-contains-bilinear} stated, proved, and cross-referenced
            separately. The proof composes three classical results, each cited
            at the point of use. The theorem, lemma, remarks, and the equations the proof
            refers to are numbered and cross-referenced.

      \item {\bf Experimental result reproducibility}
      \item[] Question: Does the paper fully disclose all the information needed to reproduce the main experimental results of the paper to the extent that it affects the main claims and/or conclusions of the paper (regardless of whether the code and data are provided or not)?
      \item[] Answer: \answerYes
      \item[] Justification: The paper specifies all components needed to
            reproduce the main results. The KerONet architecture is defined
            algorithmically in Section~\ref{sec:keronet}, with all
            sub-network types, dimensions, activations, and the readout
            mechanism stated explicitly. The baseline architectures
            (PI-DeepONet, PIT, PINTO) follow their published descriptions and
            are summarized with deviation notes in
            Appendix~\ref{app:baselines}. The five PDE benchmarks, their
            boundary conditions and spatiotemporal domains, and the GRF input
            distribution are defined in Appendix~\ref{app:problems}. Reference solvers are documented
            in the same location. The training protocol is fixed across all architectures and reported in Section~\ref{sec:methods}. The HPO procedure and the per-architecture, per-PDE search spaces are given in Appendix~\ref{app:hpo}, with the
            HPO-selected best configurations tabulated explicitly
            (Table~\ref{tab:best_hparams}). Seeds are
            fixed and specified in the source code for model initialization, data generation, and samplings. Hardware and software stack are reported. Together, these specifications are sufficient for an independent
            re-implementation to retrace our experiments.

      \item {\bf Open access to data and code}
      \item[] Question: Does the paper provide open access to the data and code, with sufficient instructions to faithfully reproduce the main experimental results, as described in supplemental material?
      \item[] Answer: \answerYes{}
      \item[] Justification: The code is publicly available under the MIT License at \url{https://github.com/sddale/keronet}, together with the HPO studies and per-seed evaluation results behind every reported number. Its README documents installation, with dependency versions pinned, and gives the commands that regenerate the paper's tables and figures.

      \item {\bf Experimental setting/details}
      \item[] Question: Does the paper specify all the training and test details (e.g., data splits, hyperparameters, how they were chosen, type of optimizer) necessary to understand the results?
      \item[] Answer: \answerYes
      \item[] Justification: The paper specifies all training and test
            details. The optimizer, learning-rate schedule, iteration budget,
            batch size, loss weighting, and supervision-point structure are
            reported in Section~\ref{sec:methods} and held fixed across all
            architectures. Hyperparameters were selected by automated HPO; the
            HPO procedure (sampler, parameter-budget cap, trial budget, and
            pruning policy) is documented in
            Appendix~\ref{app:hpo:protocol}, the per-architecture, per-PDE
            search spaces appear in Appendix~\ref{app:hpo:search-spaces}, and
            the HPO-selected best configurations for each (architecture, PDE)
            cell are tabulated in Appendix~\ref{app:hpo:selected}. Reference
            solvers used to generate evaluation trajectories are specified in
            Appendix~\ref{app:problems}. Training and test set seeding protocols are described in Section~\ref{sec:methods}.

      \item {\bf Experiment statistical significance}
      \item[] Question: Does the paper report error bars suitably and correctly defined or other appropriate information about the statistical significance of the experiments?
      \item[] Answer: \answerYes{}
      \item[] Justification: We report bootstrap 95\% confidence intervals (Table \ref{tab:pairwise}), as appropriate for the size of our $5$-seed evaluation. Accuracy metrics are accompanied by the sample standard deviation of per-seed means (e.g., Table~\ref{tab:main_results}). Strip plots of per-input-function error, with box plots marking the median and IQR, are included for each (architecture, PDE) cell in Figure~\ref{fig:strip_plot}. Training loss curves (Figure~\ref{fig:loss}) show the geometric mean across seeds, with $\pm 1$ standard deviation of $\log_{10}$ loss as shaded regions.

      \item {\bf Experiments compute resources}
      \item[] Question: For each experiment, does the paper provide sufficient information on the computer resources (type of compute workers, memory, time of execution) needed to reproduce the experiments?
      \item[] Answer: \answerYes{}
      \item[] Justification: Required GPU-hours for HPO and evaluation (including training) on the five PDEs are included in Table~\ref{tab:train_time}, alongside per-seed training times; the parameter-budget study's training times and HPO compute are in Tables~\ref{tab:budget_cost} and~\ref{tab:budget_hpo}. We state that each job ran on a single 24GB NVIDIA RTX 4090 GPU. Note: we do not provide the compute budget for preliminary experiments.

      \item {\bf Code of ethics}
      \item[] Question: Does the research conducted in the paper conform, in every respect, with the NeurIPS Code of Ethics \url{https://neurips.cc/public/EthicsGuidelines}?
      \item[] Answer: \answerYes{}
      \item[] Justification: We offer full method and code transparency, we do not have human subjects, and all used data was generated by the authors specifically for this work.

      \item {\bf Broader impacts}
      \item[] Question: Does the paper discuss both potential positive societal impacts and negative societal impacts of the work performed?
      \item[] Answer: \answerYes{}
      \item[] Justification: Broader impacts are discussed in Appendix~\ref{app:impacts}.

      \item {\bf Safeguards}
      \item[] Question: Does the paper describe safeguards that have been put in place for responsible release of data or models that have a high risk for misuse (e.g., pre-trained language models, image generators, or scraped datasets)?
      \item[] Answer: \answerNA{}
      \item[] Justification: The paper proposes a new operator-learning
            architecture for solving partial differential equations and does
            not release pre-trained language models, image or media
            generators, scraped datasets, or any other artifact with a high
            risk for misuse.

      \item {\bf Licenses for existing assets}
      \item[] Question: Are the creators or original owners of assets (e.g., code, data, models), used in the paper, properly credited and are the license and terms of use explicitly mentioned and properly respected?
      \item[] Answer: \answerYes{}
      \item[] Justification: All data and models were generated by the authors; no external datasets or pretrained models are used. The software we build on is used under its license: JAX 0.5.3 \citep{jax2018github} and Optax 0.2.8 (Apache-2.0), Optuna 4.8.0 \citep{akiba2019optuna} (MIT), SciPy 1.17.1 \citep{virtanen2020scipy} and NumPy 2.4.4 (BSD-3-Clause), and Matplotlib 3.10.8 (Matplotlib license).

      \item {\bf New assets}
      \item[] Question: Are new assets introduced in the paper well documented and is the documentation provided alongside the assets?
      \item[] Answer: \answerYes
      \item[] Justification: The code release at \url{https://github.com/sddale/keronet},
            under the MIT License, contains the KerONet
            implementation, baseline architectures (PI-DeepONet, PIT, PINTO),
            PDE definitions and reference solvers, training and evaluation
            scripts, HPO configurations and studies, the selected configurations,
            and the per-seed evaluation results behind the reported numbers. A README documents installation,
            dependencies, and usage. The release contains only software and experiment artifacts; no human-subject data, scraped data, or third-party assets requiring license attribution are included.

      \item {\bf Crowdsourcing and research with human subjects}
      \item[] Question: For crowdsourcing experiments and research with human subjects, does the paper include the full text of instructions given to participants and screenshots, if applicable, as well as details about compensation (if any)?
      \item[] Answer: \answerNA{}
      \item[] Justification: This paper does not involve crowdsourcing nor research with human subjects.

      \item {\bf Institutional review board (IRB) approvals or equivalent for research with human subjects}
      \item[] Question: Does the paper describe potential risks incurred by study participants, whether such risks were disclosed to the subjects, and whether Institutional Review Board (IRB) approvals (or an equivalent approval/review based on the requirements of your country or institution) were obtained?
      \item[] Answer: \answerNA{}
      \item[] Justification: This paper does not involve crowdsourcing nor research with human subjects.

      \item {\bf Declaration of LLM usage}
      \item[] Question: Does the paper describe the usage of LLMs if it is an important, original, or non-standard component of the core methods in this research? Note that if the LLM is used only for writing, editing, or formatting purposes and does \emph{not} impact the core methodology, scientific rigor, or originality of the research, declaration is not required.
      \item[] Answer: \answerNA{}
      \item[] Justification: This work does not involve LLMs as any important, original, or non-standard components.

\end{enumerate}

\end{document}